\documentclass[pdflatex,sn-basic,iicol]{sn-jnl}

\usepackage{graphicx}
\usepackage{multirow}
\usepackage{amsmath,amssymb,amsfonts}
\usepackage[title]{appendix}
\usepackage{xcolor}
\usepackage{booktabs}
\usepackage{url}

\usepackage{array}
\usepackage{caption}
\usepackage{enumitem}

\definecolor{best_color}{RGB}{44, 160, 44}
\definecolor{second_color}{RGB}{255, 127, 14}

\newcommand{\best}[1]{\textbf{\textcolor{best_color}{#1}}}
\newcommand{\second}[1]{\textbf{\textcolor{second_color}{#1}}}

\newcommand{\bestcount}[1]{\textbf{\textcolor{best_color}{#1}}}
\newcommand{\secondcount}[1]{\textbf{\textcolor{second_color}{#1}}}

\usepackage{subfigure}
\usepackage{tikz}

\usetikzlibrary{calc,arrows.meta}

\let\orcidlogo\relax
\usepackage{orcidlink}

\definecolor{xcol}{RGB}{233,70,21}
\definecolor{ycol}{RGB}{29,233,21}
\definecolor{zcol}{RGB}{21,173,233}
\definecolor{asg2vmfbg}{RGB}{251,255,229}

\newcommand{\bboxpadpix}{4}

\newcommand{\imgwithbboxpixels}[7]{%
  \begin{tikzpicture}
    \node[anchor=south west,inner sep=0] (img) at (0,0) {#1};
    \begin{scope}[x={(img.south east)},y={(img.north west)}]
      \pgfmathsetmacro{\xmin}{max((#4-\bboxpadpix)/#2,0)}
      \pgfmathsetmacro{\xmax}{min((#6+\bboxpadpix)/#2,1)}
      \pgfmathsetmacro{\ymin}{1 - min((#7+\bboxpadpix)/#3,1)}
      \pgfmathsetmacro{\ymax}{1 - max((#5-\bboxpadpix)/#3,0)}
      \draw[red,line width=0.8pt] (\xmin,\ymin) rectangle (\xmax,\ymax);
    \end{scope}
  \end{tikzpicture}%
}

\tikzset{
  >={Stealth[length=3mm]},
  arrow/.style   = {-{Stealth}, line width=0.9pt, draw=black},
  train/.style   = {line width=0.9pt, draw=black},
  alabel/.style  = {font=\scriptsize,
                    text opacity=1,
                    rounded corners=0.8pt,
                    inner xsep=2pt,
                    inner ysep=3pt,
                    outer sep=0pt}
}

\usepackage{etoolbox}
\AtBeginEnvironment{thebibliography}{\raggedright}
\usepackage{xurl}

\usepackage{microtype}

\begin{document}

\title[ShinySDF: Neural Surface Rendering for Anisotropic Reflectance]{ShinySDF: Neural Surface Rendering for Anisotropic Reflectance}

\author*[1,2]{%
  \fnm{Albert} \sur{Barreiro}\,\orcidlink{0000-0002-3122-4264}}
\email{albert.barreiro@eurecat.org}

\author[1]{%
  \fnm{Roger} \sur{Mar\'{\i}}\,\orcidlink{0009-0004-7236-8004}}
\email{roger.mari@eurecat.org}

\author[1]{%
  \fnm{Rafael} \sur{Redondo}\,\orcidlink{0000-0001-9737-8939}}
\email{rafael.redondo@eurecat.org}

\author[2,4]{%
  \fnm{Gloria} \sur{Haro}\,\orcidlink{0000-0002-8194-8092}}
\email{gloria.haro@upf.edu}

\author[3]{%
  \fnm{Carles} \sur{Bosch}\,\orcidlink{0000-0002-4964-0741}}
\email{carles.bosch@uvic.cat}

\affil[1]{%
\orgdiv{Department of Multimedia Technologies},
\orgname{Eurecat, Centre Tecnològic de Catalunya},
\orgaddress{\city{Barcelona}, \country{Spain}}}

\affil[2]{%
\orgdiv{Department of Engineering},
\orgname{Universitat Pompeu Fabra},
\orgaddress{\city{Barcelona}, \country{Spain}}}

\affil[3]{%
\orgdiv{Department of Engineering},
\orgname{University of Vic--Central University of Catalonia (UVic-UCC)},
\orgaddress{\city{Vic}, \country{Spain}}}

\affil[4]{%
\orgname{Serra Húnter},
\orgaddress{\city{Catalonia}, \country{Spain}}}

\abstract{
Reconstructing objects with anisotropic reflective materials is challenging because their appearance depends jointly on surface geometry, local tangent-frame orientation, and spatially varying specular properties. Density-based neural rendering can reproduce view-dependent effects, but volumetric geometry often yields fuzzy surfaces and unstable normals, limiting accurate anisotropic reconstruction. We introduce an interpretable anisotropic reflectance representation compatible with both density-based and surface-based neural rendering, instantiated by ShinyNeRF and the proposed ShinySDF. The framework uses an Anisotropic Spherical Gaussian (ASG)-based directional encoding parameterized by tangent orientation, specular concentration, and anisotropy strength. A pretrained ASG2vMF module approximates each ASG lobe as a compact mixture of von Mises-Fisher distributions, enabling efficient directional encoding and direct control of highlight orientation, sharpness, and elongation. ShinySDF couples this shared appearance model to a coarse-to-fine signed distance function (SDF) representation. A coarse SDF provides a smooth geometric anchor, while a residual SDF recovers fine-scale surface detail. Surface normals are derived from the refined SDF and, together with the predicted tangent orientation, define coherent local reflection frames that tie anisotropic appearance to the reconstructed geometry. Experiments on synthetic and real-world anisotropic objects show that ShinySDF achieves the most consistent overall performance across rendering and geometry metrics, including the lowest normal errors on all synthetic benchmarks, while remaining competitive in novel-view synthesis. The recovered material parameters also support coherent post-training editing of anisotropic appearance.
}


\maketitle

\clearpage

\section{Introduction}
\label{sec:intro}

Accurately reproducing the geometry and appearance of real-world objects from images is a central challenge in computer vision, with applications ranging from cultural heritage digitization to product visualization and immersive media~\cite{storeide2023standardization}. Unlike dense active acquisition systems, such as laser scanners or structured-light devices, image-based reconstruction must infer both surface geometry and reflectance from indirect and potentially ambiguous visual observations. Many real materials, such as velvet, feathers, brushed metal, and satin, exhibit anisotropic reflectance, where appearance varies with viewing and lighting directions according to a preferred tangent direction on the surface. This tangent direction controls the orientation of elongated specular highlights, in contrast to isotropic models where highlights are rotationally symmetric around the surface normal. As a result, anisotropic appearance is highly sensitive to surface geometry and, in particular, to the accuracy of surface normals and the local tangent-frame orientation, making it particularly difficult to recover from images alone.

Recent advances in image-based 3D reconstruction and novel view synthesis, including Neural Radiance Fields (NeRF)~\cite{mildenhall2020nerf} and 3D Gaussian Splatting~\cite{kerbl3Dgaussians}, have enabled high-fidelity rendering from multi-view image collections. However, objects with sharp directional specular reflections remain challenging. In these cases, view-dependent effects can become entangled with the reconstructed scene representation, distorting volumetric density or Gaussian geometry, biasing surface-normal estimates, and being absorbed by learned appearance features. This can produce visually plausible renderings near the observed views while yielding noisy surface estimates, limited material interpretability, and degraded generalization to unseen viewpoints.

Ref-NeRF~\cite{verbin2022refnerf} improves reflective-scene reconstruction by decomposing radiance into diffuse and specular components and conditioning view-dependent appearance on reflected directions, surface normals, and roughness. Subsequent methods extend reflective appearance modeling through Gaussian-based and surface-based representations, including Spec-Gaussian~\cite{NEURIPS2024_708e0d69} and AniSDF~\cite{gao2025anisdf}. However, existing approaches either remain focused on isotropic specular appearance or do not explicitly recover an editable anisotropic parameterization comprising specular concentration, anisotropy, and tangent orientation.

In contrast to density-based formulations, where surfaces are indirectly inferred from volumetric density, neural-surface methods define surfaces as the zero level set of Signed Distance Functions (SDFs). This surface-based representation is better aligned with recovering sharp, coherent object geometry, and provides a more reliable basis for surface orientation during rendering.

\begin{figure}[t]
\centering
\setlength{\tabcolsep}{2pt}
\renewcommand{\arraystretch}{0.95}

\begin{tabular}{@{}
>{\centering\arraybackslash}m{0.07\columnwidth}
>{\centering\arraybackslash}m{0.29\columnwidth}
>{\centering\arraybackslash}m{0.29\columnwidth}
>{\centering\arraybackslash}m{0.29\columnwidth}
@{}}
&
\textbf{\scriptsize RGB}
&
\textbf{\scriptsize Normals}
&
\textbf{\scriptsize Mesh}
\\[2pt]

\raisebox{3mm}{%
    \rotatebox[origin=c]{90}{\textbf{\scriptsize GT}}%
}
&
\includegraphics[width=\linewidth]{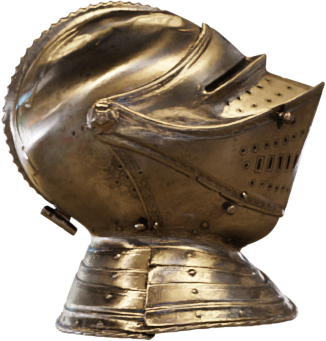}
&
\includegraphics[width=\linewidth]{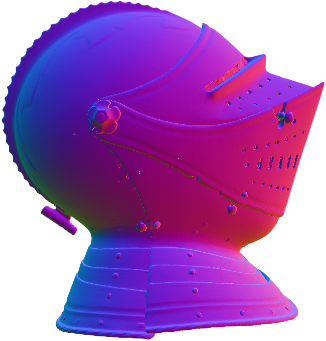}
&
\includegraphics[width=\linewidth]{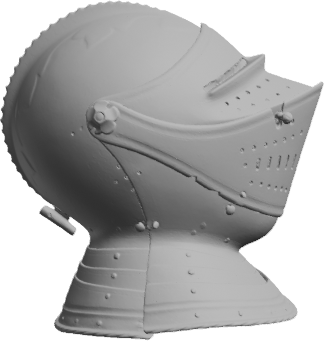}
\\[2pt]

\raisebox{10mm}{%
    \rotatebox[origin=c]{90}{\textbf{\scriptsize ShinySDF}}%
}
&
\includegraphics[width=\linewidth]{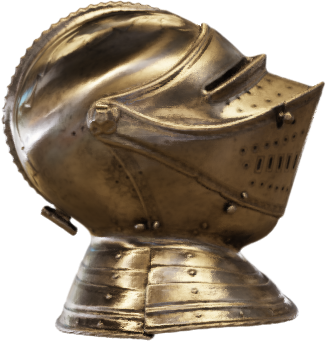}
&
\includegraphics[width=\linewidth]{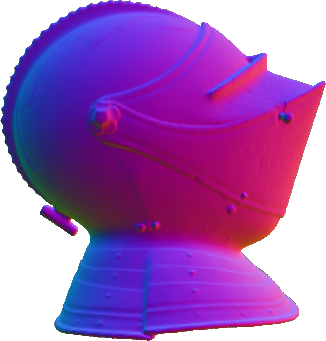}
&
\includegraphics[width=\linewidth]{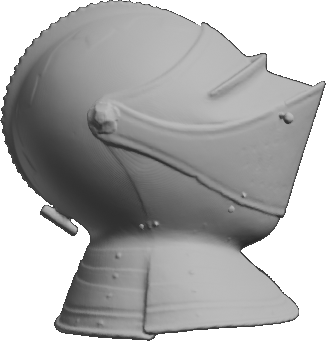}
\\[2pt]

\raisebox{10mm}{%
    \rotatebox[origin=c]{90}{\textbf{\scriptsize ShinyNeRF}}%
}
&
\includegraphics[width=\linewidth]{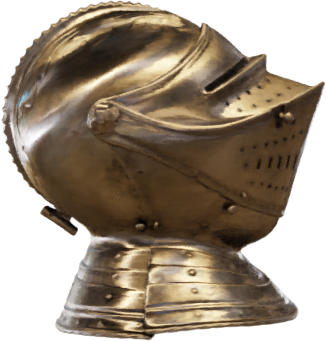}
&
\includegraphics[width=\linewidth]{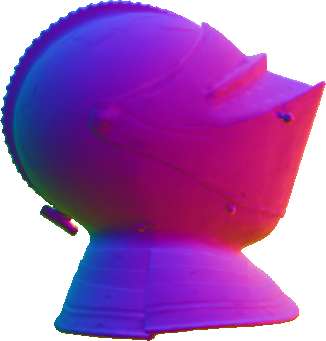}
&
\includegraphics[width=\linewidth]{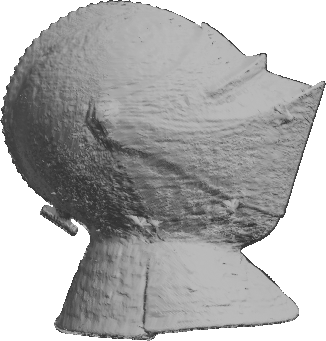}
\\[2pt]

\raisebox{7mm}{%
    \rotatebox[origin=c]{90}{\textbf{\scriptsize AniSDF}}%
}
&
\includegraphics[width=\linewidth]{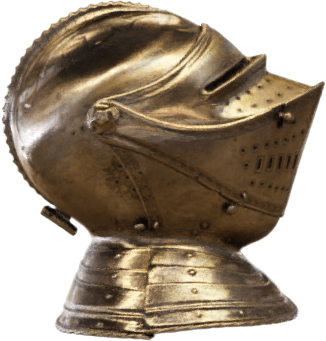}
&
\includegraphics[width=\linewidth]{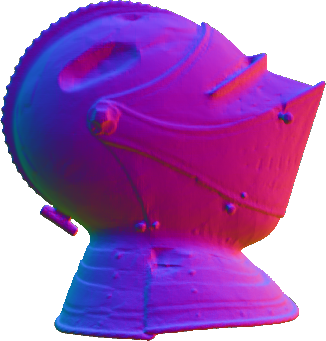}
&
\includegraphics[width=\linewidth]{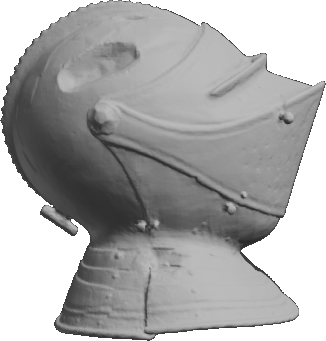}

\end{tabular}

\caption{Helmet scene from the CHAO dataset. Compared with ShinyNeRF and AniSDF, ShinySDF produces cleaner meshes, sharper surface normals, and more accurate RGB renderings.}
\label{fig:teaser_helmet}
\end{figure}

In this work, we introduce an interpretable anisotropic reflectance parameterization defined by specular concentration, anisotropy, and tangent orientation. The formulation is compatible with both density-based and surface-based neural rendering approaches, as instantiated by ShinyNeRF and ShinySDF, respectively. Accurate geometry is particularly important for anisotropic appearance because reflected directions and specular-lobe orientations depend on reliable surface normals and a consistent tangent--bitangent--normal (TBN) frame. ShinySDF couples the anisotropic appearance model to normals derived directly from an explicit SDF surface, producing more coherent reflection frames and improving reconstruction over the density-based ShinyNeRF formulation. As shown in Fig.~\ref{fig:teaser_helmet}, ShinySDF achieves state-of-the-art normal reconstruction and novel-view synthesis for anisotropic reflective objects.

The main contributions of this article are:

\begin{enumerate}
    \item \textbf{A unified, interpretable, and editable anisotropic reflectance representation.}
    We parameterize anisotropic appearance through spatially varying specular concentration, anisotropy strength, and tangent orientation. The formulation is shared by the density-based ShinyNeRF and surface-based ShinySDF models and allows the recovered parameters to be edited after training to control highlight sharpness, elongation, and orientation.

    \item \textbf{ShinySDF, a state-of-the-art model for geometry reconstruction and novel-view synthesis of anisotropic reflective objects.}
    ShinySDF couples the proposed appearance model to an explicit coarse-to-fine SDF representation that combines a smooth coarse field with residual surface refinement. Dedicated regularizers stabilize the reconstructed geometry and material estimates. By deriving surface normals and anisotropic reflection frames directly from the final SDF, ShinySDF tightly couples the estimated anisotropic appearance to the reconstructed surface geometry, improving geometry reconstruction and novel-view synthesis over the density-based ShinyNeRF formulation.

    \item \textbf{Synthetic and real-world benchmarks for anisotropic reconstruction.}
    We introduce a benchmark suite containing synthetic scenes with ground-truth geometry and anisotropic material parameters, together with the new DHUB and AERO real-world multi-view datasets. The synthetic scenes support quantitative evaluation of geometry, surface orientation, material recovery, and novel-view synthesis, while the real-world captures support RGB evaluation and qualitative assessment of surface consistency under practical acquisition conditions.
\end{enumerate}

This manuscript extends ShinyNeRF~\cite{Barreiro2025ShinyNeRF}, a preliminary density-based formulation for anisotropic neural rendering. The extensions include: (i)  an SDF-based surface reconstruction that results in a  more accurate estimation of both geometry and material parameters; (ii) new regularization strategies; (iii) a more complete ablation study; and (iv) a new benchmark of real anisotropic specular objects, including cultural heritage  objects.

Further project information and qualitative results are available at \url{https://multimedia-eurecat.github.io/ShinySDF/}.
\section{Related Work}
\label{sec:related_work}

This section reviews neural scene representations and view-dependent appearance
models most relevant to anisotropic surface reconstruction.

\paragraph{Neural scene representations}

Neural Radiance Fields (NeRF)~\cite{mildenhall2020nerf} represent scenes as continuous volumetric density and view-dependent radiance fields optimized through differentiable volume rendering. Subsequent methods improve rendering quality, scalability, and efficiency through antialiasing, unbounded-scene modeling, and multiresolution encodings~\cite{barron2021mipnerf,barron2022mipnerf360,mueller2022instant}. Gaussian-based representations, such as 3D Gaussian Splatting~\cite{kerbl3Dgaussians}, provide an efficient alternative for high-quality rendering, but represent scenes as discrete optimized primitives rather than continuous surface representations. Recent surface-aware Gaussian methods address this limitation by extracting meshes from Gaussian representations~\cite{guedon2023sugar} or by replacing volumetric Gaussians with surface-aligned primitives~\cite{huang20242dgs}. While these approaches improve the geometric behavior of Gaussian representations, they do not specifically target anisotropic surface reconstruction, where elongated specular highlights depend on coherent surface normals and tangent frames~\cite{ward1992measuring}.

Signed Distance Functions (SDFs) provide a surface-oriented alternative by
representing geometry as an implicit signed-distance field whose zero level set
defines the object surface. NeuS~\cite{wang2021neus} introduced differentiable
volume rendering for SDF-based neural reconstruction from posed RGB images, and later methods improve geometric consistency, high-frequency detail, optimization
speed, or scalability~\cite{fu2022geoneus,darmon2022improving,wang2022hfneus,li2023neuralangelo,wang2023neus2,wu2023voxurf}. However, these methods primarily target accurate surface reconstruction. Their appearance models are typically formulated as generic view-dependent radiance functions, leaving specular and anisotropic structure to be learned implicitly from the input views.

\paragraph{Specular and anisotropic appearance modeling}

Structured view-dependent appearance models improve the reconstruction of
reflective objects by constraining how radiance varies with viewing direction.
Ref-NeRF~\cite{verbin2022refnerf} reparameterizes view-dependent appearance
around the reflected direction and introduces an Integrated Directional Encoding
(IDE) to model roughness-dependent isotropic reflected radiance. Related approaches further
incorporate reflected-ray or reflected-cone queries~\cite{ma2023specnerf,verbin2024nerfcasting}, rendering-equation-inspired
directional encodings~\cite{han2023multiscale}, or neural surface formulations
with Bidirectional Reflectance Distribution Function (BRDF)  modeling and reflection-aware geometry optimization~\cite{liu2023nero,ge2023refneus,wang2023unisdf}.

A separate line of work represents complex specular effects with learned
directional features or multi-lobe encodings, including ASG-based appearance
fields for 3D Gaussian Splatting~\cite{NEURIPS2024_708e0d69}. AniSDF~\cite{gao2025anisdf} extends SDF-based neural surface reconstruction to anisotropic appearance using a learned anisotropic encoding. While effective for view synthesis, such representations do not explicitly recover interpretable anisotropic material parameters.

\paragraph{Tangent-frame construction}

Anisotropic reflectance models require a TBN frame to orient elongated specular lobes within the surface tangent plane. This frame determines how the predicted anisotropic direction is attached to the surface, and therefore affects the shape, rotation, and consistency of specular highlights across views. In neural anisotropic rendering, discontinuities or instabilities in the frame can perturb both highlights and optimization gradients. Classical approaches construct an orthonormal basis from a surface normal using auxiliary vectors and cross products~\cite{Hughes01011999}, with later variants reducing branching and numerical degeneracies~\cite{Frisvad01082012,Duff2017Basis}. However, these methods mainly address basis completion, while anisotropic neural appearance models additionally require explicit control over the in-plane tangent orientation. ShinySDF uses the recovered SDF normal together with a predicted tangent angle to define a stable tangent frame for anisotropic reflectance.

\section{Methodology}
\label{sec:methodology}

\begin{figure*}[t]
    \centering

    \includegraphics[width=\textwidth]{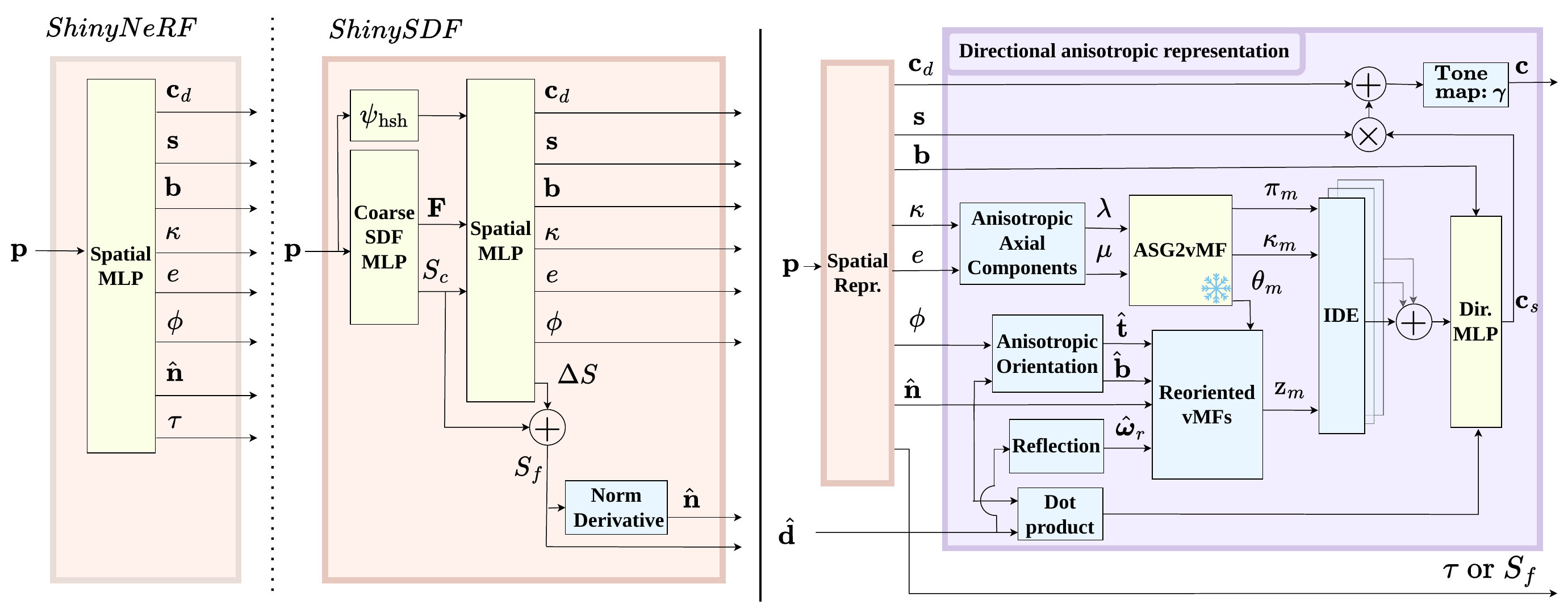}

    \vspace{0.6em}

    \begin{minipage}[t]{0.28\textwidth}
        \vspace{0pt}
        \centering
        \scriptsize

        \textbf{Geometry}\par
        \vspace{0.25em}

        \renewcommand{\arraystretch}{1.08}
        \begin{tabular}{@{}l@{\hspace{0.45em}}l@{}}
            $\mathbf{p}$          & 3D point \\
            $\psi_{\mathrm{hsh}}$ & hash-grid encoding \\
            $S_c$                 & coarse SDF \\
            $\Delta S$            & residual SDF \\
            $\tau$                & density field \\
            $S_f$                 & final SDF \\
            $\mathbf{F}$          & geometric feature \\
            $\hat{\mathbf{n}}$    & surface normal \\
        \end{tabular}
    \end{minipage}%
    \hfill
    \begin{minipage}[t]{0.25\textwidth}
        \vspace{0pt}
        \centering
        \scriptsize

        \textbf{Appearance}\par
        \vspace{0.25em}

        \renewcommand{\arraystretch}{1.08}
        \begin{tabular}{@{}l@{\hspace{0.45em}}l@{}}
            $\hat{\mathbf{d}}$            & view direction \\
            $\mathbf{c}_d$                & diffuse color \\
            $\mathbf{s}$                  & specular tint \\
            $\mathbf{b}$                  & bottleneck feature \\
            $\hat{\boldsymbol{\omega}}_r$ & reflected direction \\
            $\mathbf{c}_s$                & specular color \\
            $\mathbf{c}$                  & final RGB color \\
        \end{tabular}
    \end{minipage}%
    \hfill
    \begin{minipage}[t]{0.43\textwidth}
        \vspace{0pt}
        \centering
        \scriptsize

        \textbf{Anisotropic/vMF}\par
        \vspace{0.25em}

        \renewcommand{\arraystretch}{1.08}

        \begin{minipage}[t]{0.46\linewidth}
            \vspace{0pt}
            \centering
            \begin{tabular}{@{}l@{\hspace{0.4em}}l@{}}
                $\phi$             & tangent orientation \\
                $\hat{\mathbf{t}}$ & tangent direction \\
                $\hat{\mathbf{b}}$ & bitangent direction \\
                $\kappa$           & concentration \\
                $e$                & anisotropy strength \\
            \end{tabular}
        \end{minipage}%
        \hspace{0.06\linewidth}%
        \begin{minipage}[t]{0.46\linewidth}
            \vspace{0pt}
            \centering
            \begin{tabular}{@{}l@{\hspace{0.4em}}l@{}}
                $\lambda,\mu$  & ASG bandwidths \\
                $\pi_m$        & vMF mixture weight \\
                $\kappa_m$     & vMF concentration \\
                $\theta_m$     & vMF angular offset \\
                $\mathbf{z}_m$ & vMF mean direction \\
            \end{tabular}
        \end{minipage}
    \end{minipage}

    \caption{Architecture overview of ShinyNeRF and its surface-based extension,
    ShinySDF. The beige spatial-representation block shows their alternative
    geometry formulations: ShinyNeRF predicts the density $\tau$ and surface
    normal $\hat{\mathbf{n}}$, whereas ShinySDF refines the coarse SDF $S_c$
    into the final SDF $S_f$ and computes $\hat{\mathbf{n}}$ from its gradient.
    On the right, the shared directional anisotropic representation block
    (purple) encodes appearance around the reflected direction
    $\hat{\boldsymbol{\omega}}_r$ to predict the specular color
    $\mathbf{c}_s$. Yellow blocks denote trainable feedforward networks, while blue blocks denote fixed analytical operations.}
    \label{fig:architecture}
\end{figure*}

This section presents the proposed anisotropic reflectance representation and its integration into density- and surface-based neural rendering through ShinyNeRF and ShinySDF, respectively. As illustrated in Fig.~\ref{fig:architecture}, the architecture comprises two coupled blocks. The spatial representation block estimates geometry, local appearance features, and anisotropic material parameters. The directional anisotropic representation block combines reflection-related quantities with the viewing direction to predict radiance at each sampled point. ShinyNeRF and ShinySDF use different spatial geometry representations while sharing the ASG2vMF-based anisotropic parameterization.

\subsection{Preliminaries}
\label{sec:preliminaries}

Given a camera ray $\mathbf{r}(t)=\mathbf{o}+t\hat{\mathbf d}$ sampled at depths $\{t_i\}_{i=1}^{N}$, the rendered color is computed by alpha compositing the radiance predicted at each sample, as in NeRF~\cite{mildenhall2020nerf}:
\begin{equation}
\label{eq:volume-rendering}
\begin{aligned}
C(\mathbf{o},\hat{\mathbf d})
&=
\sum_{i=1}^{N} w_i \mathbf{c}_i, \\
w_i
&=
T_i\alpha_i,
\qquad
T_i
=
\prod_{j<i}(1-\alpha_j),
\end{aligned}
\end{equation}
where, $\mathbf{c}_i$, $\alpha_i$, and $T_i$ denote the sample color, opacity, and accumulated transmittance, respectively.
Following standard neural rendering techniques, points are sampled directly along each camera ray before their opacities are composited according to Eq.~\eqref{eq:volume-rendering}.

The opacity $\alpha_i$ is computed differently in the two variants. ShinyNeRF follows the density-based NeRF formulation~\cite{mildenhall2020nerf}, in which geometry is represented implicitly by a volumetric density field $\tau$. For a ray interval of length $\delta_i=t_{i+1}-t_i$, the sample opacity is $\alpha_i=1-\exp(-\tau_i\delta_i)$.

ShinySDF instead represents geometry with a signed distance function and converts the refined SDF values $S_f$ into opacity using the local SDF-to-opacity formulation of HF-NeuS~\cite{wang2022hfneus}. The zero level set of $S_f$ defines the reconstructed surface. Further details on the SDF-to-opacity conversion are provided in Appendix~\ref{sec:app_sdf_to_opacity}, while ray sampling and empty-space pruning are described in Appendix~\ref{sec:app_ray_sampling}.

\subsection{Anisotropic encoding}
\label{sec:anisotropic_encoding}

The spatial representation in Fig.~\ref{fig:architecture} predicts the scene geometry together with the quantities required for appearance modeling. At each sample point, it outputs the diffuse color $\mathbf{c}_d$, specular tint $\mathbf{s}$, bottleneck feature vector $\mathbf{b}$, specular concentration $\kappa\in[1,\infty)$, anisotropy strength $e\in[0,1]$, and tangent orientation angle $\phi\in[0,\pi]$.

Our appearance formulation builds upon Ref-NeRF~\cite{verbin2022refnerf}, which decomposes radiance into diffuse and specular components and conditions the view-dependent appearance on an integrated directional encoding (IDE) centered on the mirror-reflection direction. Ref-NeRF represents the angular spread of reflected radiance with an isotropic lobe controlled by surface roughness.

We generalize this formulation to anisotropic reflectance using an anisotropic spherical Gaussian (ASG)~\cite{Xu13sigasia}, which represents an oriented specular lobe parameterized by $\kappa$, $e$, and $\phi$. These parameters control the sharpness, elongation, and in-plane orientation of the lobe, respectively. The surface normal anchors the lobe to the reconstructed geometry, while $\phi$ determines its orientation within the local tangent plane.

\begin{figure*}[t]
\centering
\subfigure[Canonical ASG.]{%
\begin{tikzpicture}[remember picture]
  \node[anchor=south west, inner sep=0] (imgA)
    {\includegraphics[width=.25\textwidth]{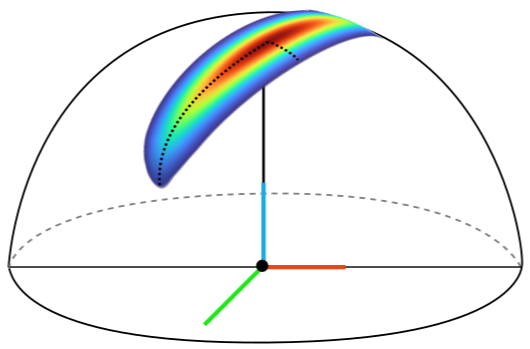}};
  \begin{scope}[x={(imgA.south east)}, y={(imgA.north west)}]
    \path[use as bounding box] (0,0) rectangle (1,1);
    \node[font=\footnotesize]  at (0.58,0.75) {$\lambda$};
    \node[font=\footnotesize]  at (0.24,0.49) {$\mu$};
    \node[font=\footnotesize, text=xcol] at (0.62,0.3) {$\mathbf{x}$};
    \node[font=\footnotesize, text=ycol] at (0.35,0.10) {$\mathbf{y}$};
    \node[font=\footnotesize, text=zcol] at (0.45,0.37) {$\mathbf{z}$};
  \end{scope}
\end{tikzpicture}}%
\hfill
\subfigure[Canonical vMF mixture.]{%
\begin{tikzpicture}[remember picture]
  \node[anchor=south west, inner sep=0] (imgB)
    {\includegraphics[width=.25\textwidth]{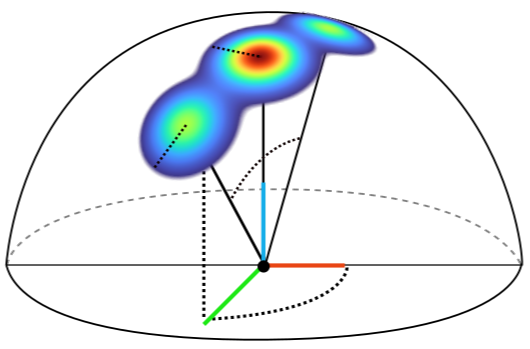}};
  \begin{scope}[x={(imgB.south east)}, y={(imgB.north west)}]
    \path[use as bounding box] (0,0) rectangle (1,1);
    \node[anchor=south] at (0.35,0.79) {\footnotesize$\kappa_0$};
    \node[anchor=south] at (0.25,0.44) {\footnotesize$\kappa_1$};
    \node[anchor=south, rotate=33, scale=0.5, transform shape] at (0.464,0.48) {$\theta_m$};
    \node[anchor=south, rotate=33, scale=0.5, transform shape] at (0.555,0.58) {$\theta_{-m}$};

    \node[font=\footnotesize, text=xcol] at (0.62,0.3) {$\mathbf{x}$};
    \node[font=\footnotesize, text=ycol] at (0.35,0.10) {$\mathbf{y}$};
    \node[anchor=south] at (0.43,0.25) {\footnotesize$\mathbf{z}_m$};
    \node[anchor=south] at (0.62,0.43) {\footnotesize$\mathbf{z}_{-m}$};
  \end{scope}
\end{tikzpicture}}%
\hfill
\subfigure[Rotated vMF mixture.]{%
\begin{tikzpicture}[remember picture]
  \node[anchor=south west, inner sep=0] (imgC)
    {\includegraphics[width=.25\textwidth]{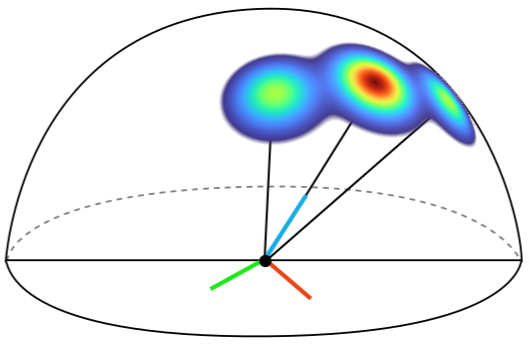}};
  \begin{scope}[x={(imgC.south east)}, y={(imgC.north west)}]
    \path[use as bounding box] (0,0) rectangle (1,1);
    \node[font=\footnotesize, text=xcol] at (0.66,0.14) {$\hat{\mathbf{t}}_r$};
    \node[font=\footnotesize, text=ycol] at (0.36,0.16) {$\hat{\mathbf{b}}_r$};
    \node[font=\footnotesize, text=zcol] at (0.56,0.52) {$\boldsymbol{\hat\omega}_r$};
    \node[anchor=south] at (0.46,0.3) {\footnotesize$\hat{\mathbf{z}}_m$};
    \node[anchor=south] at (0.7,0.27) {\footnotesize$\hat{\mathbf{z}}_{-m}$};
  \end{scope}
\end{tikzpicture}}%

\begin{tikzpicture}[remember picture,overlay]
  \coordinate (startAB) at ($(imgA.east)+(-0.5em,0)$);
  \coordinate (endAB)   at ($(imgB.west)+(0.5em,0)$);

  \path (startAB) -- (endAB) coordinate[pos=0.5] (midAB);

  \node[
    fill=asg2vmfbg,
    draw=black,
    rounded corners=1pt,
    inner xsep=4pt,
    inner ysep=5pt,
    font=\footnotesize,
    anchor=center,
    align=center
  ] (asg2vmf) at (midAB) {ASG2vMF};

  \draw[train,->] (startAB) -- (asg2vmf.west);
  \draw[train,->] (asg2vmf.east) -- (endAB);

  \draw[arrow]
    ($(imgB.east)+(0.5em,0)$) --
    node[alabel, above=6pt] {\begin{tabular}{c}
         Frame rotation \\ $R_2 \cdot R_1$
    \end{tabular}}
    ($(imgC.west)+(-0.5em,0)$);
\end{tikzpicture}

\caption{Anisotropic IDE construction. The pretrained ASG2vMF network approximates an ASG lobe with bandwidths $(\lambda,\mu)$ in the canonical frame as a symmetric mixture of vMF functions. Each vMF component is defined by a concentration $\kappa_m$, an elevation angle $\theta_m$, and a mixture weight $\pi_m$ (not shown). The vMF mixture is then rotated from the canonical frame to the reflection frame, aligning its main direction with the reflection direction $\boldsymbol{\hat\omega}_r$. Red, green, and blue vectors denote orthonormal basis axes.}
\label{fig:ide-construction}
\end{figure*}

The anisotropic encoding is constructed by parameterizing the ASG, approximating it with a von Mises--Fisher (vMF) mixture, and rotating the resulting components into the local reflection frame, as detailed below. The different stages of this construction and their associated quantities are illustrated in Fig.~\ref{fig:ide-construction}.

A directional multilayer perceptron (MLP) predicts the view-dependent specular component $\mathbf{c}_s$ from the anisotropic encoding, the bottleneck feature $\mathbf{b}$, and the normal--view dot product $\hat{\mathbf{n}}(\mathbf{p})^{\top}(-\hat{\mathbf{d}})$. The final radiance at each sample is $\mathbf{c}=\mathbf{c}_d+\mathbf{s}\odot\mathbf{c}_s$.

\paragraph{Anisotropic reflectance model}
\label{par:anisotropic_model}

The predicted concentration $\kappa$ and anisotropic coefficient $e$ are used to define an ASG lobe for direction-dependent specular appearance:
\begin{equation}
\label{eq:asg}
\begin{aligned}
ASG(\mathbf{v}; [\mathbf{x}, \mathbf{y}, \mathbf{z}], [\lambda, \mu], c)
&= c \, \max(\mathbf{v}\cdot\mathbf{z}, 0) \\
&\quad \cdot
e^{-\lambda(\mathbf{v}\cdot\mathbf{x})^2
-\mu(\mathbf{v}\cdot\mathbf{y})^2},
\end{aligned}
\end{equation}
where $\mathbf{v}$ denotes the input direction, $\mathbf{z}$ the lobe axis,
$\mathbf{x}$ and $\mathbf{y}$ the tangent and bitangent axes, $\lambda$ and
$\mu$ the corresponding bandwidths, and $c$ the lobe amplitude. The bandwidths $\lambda$ and $\mu$ are expressed in terms of the predicted concentration $\kappa$ and anisotropic coefficient $e$:
\begin{equation}
\mu = \tfrac{1}{2}\,\kappa\,(1-e),
\qquad
\lambda = \tfrac{1}{2}\,\kappa\,(1+e).
\end{equation}
The coefficient $e \in [0,1]$ controls the anisotropy of the lobe. When $e=0$, the two bandwidths become equal, $\lambda=\mu$, recovering the isotropic case. Larger values of $e$ increase the difference between $\lambda$ and $\mu$, producing more elongated specular lobes. The ASG bandwidths are ordered such that $\lambda \geq \mu$.
This fixes the ambiguity between the two in-plane axes: the lobe decays faster along $\mathbf{x}$ than along $\mathbf{y}$, so $\mathbf{x}$ defines the narrower direction and $\mathbf{y}$ the direction of larger angular spread. The opposite ordering would define an equivalent parameterization after swapping the two tangent axes.

\paragraph{ASG approximation via vMF mixture}
Building upon the IDE formulation of Ref-NeRF~\cite{verbin2022refnerf}, we represent the anisotropic outgoing radiance by approximating each ASG lobe with a mixture of $N$ isotropic von Mises--Fisher (vMF) distributions. Approximating elongated anisotropic functions with mixtures of isotropic lobes or kernels is a common strategy in anisotropic reflectance modeling and texture filtering~\cite{kautz2000approximation,mccormack1999feline,wang2009all}.

The vMF distribution is defined as
\begin{equation}
\begin{aligned}
\mathrm{vMF}(\mathbf{v}; \mathbf{z}, \kappa)
=
\mathcal{N}(\kappa)
\exp\Bigl(\kappa\,\mathbf{z}\cdot\mathbf{v}\Bigr),
\end{aligned}
\label{eq:vmfl}
\end{equation}
where $\mathbf{z}$ is the mean direction, $\kappa$ is the concentration, and $\mathcal{N}(\kappa)$ is the
normalization constant on the unit sphere. Then, the ASG lobe is approximated by
the vMF mixture as
\begin{equation}
\begin{aligned}
\hat{p}_{\mathrm{ASG}}
\left(
\mathbf{v}; \{\pi_m,\mathbf{z}_m,\kappa_m\}
\right) \!
= \!\!\!\!
\sum_{m=-L}^{L} \!\!\!
\pi_m\,
\mathrm{vMF}(\mathbf{v}; \mathbf{z}_m, \kappa_m),
\end{aligned}
\label{eq:vmf-mix}
\end{equation}
where $m$ indexes the vMF mixture components, $N=2L+1$ is the total number of vMF components, $\pi_m$ are the normalized
mixture weights, and $\mathbf{z}_m=R_{\mathbf{x}}(\theta_m)\mathbf{z}$ denotes
the mean direction of the $m$-th vMF component, obtained by rotating the
canonical direction $\mathbf{z}$ by an angle $\theta_m$ around the
$\mathbf{x}$-axis.

As illustrated in Fig.~\ref{fig:ide-construction}(a--b), both the $N$ vMF
components and the ASG are first defined in the canonical frame
$[\mathbf{x},\mathbf{y},\mathbf{z}]$ of Eq.~\eqref{eq:asg}, where the ASG lobe
axis is aligned with $+\mathbf{z}$ (north pole). The vMF mean directions are
distributed symmetrically from $\mathbf{z}$ toward the positive and negative
$\mathbf{y}$ directions, corresponding to the direction of greater lobe
elongation. The figure illustrates this approximation using a toy example with
$N=3$ vMF components.

To reduce the number of parameters of the vMF mixture and enforce symmetry, one vMF component is
centered at $\mathbf{z}_0=\mathbf{z}$, with $\theta_0=0$, concentration
$\kappa_0$, and mixture weight $\pi_0$. The remaining components are arranged
in symmetric lateral pairs, satisfying $\theta_{-m}=-\theta_m$,
$\kappa_{-m}=\kappa_m$, and $\pi_{-m}=\pi_m$.
Under this symmetric parameterization, the mixture is fully described by the $3L+2$ parameters
\begin{equation}
\hat{\mathbf{q}}
=
[\{\theta_m, \kappa_m, \pi_m\}_{m=1}^{L}, \kappa_0,\pi_0],
\label{eq:vmf_mixture_params}
\end{equation}
where $L$ denotes the number of symmetric lateral vMF pairs, yielding the total $2L+1$ mixture components including the central vMF at $m = 0$.

The parameters $\hat{\mathbf{q}}$ are predicted by a lightweight auxiliary MLP,
denoted ASG2vMF, from the ASG bandwidths $\lambda$ and $\mu$. ASG2vMF is
pretrained by minimizing a combination of Kullback--Leibler (KL)~\cite{Kullback1951OnIA}
and Jensen--Shannon (JS)~\cite{JS_distribution} divergences:
\begin{equation}
\mathcal{L}_{\mathrm{asg}}
=
\mathrm{KL}
\left(
p_{\mathrm{ASG}}
\;\|\;
\hat{p}_{\mathrm{ASG}}
\right)
+
\gamma_{\mathrm{JS}}\,
\mathrm{JS}
\left(
p_{\mathrm{ASG}},
\hat{p}_{\mathrm{ASG}}
\right),
\label{eq:pretrain-loss}
\end{equation}
where $p_{\mathrm{ASG}}(\mathbf{v};\lambda,\mu)$ is the normalized ASG target
distribution over the upper hemisphere $\mathbf{v}\cdot\mathbf{z}\geq0$. The KL
term encourages the mixture to cover the target ASG distribution, while the
symmetric and bounded JS term discourages degenerate solutions.
The pretraining details are provided in Appendix~\ref{sec:app_asg2vmf_pretraining}.

Note that the ASG2vMF module is trained and then frozen during the optimization of ShinySDF or ShinyNeRF. The mapping
remains differentiable with respect to $\lambda$ and $\mu$, allowing the
predicted concentration $\kappa$ and anisotropic coefficient $e$ to be optimized
end-to-end.

\begin{figure} \centering \includegraphics[width=1\linewidth]{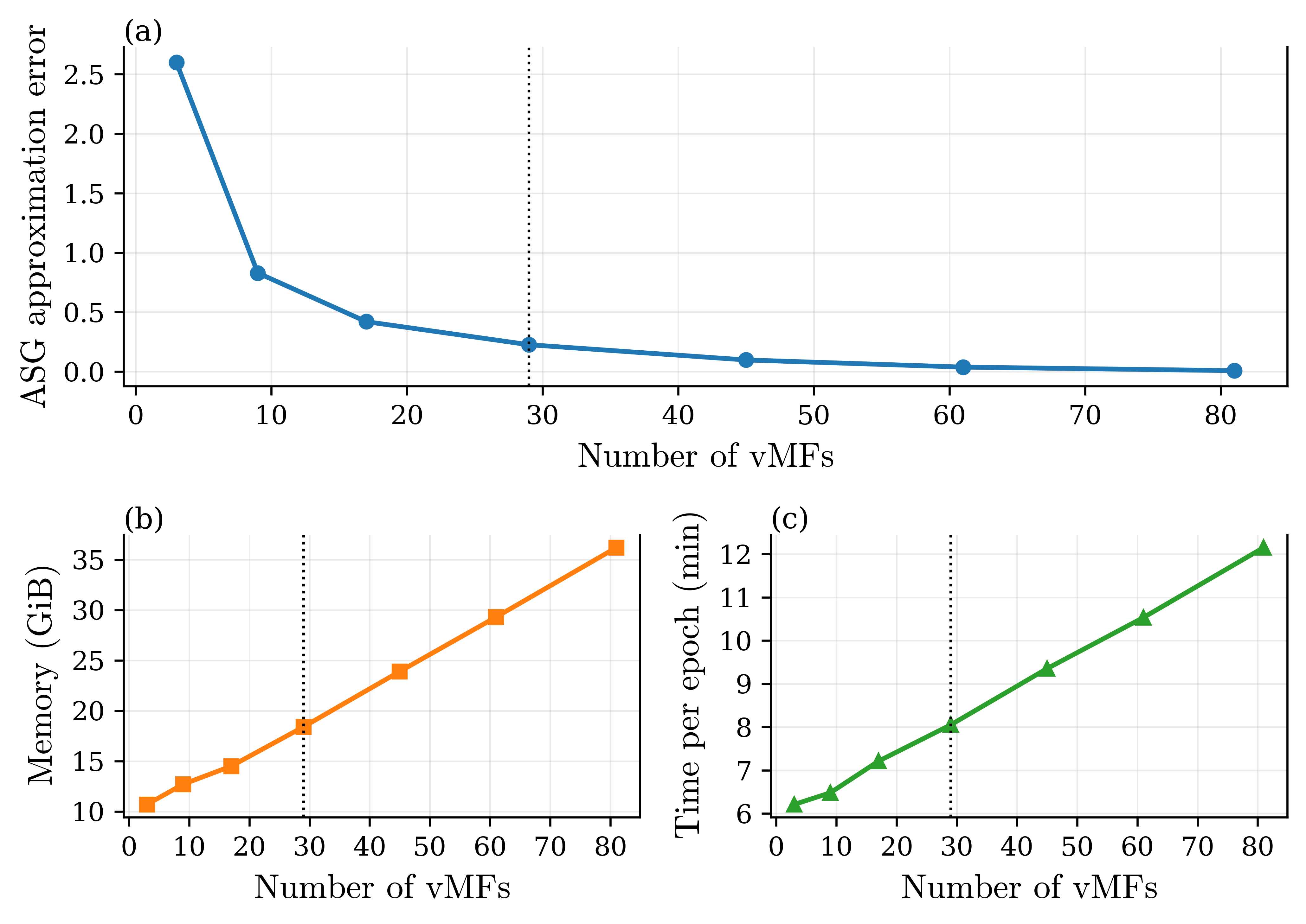} \caption{ASG approximation trade-off for different numbers of vMF components $N$: (a) approximation error, (b) memory cost, and (c) time per epoch. The vertical dotted line marks the selected configuration, $N=29$. Reported values use a training batch size of 3000 rays.} \label{fig:vMF_vs_loss} \end{figure}

\begin{figure}[t]
\centering
\begin{tikzpicture}
  \node[anchor=south west, inner sep=0] (img)
     {\includegraphics[width=0.93\linewidth]{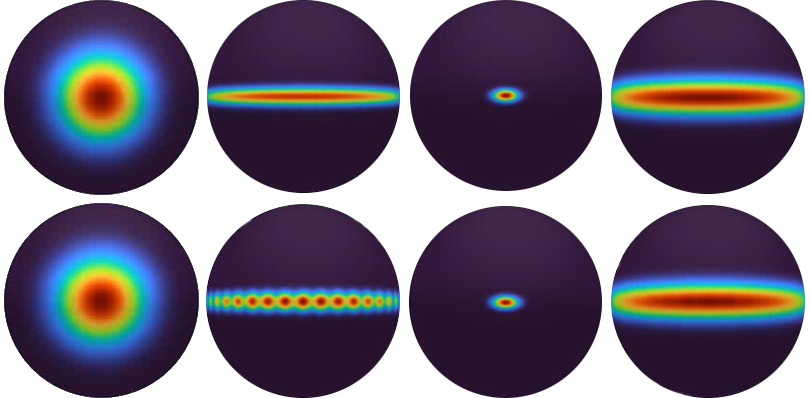}};

  \node[anchor=north, inner sep=0] (barimg)
     at ([yshift=-2mm]img.south)
     {%
       \includegraphics[
         width=0.02\linewidth,
         height=0.9\linewidth,
         keepaspectratio=false,
         angle=270,
         origin=c,
         clip
       ]{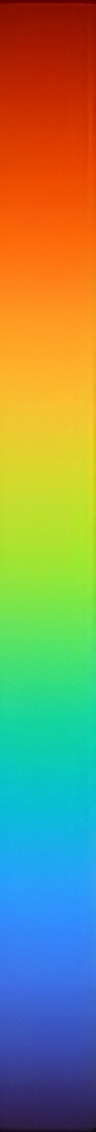}%
     };

  \node[anchor=north, font=\scriptsize] at ([yshift=33mm]barimg.south west) {$0$};
  \node[anchor=north, font=\scriptsize] at ([yshift=33mm]barimg.south east) {$1$};

  \begin{scope}[x={(img.south east)}, y={(img.north west)}]
    \tikzset{col/.style={anchor=south, align=center, inner sep=1pt, font=\small}}
    \foreach \i/\lam/\mui in {1/10/10, 2/270/0.01, 3/600/133, 4/66/0.01}{
      \pgfmathsetmacro\x{(2*\i-1)/8}
      \node[col] at (\x, 1.00) {$\lambda=\lam$\\$\mu=\mui$};
    }
    \node[rotate=90, font=\scriptsize] at (-0.05,0.76) {ASG};
    \node[rotate=90, font=\scriptsize] at (-0.05,0.24) {vMF mixture};

    \draw[->, thick] (-0.015,-0.01) -- (0.23,-0.01)
      node[anchor=west, font=\scriptsize] {$y$};
    \draw[->, thick] (-0.015,-0.01) -- (-0.015,0.41)
      node[anchor=south, font=\scriptsize] {$x$};

  \end{scope}
\end{tikzpicture}
\vspace{-35mm}

\caption{%
Qualitative comparison between target ASG lobes and their corresponding vMF-mixture approximations using $N=29$ components.}
\label{fig:asg2vmf}
\end{figure}

The number of vMF components used to represent the ASG lobe controls the trade-off between approximation accuracy and computational cost, as shown in Fig.~\ref{fig:vMF_vs_loss}. The approximation error decreases rapidly as $N$ increases, with $N=29$ providing a practical balance between accuracy, memory, and runtime.
Fig.~\ref{fig:asg2vmf} shows qualitative examples of the ASG approximation for
different anisotropic bandwidths.

\paragraph{Anisotropic orientation}

The ASG lobe, approximated by the vMF mixture, is oriented using a local surface
frame defined by the normal $\hat{\mathbf{n}}$, tangent
$\hat{\mathbf{t}}$, and bitangent $\hat{\mathbf{b}}$. This orthonormal basis is
constructed from the normal
$\hat{\mathbf{n}}=(n_x,n_y,n_z)$ and the predicted tangent orientation angle
$\phi$. An initial tangent direction in the plane $z=0$ is computed as
\begin{equation}
\label{eq:initial_tangent_frame}
\hat{\mathbf{t}}_0
=
\frac{(-n_y,n_x,0)}
{\|(-n_y,n_x,0)\|_2},
\qquad
\hat{\mathbf{b}}_0
=
\hat{\mathbf{n}}\times\hat{\mathbf{t}}_0 .
\end{equation}
The predicted angle $\phi$ then rotates this initial basis within the tangent
plane, yielding the final anisotropic orientation:
\begin{equation}
\label{eq:anisotropic_tangent_rotation}
\begin{aligned}
\hat{\mathbf{t}}
&=
\cos\phi\,\hat{\mathbf{t}}_0
+
\sin\phi\,\hat{\mathbf{b}}_0, \\
\hat{\mathbf{b}}
&=
-\sin\phi\,\hat{\mathbf{t}}_0
+
\cos\phi\,\hat{\mathbf{b}}_0 .
\end{aligned}
\end{equation}
This construction provides explicit control over the in-plane orientation of the
anisotropic lobe through $\phi$. It is undefined at the poles
$\hat{\mathbf{n}}=(0,0,\pm1)$, where the denominator in
Eq.~\eqref{eq:initial_tangent_frame} vanishes. In practice, these cases are handled with a small numerical tolerance epsilon.

\paragraph{IDE construction}

Since the ASG lobe is represented by the weighted vMF mixture in Eq.~\eqref{eq:vmf-mix}, its directional encoding is computed as the weighted combination of the corresponding $N=2L+1$ isotropic vMF IDEs:
\begin{equation}
\mathrm{IDE}_{\mathrm{ASG}}
=
\sum_{m=-L}^{L}
\pi_m\,
\mathrm{IDE}_{\mathrm{vMF}}
\left(
\hat{\mathbf{z}}_m,\kappa_m
\right),
\label{eq:ide-mix}
\end{equation}
where $\mathrm{IDE}_{\mathrm{vMF}}$ denotes the closed-form isotropic IDE introduced in Ref-NeRF~\cite{verbin2022refnerf} for a vMF distribution. This follows from the linearity of expectation, since an IDE is defined as a vector of expected spherical harmonic values under the corresponding directional distribution. Further details are provided in Appendix~\ref{sec:app_vmf_ide}. Each component is defined by its mixture weight $\pi_m$, concentration $\kappa_m$, and mean direction $\hat{\mathbf{z}}_m$ in the reflection frame.

Following Ref-NeRF, $\hat{\mathbf{d}}$ denotes the unit ray direction from camera to surface, and the reflection direction is computed from the SDF normal as
\begin{equation}
\hat{\boldsymbol{\omega}}_r = 2 \left( -\hat{\mathbf{d}}\cdot\hat{\mathbf{n}} \right) \hat{\mathbf{n}} + \hat{\mathbf{d}}.
\label{eq:reflection_direction}
\end{equation}
The transformation of the vMF components from the canonical ASG frame to the local reflection frame is illustrated in Fig.~\ref{fig:ide-construction}(c) and performed using two rotations. The first rotation, $R_1$, aligns the canonical axes with the local surface frame:
\begin{equation}
[ \hat{\mathbf{t}}\;\hat{\mathbf{b}}\;\hat{\mathbf{n}} ] = R_1 [ \mathbf{x}\;\mathbf{y}\;\mathbf{z} ].
\label{eq:canonical_to_surface_frame}
\end{equation}
The second rotation, $R_2$, aligns the surface normal with the reflection direction in Eq.~\eqref{eq:reflection_direction}:
\begin{equation}
[ \hat{\mathbf{t}}_r\;\hat{\mathbf{b}}_r\;\hat{\boldsymbol{\omega}}_r ] = R_2 [ \hat{\mathbf{t}}\;\hat{\mathbf{b}}\;\hat{\mathbf{n}} ],
\label{eq:surface_to_reflection_frame}
\end{equation}
using Rodrigues' rotation formula. The final vMF mean directions $\hat{\mathbf{z}}_m$ are therefore obtained by applying the combined rotation $R_2R_1$ to the initial directions $\mathbf{z}_m$ defined by the ASG2vMF approximation.

Note that the linear combination in Eq.~\eqref{eq:ide-mix} produces a single compact anisotropic $\mathrm{IDE}_{\mathrm{ASG}}$ and thus a single directional-MLP query per sample.
Alternative multi-lobe methods concatenate all lobe encodings~\cite{han2023multiscale,NEURIPS2024_708e0d69,gao2025anisdf}, increasing dimensionality and computational resources.

\paragraph{Bottleneck regularization}

The bottleneck feature vector $\mathbf{b}$ provides a compact learned descriptor of local appearance. However, because this feature is not constrained by the explicit anisotropic reflectance parameterization, the directional MLP may use it as a shortcut to explain view-dependent effects that should instead be represented by the anisotropic directional encoding.

Rather than penalizing $\mathbf{b}$ directly, ShinySDF introduces a regularization strategy limiting the contribution of the bottleneck branch to the directional MLP. This preserves the bottleneck as a source of local appearance information while discouraging it from explaining view-dependent effects that are better captured by the explicit anisotropic encoding. Two learned scalar gates, $g_{\mathrm{ide}}>0$ and $g_b>0$, are shared across all samples and softmax-normalized so that $g_{\mathrm{ide}}+g_b=1$. Increasing the weight of one branch therefore decreases the contribution of the other.

Before being passed to the directional MLP, the anisotropic IDE and bottleneck feature are weighted by $g_{\mathrm{ide}}$ and $g_{\mathrm{b}}$, respectively, and concatenated with the normal--view dot product $\hat{\mathbf{n}}^{\top}(-\hat{\mathbf{d}})$. The bottleneck regularizer is then defined as
\begin{equation}
\label{eq:bottleneck_regu_loss}
\mathcal{L}_{\mathrm{b}} = g_{\mathrm{b}} .
\end{equation}
Because the gates are softmax-normalized, minimizing $\mathcal{L}_{\mathrm{b}}$ reduces the relative contribution of the unconstrained bottleneck pathway. This encourages the directional MLP to rely on the explicit anisotropic encoding for view-dependent appearance, while still allowing the bottleneck feature to provide local appearance information when useful.

\subsection{Coarse-to-fine SDF}
\label{sec:coarse_residual_sdf_geometry}

ShinySDF represents object geometry with a coarse-to-fine SDF decomposition,
illustrated in Fig.~\ref{fig:architecture}. A low-capacity coarse network
receives a positional encoding of a 3D point $\mathbf{p}$ and predicts a smooth
base SDF $S_c(\mathbf{p})$ together with a geometric feature vector
$\mathbf{F}(\mathbf{p})$. The spatial MLP then predicts a residual distance correction from the coarse prediction and a high-capacity spatial encoding of the input
point $\psi_{\mathrm{hsh}}(\mathbf{p})$. Specifically, its input is
\begin{equation}
\boldsymbol{\xi}(\mathbf{p})
=
[
\psi_{\mathrm{hsh}}(\mathbf{p}),
\mathbf{F}(\mathbf{p}),
S_c(\mathbf{p})
\label{eq:spatial_encoding_sdf_residual}
],
\end{equation}
where $\psi_{\mathrm{hsh}}(\mathbf{p})$ denotes an auxiliary hash-grid
encoding for capturing high-frequency details, following Instant-NGP~\cite{mueller2022instant}. The spatial MLP takes $\boldsymbol{\xi}(\mathbf{p})$ as input and predicts, among other outputs, a residual SDF correction $\Delta S(\mathbf{p})$, yielding the final SDF $S_f(\mathbf{p})=S_c(\mathbf{p})+\Delta S(\mathbf{p})$.

The low-capacity coarse branch provides a smooth geometric anchor, whereas the
hash-grid-conditioned residual branch captures local surface corrections.
The reconstructed surface is given by the zero level set of $S_f$, and surface
normals are computed from its gradient:
\begin{equation}
\label{eq:final_sdf_normal}
\hat{\mathbf{n}}(\mathbf{p})
=
\frac{\nabla_{\mathbf{p}} S_f(\mathbf{p})}
{\left\|\nabla_{\mathbf{p}} S_f(\mathbf{p})\right\|_2}.
\end{equation}
The final surface and rendering weights are derived from the refined field
$S_f$. In ShinyNeRF, $\hat{\mathbf{n}}$ is predicted by a dedicated normal branch, whereas in ShinySDF it is computed directly from $\nabla_{\mathbf{p}}S_f$. Since the refined SDF provides coherent
geometry-derived normals, no additional normal-prediction branch is required,
keeping the reflection frame consistent with the reconstructed surface.

\paragraph{Coarse-to-fine SDF consistency}
ShinySDF introduces a loss term to encourage consistency between the coarse and fine SDFs, $S_c$ and $S_f$ respectively.
If the residual SDF field dominates the final zero level set, the coarse
prediction may become weakly aligned with the reconstructed surface. We define
the near-surface sample set as
\begin{equation}
\label{eq:near_surface_set}
\widehat{\mathcal{S}}_f
=
\left\{
\mathbf{p}_i
\;\middle|\;
\left|
\operatorname{sg}
\left(
S_f(\mathbf{p}_i)
\right)
\right|
<
\epsilon_{\mathrm{cf}}
\right\},
\end{equation}
where $\epsilon_{\mathrm{cf}}$ defines the width of the band around the final
zero level set and $\operatorname{sg}(\cdot)$ denotes stop-gradient. The
coarse-to-fine consistency loss is then defined as
\begin{equation}
\label{eq:coarse_fine_loss}
\mathcal{L}_{\mathrm{cf}}
=
\sum_{\mathbf{p}_i \in \widehat{\mathcal{S}}_f}
\operatorname{Smooth}_{\ell_1}
\left(
S_c(\mathbf{p}_i)
-
\operatorname{sg}
\left(
S_f(\mathbf{p}_i)
\right);
\beta
\right),
\end{equation}
where the parameter $\beta>0$ determines the transition between the quadratic and linear regions. The loss encourages the coarse SDF $S_c$ to remain aligned with the final reconstructed surface without propagating gradients to the final SDF target $S_f$.

\paragraph{Hash-grid encoding regularization}
The residual SDF prediction is conditioned on a multiresolution hash-grid encoding, $\psi_{\mathrm{hsh}}(\mathbf{p})$ in Eq.~\eqref{eq:spatial_encoding_sdf_residual}, with a progressive coarse-to-fine activation schedule inspired by Neuralangelo~\cite{li2023neuralangelo}. This encoding increases the capacity of the residual field, allowing it to model local surface corrections that are not captured by the smooth coarse SDF. The progressive activation schedule further encourages the residual branch to first recover low-frequency surface structure before introducing higher-frequency detail.

While the hash-grid encoding is useful for surface refinement, it can also introduce local feature fluctuations that perturb SDF gradients and the local reflection frames. This is particularly harmful for anisotropic appearance, where elongated highlights depend on consistent normal and tangent orientations. To reduce these fluctuations, ShinySDF introduces a local smoothness loss to regularize hash-grid encodings:
\begin{equation}
\label{eq:hash_smoothness_loss}
\mathcal{L}_{\mathrm{h}}
=
\sum_{i}
\left\|
\psi_{\mathrm{hsh}}(\mathbf{p}_i)
-
\psi_{\mathrm{hsh}}(\mathbf{p}'_i)
\right\|_2^2 ,
\end{equation}
where $\mathbf{p}'_i$ is obtained by applying a small random perturbation to $\mathbf{p}_i$ within the local
tangent plane defined by $\hat{\mathbf{n}}(\mathbf{p}_i)$.

\subsection{Training objective}
\label{sec:training_objective}

This section assembles the objective used to train ShinySDF, our best-performing variant. The ShinyNeRF objective is described in Appendix~\ref{sec:app_loss_definitions}. ShinySDF groups its terms into image, geometry, ray-level, and architecture-specific losses. All rendering weights are derived from the final SDF $S_f$, with no separate coarse weights.

The image loss combines the $\ell_1$ and $\ell_2$ photometric terms in Eqs.~\eqref{eq:app_l1_loss} and \eqref{eq:app_l2_loss} and, when foreground masks are available, the accumulated-opacity mask term in Eq.~\eqref{eq:app_msk_loss}:
\begin{equation}
\mathcal{L}_{\mathrm{img}}
=
\lambda_{\ell_1}\mathcal{L}_{\ell_1}
+
\lambda_{\ell_2}\mathcal{L}_{\ell_2}
+
\lambda_{\mathrm{msk}}\mathcal{L}_{\mathrm{msk}}.
\end{equation}

The geometry loss combines the adaptive eikonal term in Eq.~\eqref{eq:app_eik_loss}, applied to both $S_c$ and $S_f$, the coarse-SDF sparsity term in Eq.~\eqref{eq:app_sp_loss}, which suppresses spurious zero-level regions, and the curvature term in Eq.~\eqref{eq:app_curv_loss}, which promotes smooth coarse geometry:
\begin{equation}
\mathcal{L}_{\mathrm{geo}}
=
\lambda_{\mathrm{eik}}\mathcal{L}_{\mathrm{eik}}
+
\lambda_{\mathrm{sp}}\mathcal{L}_{\mathrm{sp}}
+
\lambda_{\mathrm{curv}}\mathcal{L}_{\mathrm{curv}}.
\end{equation}

The ray-level loss combines the accumulated-opacity term in Eq.~\eqref{eq:app_opq_loss} and the per-sample entropy term in Eq.~\eqref{eq:app_ent_loss}, which encourage confident opacity and concentrated rendering contributions, with the distortion term in Eq.~\eqref{eq:app_dist_loss} for compact surface localization and the orientation term in Eq.~\eqref{eq:app_ori_loss} for camera-facing visible samples:
\begin{equation}
\mathcal{L}_{\mathrm{ray}}
=
\lambda_{\mathrm{opq}}\mathcal{L}_{\mathrm{opq}}
+
\lambda_{\mathrm{ent}}\mathcal{L}_{\mathrm{ent}}
+
\lambda_{\mathrm{dist}}\mathcal{L}_{\mathrm{dist}}
+
\lambda_{\mathrm{ori}}\mathcal{L}_{\mathrm{ori}}.
\end{equation}

The architecture-specific loss collects the three ShinySDF regularizers introduced above. Hash-grid smoothness in Eq.~\eqref{eq:hash_smoothness_loss} reduces local feature fluctuations that perturb SDF gradients, coarse-to-fine consistency in Eq.~\eqref{eq:coarse_fine_loss} aligns $S_c$ and $S_f$ near the reconstructed surface, and bottleneck regularization in Eq.~\eqref{eq:bottleneck_regu_loss} discourages shortcut view-dependent appearance:
\begin{equation}
\mathcal{L}_{\mathrm{arch}}
=
\lambda_{\mathrm{h}}\mathcal{L}_{\mathrm{h}}
+
\lambda_{\mathrm{cf}}\mathcal{L}_{\mathrm{cf}}
+
\lambda_{\mathrm{b}}\mathcal{L}_{\mathrm{b}}.
\end{equation}

The complete objective is
\begin{equation}
\mathcal{L}_{\mathrm{ShinySDF}}
=
\mathcal{L}_{\mathrm{img}}
+
\mathcal{L}_{\mathrm{geo}}
+
\mathcal{L}_{\mathrm{ray}}
+
\mathcal{L}_{\mathrm{arch}}.
\label{eq:loss_complete}
\end{equation}

\section{Experiments}
\label{sec:experiments}

ShinySDF and ShinyNeRF are evaluated together with three state-of-the-art methods on synthetic and real-world objects exhibiting isotropic and anisotropic specular reflectance. The comparisons include Ref-NeRF~\cite{verbin2022refnerf}, Spec-Gaussian~\cite{NEURIPS2024_708e0d69}, and AniSDF~\cite{gao2025anisdf}, covering density-based radiance fields, SDF-based surface rendering, and 3D Gaussian Splatting. We also ablate the main regularization terms introduced in ShinySDF.

\subsection{Datasets}
\label{sec:datasets}

\begin{figure*}[t]
\centering
\scriptsize
\setlength{\tabcolsep}{0pt}
\renewcommand{\arraystretch}{1.0}

\newlength{\objw}
\setlength{\objw}{1.45cm}

\newlength{\cellw}
\setlength{\cellw}{1.55cm}

\newlength{\blockw}
\setlength{\blockw}{3.18cm}

\newlength{\sepheight}
\setlength{\sepheight}{3.45cm}

\newcommand{\gtimg}[2]{%
\begin{minipage}[t]{\cellw}
    \centering
    \includegraphics[
        width=\objw,
        height=\objw,
        keepaspectratio
    ]{#1}\\[-2pt]
    {\tiny #2}
\end{minipage}%
}

\newcommand{\datasetname}[1]{%
    {\bfseries #1}\\[1pt]
}

\newcommand{\datasetblock}[2]{%
\begin{minipage}[t]{\blockw}
    \centering
    \vspace{0pt}
    \datasetname{#1}
    #2
\end{minipage}%
}

\newcommand{\hardsep}{%
\begin{minipage}[t]{0.22cm}
    \centering
    \vspace{0.25em}
    \rule{0.40pt}{\sepheight}
\end{minipage}%
}

\newcommand{\dotsep}{%
\begin{minipage}[t]{0.24cm}
    \centering
    \vspace{0.25em}
    \begin{tikzpicture}
        \draw[densely dotted, line width=0.45pt] (0,0) -- (0,\sepheight);
    \end{tikzpicture}
\end{minipage}%
}

\resizebox{\textwidth}{!}{%
\begin{tabular}{@{}c@{}c@{}c@{}c@{}c@{}c@{}c@{}c@{}c@{}}

\multicolumn{5}{c}{\bfseries Synthetic datasets}
&
\multicolumn{1}{c}{}
&
\multicolumn{3}{c}{\bfseries Real-world object datasets}
\\[3pt]

\datasetblock{ASD}{
    \begin{tabular}{@{}c@{\hspace{1pt}}c@{}}
    \gtimg{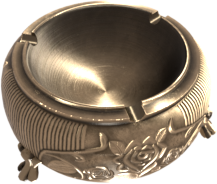}{Ashtray} &
    \gtimg{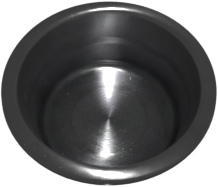}{Dishes} \\[4pt]
    \gtimg{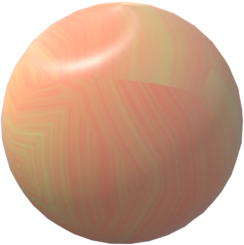}{Jupyter} &
    \gtimg{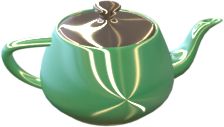}{Teapot}
    \end{tabular}
}
&
\dotsep
&
\datasetblock{ASPH}{
    \begin{tabular}{@{}c@{\hspace{1pt}}c@{}}
    \gtimg{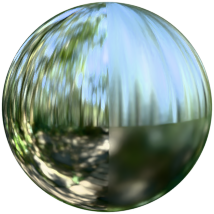}{Forest} &
    \gtimg{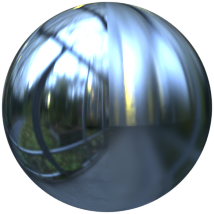}{Glass} \\[6pt]
    \gtimg{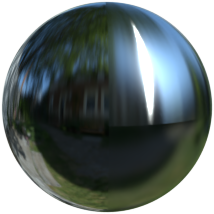}{Home} &
    \gtimg{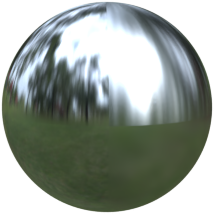}{Picnic}
    \end{tabular}
}
&
\dotsep
&
\datasetblock{CHAO}{
    \vspace{0.80cm}
    \begin{tabular}{@{}c@{\hspace{1pt}}c@{}}
    \gtimg{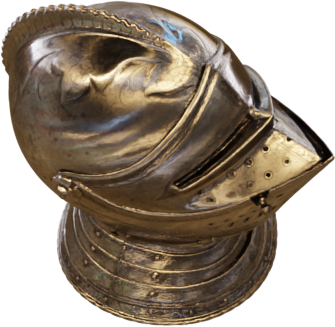}{Helmet} &
    \gtimg{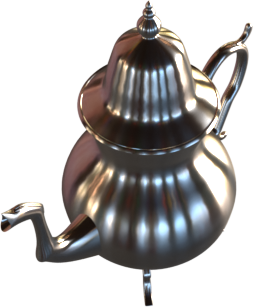}{Teapot}
    \end{tabular}
}
&
\hardsep
&
\datasetblock{DHUB}{
    \begin{tabular}{@{}c@{\hspace{1pt}}c@{}}
    \gtimg{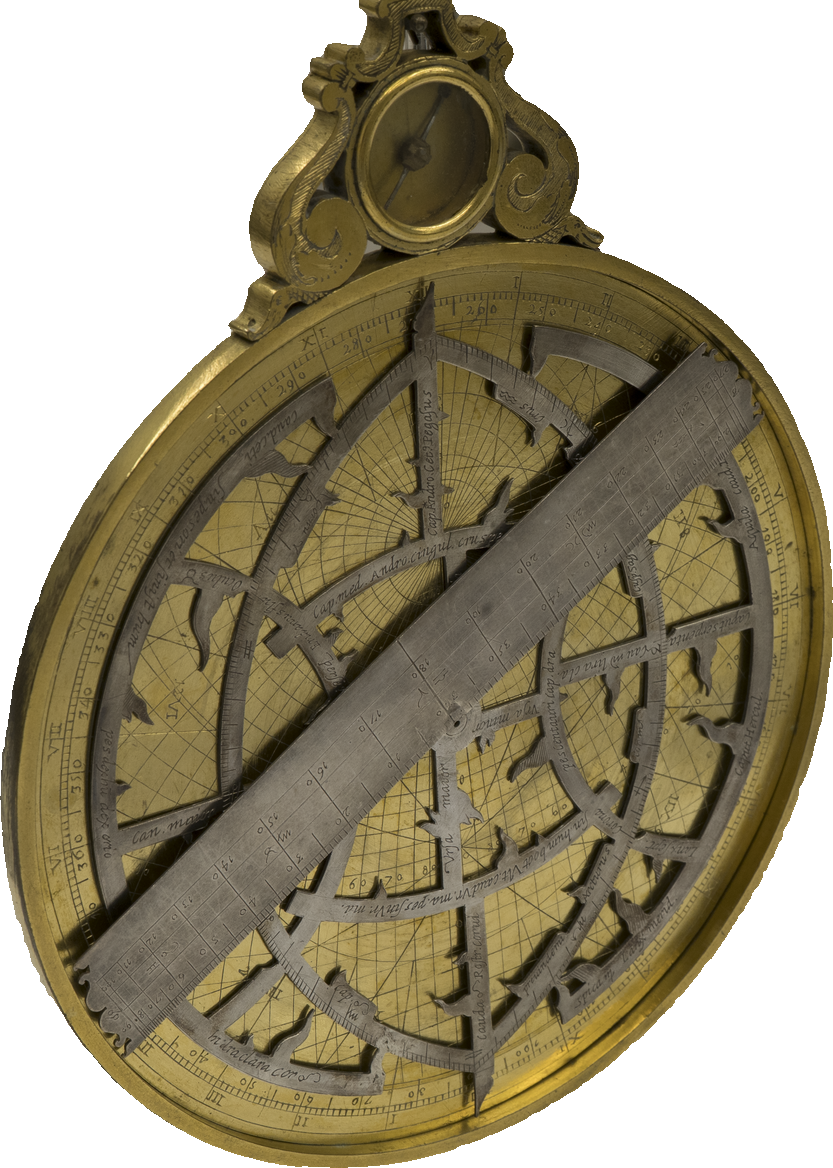}{Astrolabe} &
    \gtimg{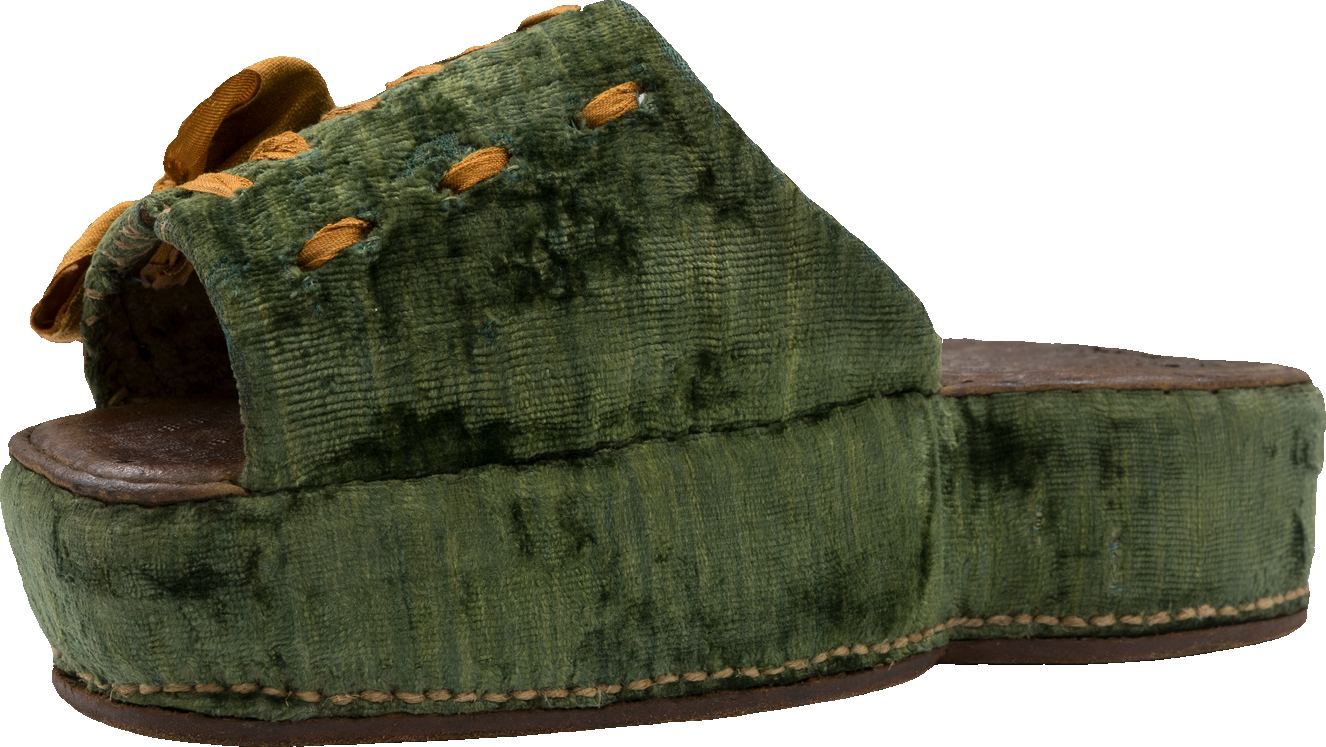}{Shoe} \\[6pt]
    \gtimg{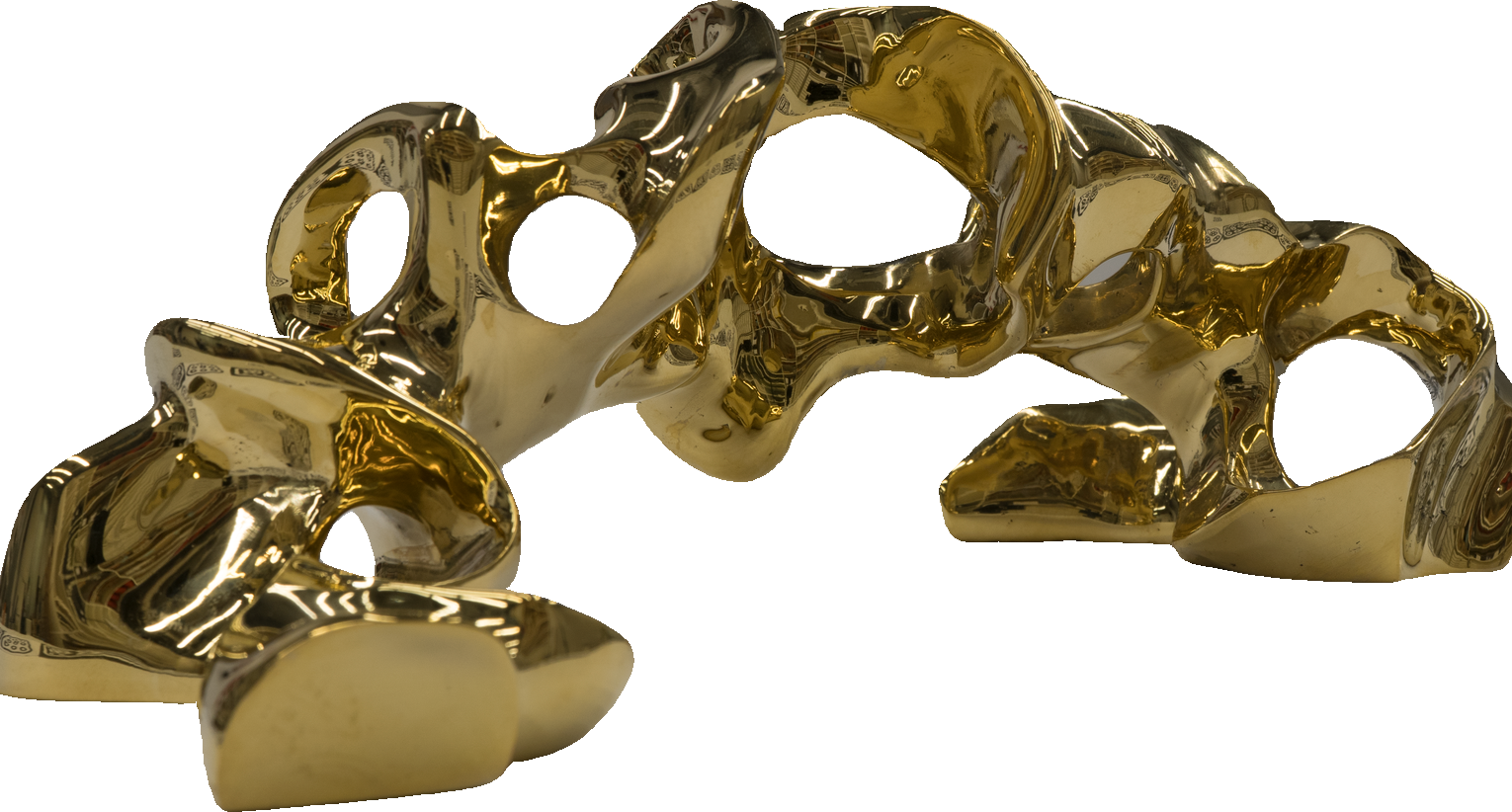}{Door handle} &
    \gtimg{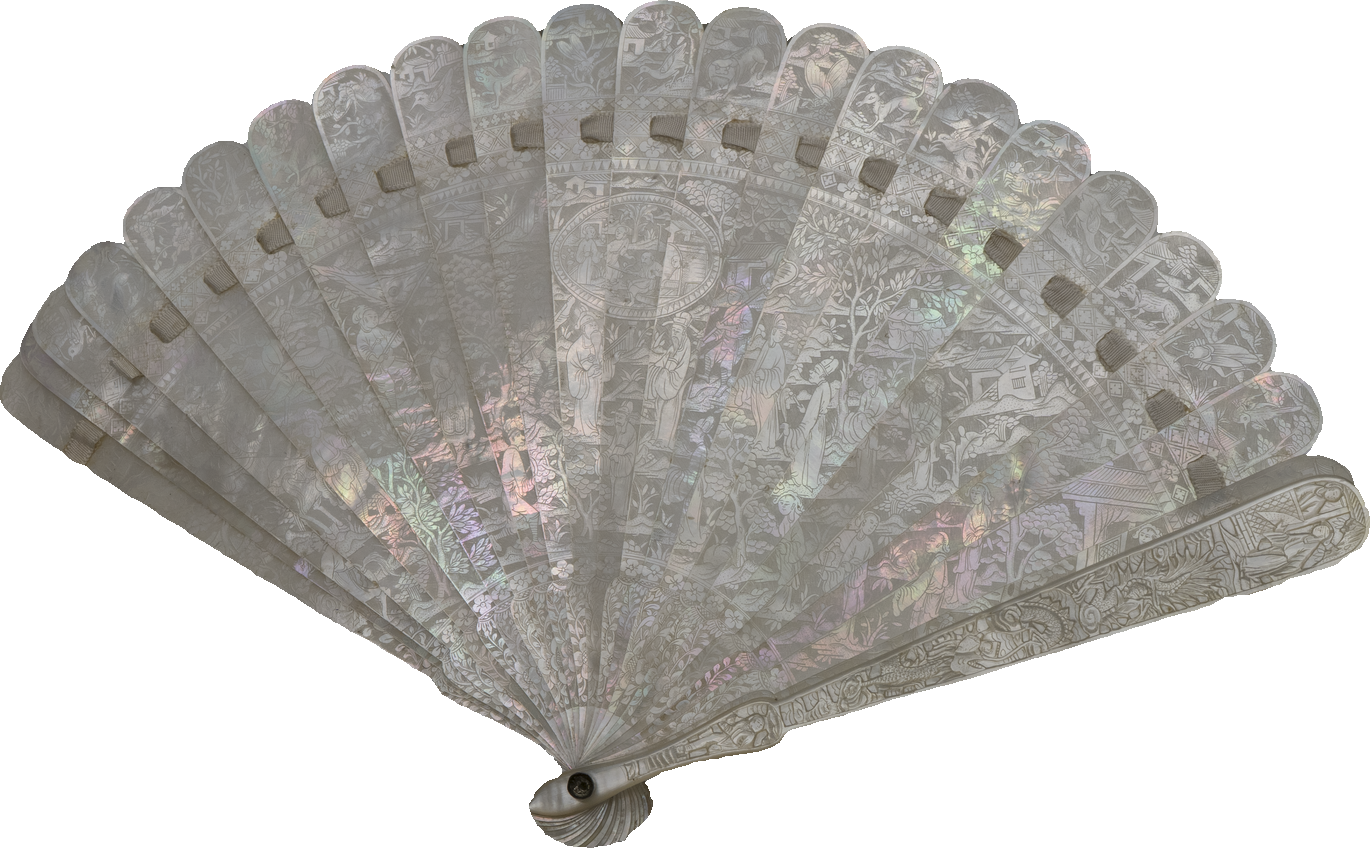}{Fan}
    \end{tabular}
}
&
\dotsep
&
\datasetblock{AERO}{
    \begin{tabular}{@{}c@{\hspace{1pt}}c@{}}
    \gtimg{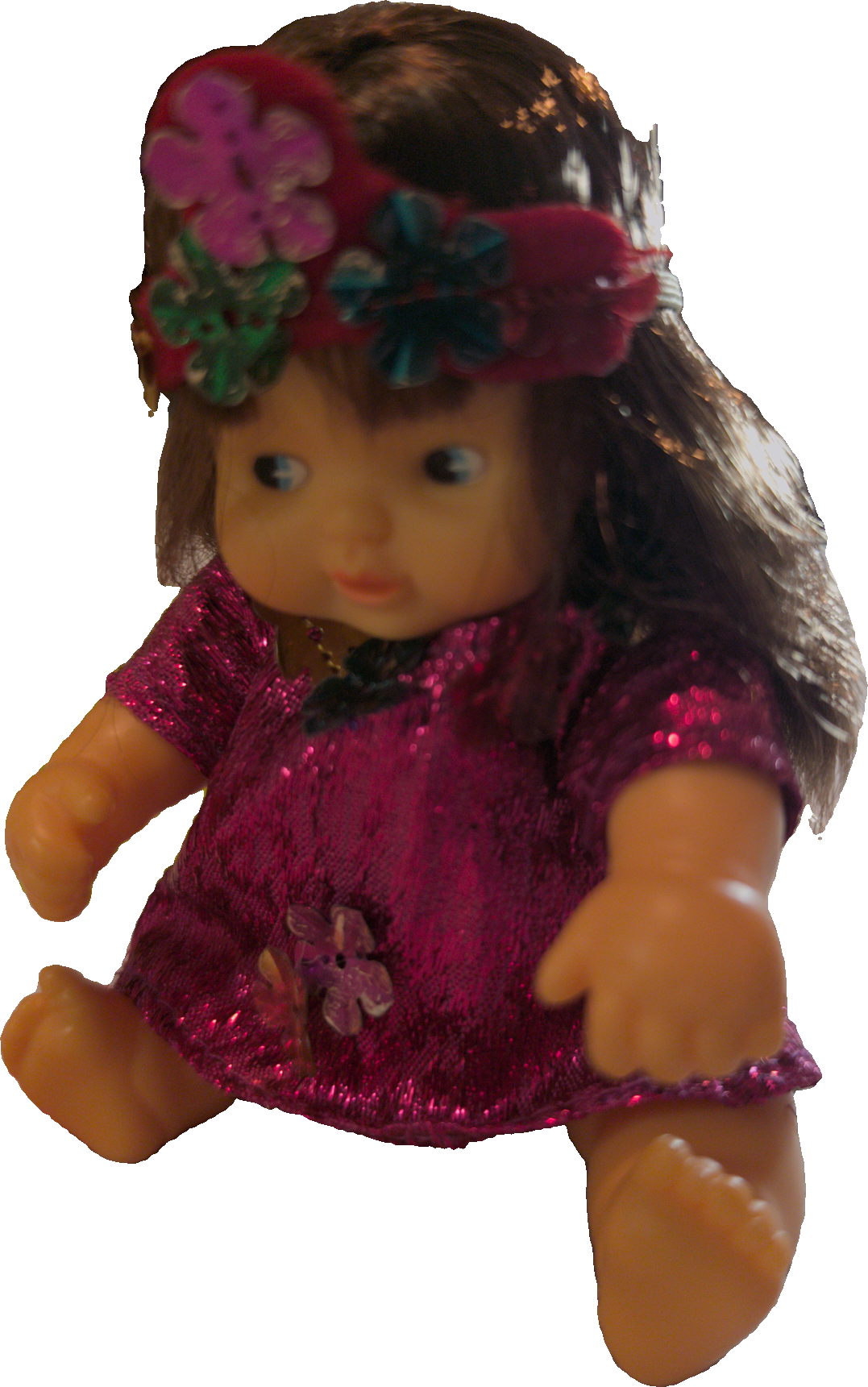}{Doll} &
    \gtimg{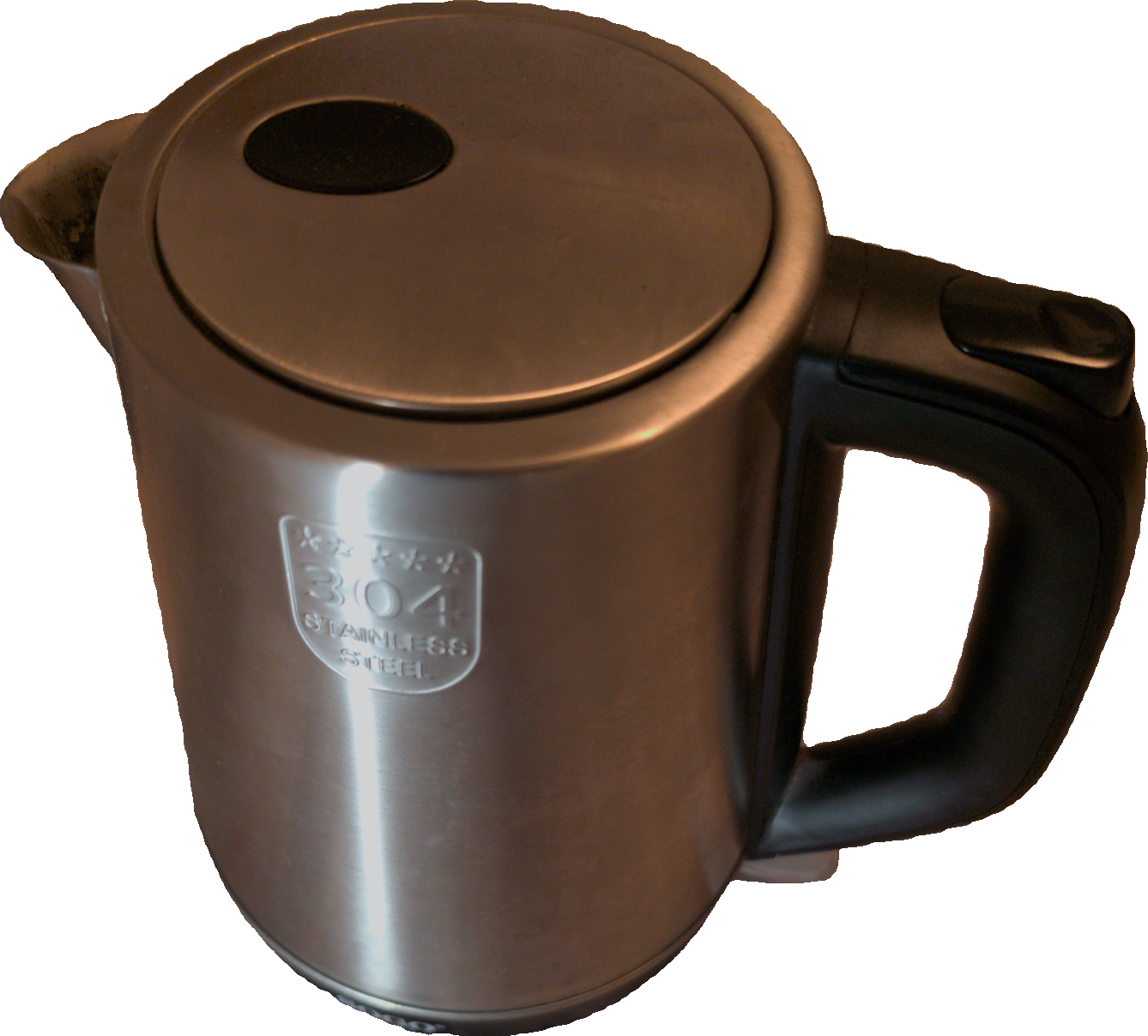}{Kettle} \\[1pt]
    \multicolumn{2}{c}{%
        \gtimg{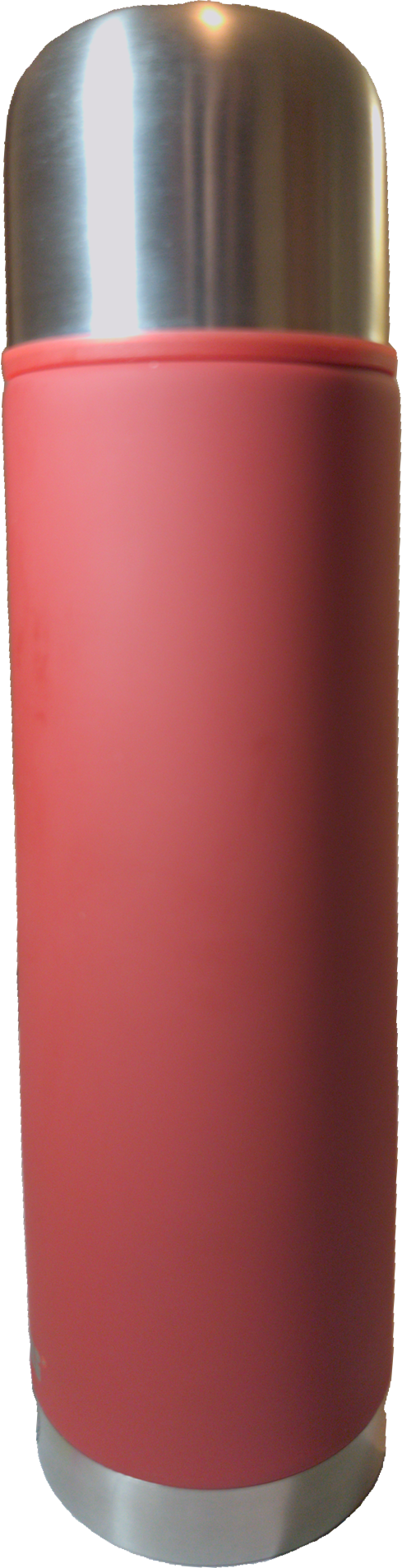}{Thermos}%
    }
    \end{tabular}
}

\end{tabular}%
}

\caption{
Representative ground-truth views of all objects used in the experiments, grouped by dataset.
}
\label{fig:gt_all_objects}
\end{figure*}

We evaluate five complementary datasets comprising 17 scenes. The three synthetic datasets provide geometric and material ground truth for controlled quantitative analysis, whereas DHUB and AERO are new real-world collections of museum and everyday objects introduced in this work and captured under practical conditions to evaluate image reconstruction and surface coherence. Synthetic scenes use 68 training and 33 held-out test views with fixed camera intrinsics. The real-world splits are specified below, and their intrinsics are estimated per view during calibration. Figure~\ref{fig:gt_all_objects} shows representative views of all objects.

\noindent\textbf{\textit{Anisotropic Synthetic Dataset (ASD).}} ASD contains four synthetic objects introduced in Spec-Gaussian~\cite{NEURIPS2024_708e0d69}, exhibiting pronounced specular and anisotropic appearance under direct point lighting and approximately homogeneous anisotropic material parameters. Since the original release provides 3D assets and RGB renderings but no ground-truth normal or tangent maps, we re-render the same objects and materials from new Blender camera views to obtain RGB, normal, and tangent maps at $270{\times}270$ pixels. ASD evaluates different geometries under controlled illumination and relatively uniform anisotropic reflectance\footnote{The ASD scenes used in our evaluation are: \textit{teapot}, \textit{ashtray}, \textit{jupyter}, and \textit{dishes}.}.

\noindent\textbf{\textit{Anisotropic Spheres (ASPH).}} ASPH contains four synthetic sphere scenes designed to isolate anisotropic reflectance from geometric complexity. They share the same geometry and spatially varying anisotropy, concentration, and tangent-orientation maps, but use different environment maps that alter the reflection patterns while preserving the underlying material structure. Their known simple geometry enables direct analysis of material recovery and anisotropic appearance under varying illumination. All RGB views and auxiliary maps are rendered at $270{\times}270$ pixels.

\noindent\textbf{\textit{Cultural Heritage Anisotropic Objects (CHAO).}} CHAO contains two synthetic cultural-heritage objects, a Moroccan barad teapot and a German medieval helmet, with challenging geometry and strong anisotropic specularities. They are rendered under environment illumination at $512{\times}512$ pixels with ground-truth geometric and material maps. CHAO complements ASD and ASPH by evaluating more realistic shapes and spatially complex anisotropic appearance. The 3D assets were obtained from the Sketchfab catalog\footnote{\textcolor{blue}{\url{https://sketchfab.com}}.}.

\noindent\textbf{\textit{DHub Objects (DHUB).}} DHUB is a real-world museum-object dataset introduced in this work and captured from the collection of the Design Museum of Barcelona (DHub)\footnote{\textcolor{blue}{\url{https://www.dissenyhub.barcelona/en}}.}. It contains four cultural and design heritage objects: a metallic astrolabe with engraved detail, a sixteenth-century velvet shoe, a folding fan made of carved mother-of-pearl, and a metallic door handle by Gaudí. DHUB evaluates reconstruction and surface coherence across isotropic and anisotropic materials under practical museum-capture conditions. Images are captured at $2000{\times}1333$ pixels. The astrolabe, shoe, and door handle use 54 training and 26 test views, while the front-only fan uses 33 training and 10 test views.

\noindent\textbf{\textit{Anisotropic Everyday Real Objects (AERO).}} AERO is a real-world dataset introduced in this work containing a doll, a metallic thermos, and an electric kettle with anisotropic appearance. It complements DHUB by evaluating everyday objects with diverse materials, shapes, and direction-dependent surface effects. Multiple direct light sources remain fixed in position and intensity throughout each capture, producing challenging view-dependent highlights under static illumination. Images are captured at $1530{\times}2040$ pixels with 80 training and 40 test views per object and are downsampled by a factor of two during training.

\subsection{Evaluation metrics}
\label{sec:evaluation_metrics}

All quantitative metrics are computed over the foreground object region, excluding background pixels. Image quality is measured using PSNR, SSIM~\cite{wang2004ssim}, and LPIPS~\cite{zhang2018lpips}. For datasets with ground-truth geometric reference maps, we report Mean Angular Error (MAE) in degrees between the ground-truth reference directions and the corresponding normal or tangent estimates produced by each method.

ShinySDF normals are computed directly from the gradient of the final SDF field $S_f$. For AniSDF and Spec-Gaussian, we evaluate the normal estimates produced by their original implementations. Ref-NeRF and ShinyNeRF provide both geometry-derived and predicted normals. For these two methods, we evaluate the predicted normals, which achieve lower angular errors than their geometry-derived counterparts.

Tangent MAE is reported only for methods that explicitly estimate tangent directions and is computed up to sign, since $\hat{\mathbf{t}}$ and $-\hat{\mathbf{t}}$ represent the same unoriented anisotropic axis. For ASPH, tangent error is evaluated only over foreground pixels with ground-truth anisotropy strength $e_{\mathrm{gt}}>0.05$, since tangent orientation is not defined in approximately isotropic regions. No anisotropy mask is applied to ASD or CHAO, whose evaluated foreground materials are anisotropic throughout.

\subsection{Results}
\label{sec:results}

\begin{table}[t]
\centering
\setlength{\tabcolsep}{4pt}
\renewcommand{\arraystretch}{1.4}
\resizebox{\columnwidth}{!}{%
\begin{tabular}{c|c|ccc|cc}
\hline
\rule{0pt}{2.4ex}
& \multirow{2}{*}{Method}
& \multicolumn{3}{c|}{RGB metrics}
& \multicolumn{2}{c}{MAE ($^\circ$)} \\
&
& PSNR $\uparrow$
& SSIM $\uparrow$
& LPIPS $\downarrow$
& Normal $\downarrow$
& Tangent $\downarrow$ \\
\hline
\multirow{5}{*}{\rotatebox[origin=c]{90}{ASD}}
  & Ref-NeRF      & 29.51 & 0.851 & 0.259 & 23.83 & - \\
  & Spec-Gaussian & 30.66 & \second{0.941} & \best{0.118} & 52.75 & -  \\
  & AniSDF        & \second{32.23} & 0.930 & 0.185 & \second{16.23} & - \\
  & ShinyNeRF     & \best{32.66} & 0.938 & 0.176 & 23.61 & \second{34.32} \\
  & ShinySDF      & 32.09 & \best{0.957} & \second{0.156} & \best{15.26} & \best{23.70} \\
\hline
\multirow{5}{*}{\rotatebox[origin=c]{90}{ASPH}}
  & Ref-NeRF      & 29.93 & 0.929 & 0.144 & 2.16 & - \\
  & Spec-Gaussian & 29.15 & 0.914 & 0.123 & 56.53 & -  \\
  & AniSDF        & 28.21 & 0.867 & 0.224 & \second{1.11} & -  \\
  & ShinyNeRF     & \best{36.42} & \second{0.971} & \second{0.102} & 1.33 & \best{1.36} \\
  & ShinySDF      & \second{34.83} & \best{0.972} & \best{0.099} & \best{0.86} & \second{1.99} \\
\hline
\multirow{5}{*}{\rotatebox[origin=c]{90}{CHAO}}
  & Ref-NeRF      & 23.72 & 0.799 & 0.257 & 35.58 & - \\
  & Spec-Gaussian & 23.78 & \second{0.854} & \second{0.174} & 51.88 & -  \\
  & AniSDF        & \second{26.01} & 0.850 & 0.206 & \second{7.75} & -  \\
  & ShinyNeRF     & 25.31 & 0.847 & 0.207 & 11.46 & \second{35.28} \\
  & ShinySDF      & \best{27.35} & \best{0.901} & \best{0.166} & \best{6.67} & \best{12.29} \\
\hline
\end{tabular}
    }

\vspace{0.45em}

{
\scriptsize
\setlength{\tabcolsep}{6pt}
\renewcommand{\arraystretch}{1.1}
\makebox[\columnwidth][c]{%
\begin{tabular}{lcc}
\hline
\multicolumn{3}{c}{\textit{Ranking summary: RGB and normal metrics}} \\
\hline
Method
& \textbf{\textcolor{best_color}{1st}}
& \textbf{\textcolor{second_color}{2nd}} \\
\hline
ShinySDF      & \bestcount{9} & \secondcount{2} \\
ShinyNeRF     & \bestcount{2}  & \secondcount{2} \\
Spec-Gaussian & \bestcount{1}  & \secondcount{3} \\
AniSDF        & \bestcount{0}  & \secondcount{5} \\
Ref-NeRF      & \bestcount{0}  & \secondcount{0} \\
\hline
\end{tabular}
}
}

\caption{Quantitative results on the synthetic ASD, ASPH, and CHAO datasets. We report RGB metrics and angular MAE for normals and tangents. \best{Green} and \second{orange} denote the best and second-best results. The ranking counts first- and second-place RGB and normal results only because tangent estimates are available only for ShinyNeRF and ShinySDF.}
\label{tab:quantitative_results1}
\end{table}

\begin{figure}[t]
  \centering
  \scriptsize
  \setlength{\tabcolsep}{1.2pt}
  \renewcommand{\arraystretch}{1.0}

  \setlength{\aboverulesep}{0.10em}
  \setlength{\belowrulesep}{0.12em}
  \setlength{\cmidrulewidth}{0.25pt}

  \newcommand{\objectsep}{%
    \\[-0.05em]%
    \cmidrule(l{0.34\columnwidth}r{0.34\columnwidth}){2-6}
    \\[-0.75em]%
  }

  \newcommand{\figw}{0.18\columnwidth}

  \newcommand{\rowlabel}[1]{%
    \begin{tabular}[c]{@{}c@{}}
      \rotatebox[origin=c]{90}{\scriptsize #1}
    \end{tabular}%
  }

  \newcommand{\twoteapotGT}[1]{%
    \begin{tabular}[c]{@{}c@{}}
      \imgwithbboxpixels{%
        \includegraphics[
          width=\figw,
          keepaspectratio,
          clip,
          trim=28 80 20 50
        ]{#1}%
      }{222}{140}{72}{40}{152}{120}\\[-0.1em]
      \includegraphics[
        width=\figw,
        bb=0 0 270 270,
        viewport=100bp 100bp 180bp 180bp,
        clip
      ]{#1}
    \end{tabular}%
  }

  \newcommand{\twoteapot}[1]{%
    \begin{tabular}[c]{@{}c@{}}
      \includegraphics[
        width=\figw,
        keepaspectratio,
        clip,
        trim=28 80 20 50
      ]{#1}\\[-0.1em]
      \includegraphics[
        width=\figw,
        bb=0 0 270 270,
        viewport=100bp 100bp 180bp 180bp,
        clip
      ]{#1}
    \end{tabular}%
  }

  \newcommand{\twodishesGT}[1]{%
    \begin{tabular}[c]{@{}c@{}}
      \imgwithbboxpixels{%
        \includegraphics[
          width=\figw,
          keepaspectratio
        ]{#1}%
      }{190}{168}{64}{83}{130}{144}\\[-0.1em]
      \includegraphics[
        width=\figw,
        bb=0 0 190 168,
        viewport=64bp 24bp 130bp 85bp,
        clip
      ]{#1}
    \end{tabular}%
  }

  \newcommand{\twodishes}[1]{%
    \begin{tabular}[c]{@{}c@{}}
      \includegraphics[
        width=\figw,
        keepaspectratio
      ]{#1}\\[-0.1em]
      \includegraphics[
        width=\figw,
        bb=0 0 190 168,
        viewport=64bp 24bp 130bp 85bp,
        clip
      ]{#1}
    \end{tabular}%
  }

    \begin{tabular}{
      @{}
      c
      @{\hspace{0.2cm}}
      c
      @{\hspace{0.2cm}}
      c
      @{\hspace{0.2cm}}
      c
      @{\hspace{0.2cm}}
      c
      @{\hspace{0.05cm}}
      c
      @{}
    }

  & \scriptsize GT
  & \scriptsize AniSDF
  & \scriptsize Spec-GS
  & \scriptsize ShinySDF
  & \scriptsize ShinyNeRF
  \\[2pt]

  \rowlabel{RGB}
  &
  \twoteapotGT{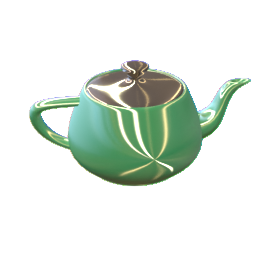}
  &
  \twoteapot{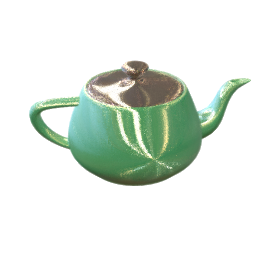}
  &
  \twoteapot{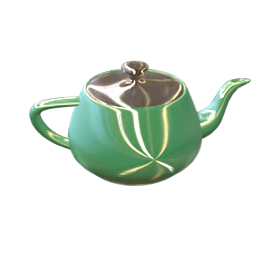}
  &
  \twoteapot{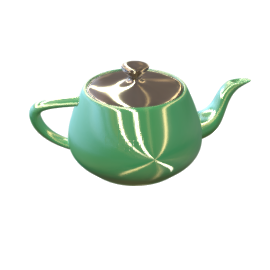}
  &
  \twoteapot{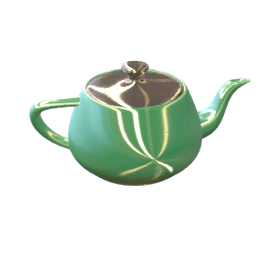}
  \\[2pt]

  \rowlabel{Normal $\hat{\mathbf{n}}$}
  &
  \twoteapotGT{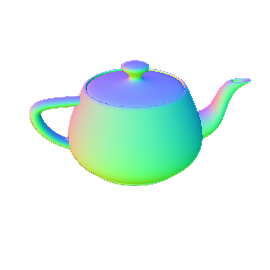}
  &
  \twoteapot{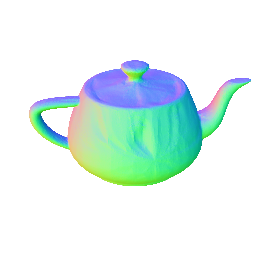}
  &
  \twoteapot{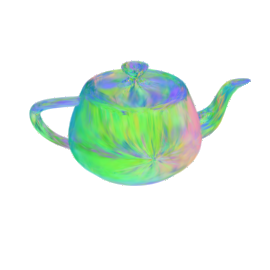}
  &
  \twoteapot{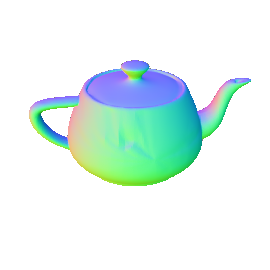}
  &
  \twoteapot{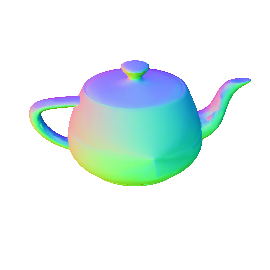}
  \objectsep

  \rowlabel{RGB}
  &
  \twodishesGT{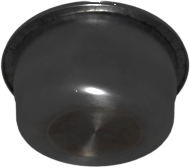}
  &
  \twodishes{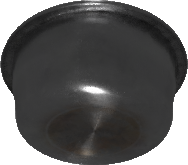}
  &
  \twodishes{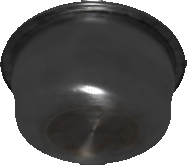}
  &
  \twodishes{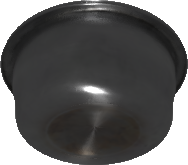}
  &
  \twodishes{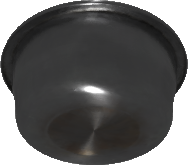}
  \\[2pt]

  \rowlabel{Normal $\hat{\mathbf{n}}$}
  &
  \twodishesGT{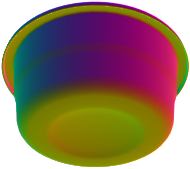}
  &
  \twodishes{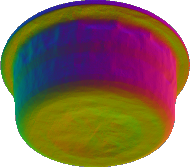}
  &
  \twodishes{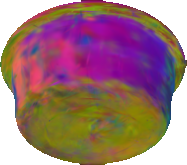}
  &
  \twodishes{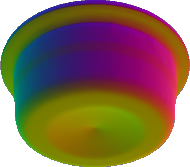}
  &
  \twodishes{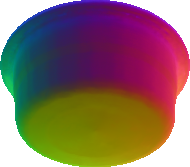}
  \\

  \end{tabular}

    \caption{Qualitative comparison of RGB renderings and normal maps $\hat{\mathbf{n}}$ among methods that explicitly model anisotropic appearance. Each example shows the full rendering followed by a zoomed-in crop. Top to bottom: \textit{teapot} and \textit{dishes} from ASD. Spec-GS denotes Spec-Gaussian.}
  \label{fig:synthetic_objects_comparison}
\end{figure}

\noindent\textbf{Synthetic-object evaluation.}
Table~\ref{tab:quantitative_results1} shows that ShinySDF leads the ranking summary and obtains the lowest normal error on all three datasets. The strongest result occurs on CHAO, where it ranks first across all reported metrics despite the complex geometry and spatially varying reflective appearance. Across ASD and ASPH, the RGB differences are more mixed, but the consistent normal gains indicate that the main benefit of the SDF formulation lies in recovering a more accurate surface rather than merely improving image-space fitting.

ShinySDF also improves tangent-orientation recovery on the more geometrically complex ASD and CHAO datasets. The largest gain occurs on CHAO, where tangent MAE decreases from $35.28^\circ$ to $12.29^\circ$ relative to ShinyNeRF. Both methods recover the tangent field accurately on the simpler ASPH spheres. This is consistent with the hypothesis that SDF-derived normals improve tangent-orientation recovery on geometrically complex objects.

Figure~\ref{fig:synthetic_objects_comparison} shows similar or sharper RGB renderings than ShinyNeRF, together with cleaner normal maps and better-preserved boundary detail. Compared with AniSDF, ShinySDF exhibits less high-frequency normal noise and greater local coherence. Its normal map for the ASD \textit{teapot} still shows a mild deformation, possibly related to the high-capacity hash-grid representation, but remains substantially cleaner than that of AniSDF.

Overall, ShinySDF improves surface accuracy while outperforming ShinyNeRF on most image-quality metrics. The subsequent real-object evaluation therefore focuses on AniSDF, the closest competing surface-based method.

\begin{table}[t]
\centering
\setlength{\tabcolsep}{4pt}
\renewcommand{\arraystretch}{1.2}
\newcommand{\realrowstrut}{\rule[-1.2ex]{0pt}{4.2ex}}

\begin{tabular*}{\columnwidth}{@{}c@{\hspace{4pt}}|@{\hspace{6pt}}l@{\extracolsep{\fill}}ccc@{}}
\hline
\rule{0pt}{2.4ex}
& Method
& PSNR $\uparrow$
& SSIM $\uparrow$
& LPIPS $\downarrow$ \\
\hline

\multirow{2}{*}{\rotatebox[origin=c]{90}{DHUB}}
  & \realrowstrut AniSDF   & \best{21.95} & \best{0.683} & \best{0.357} \\
  & \realrowstrut ShinySDF & 21.91        & 0.650        & 0.409 \\
\hline

\multirow{2}{*}{\rotatebox[origin=c]{90}{AERO}}
  & \realrowstrut AniSDF   & 22.27        & 0.690        & \best{0.408} \\
  & \realrowstrut ShinySDF & \best{22.73} & \best{0.696} & 0.421 \\
\hline
\end{tabular*}

\caption{Quantitative evaluation on the real-object DHUB and AERO datasets. We
report RGB rendering metrics only, since ground-truth geometry and tangent
annotations are not available for real captures.}
\label{tab:real_quantitative_results}
\end{table}

\captionsetup{skip=8pt}
\begin{figure*}[t]
\centering
\scriptsize
\setlength{\tabcolsep}{1.0pt}
\renewcommand{\arraystretch}{1.03}

\setlength{\aboverulesep}{0.10em}
\setlength{\belowrulesep}{0.12em}
\setlength{\cmidrulewidth}{0.25pt}

\newcommand{\realobjectscomparisonsep}{%
  \\[0.05em]%
  \noalign{\vskip 1.2pt}%
  \cmidrule(l{0.32\textwidth}r{0.32\textwidth}){2-8}
  \noalign{\vskip 1.2pt}%
  \\[-0.7em]%
}

\begin{tabular}{@{}c@{\hspace{2pt}}ccc@{\hspace{5pt}}cc@{\hspace{5pt}}cc}

& \multicolumn{3}{c}{\scriptsize RGB}
& \multicolumn{2}{c}{\scriptsize Normal $\hat{\mathbf{n}}$}
& \multicolumn{2}{c}{\scriptsize Mesh} \\
\cmidrule(lr){2-4}
\cmidrule(lr){5-6}
\cmidrule(lr){7-8}

& \hspace{-4pt}\scriptsize GT
& \hspace{-4pt}\scriptsize AniSDF
& \hspace{-4pt}\scriptsize ShinySDF
& \hspace{-4pt}\scriptsize AniSDF
& \hspace{-4pt}\scriptsize ShinySDF
& \hspace{-4pt}\scriptsize AniSDF
& \hspace{-4pt}\scriptsize ShinySDF \\[2pt]

\multirow{2}{*}[4.5em]{\rotatebox[origin=c]{90}{\scriptsize \textit{Astrolabe} (DHUB)}}
& \imgwithbboxpixels{%
    \includegraphics[width=0.134\textwidth]{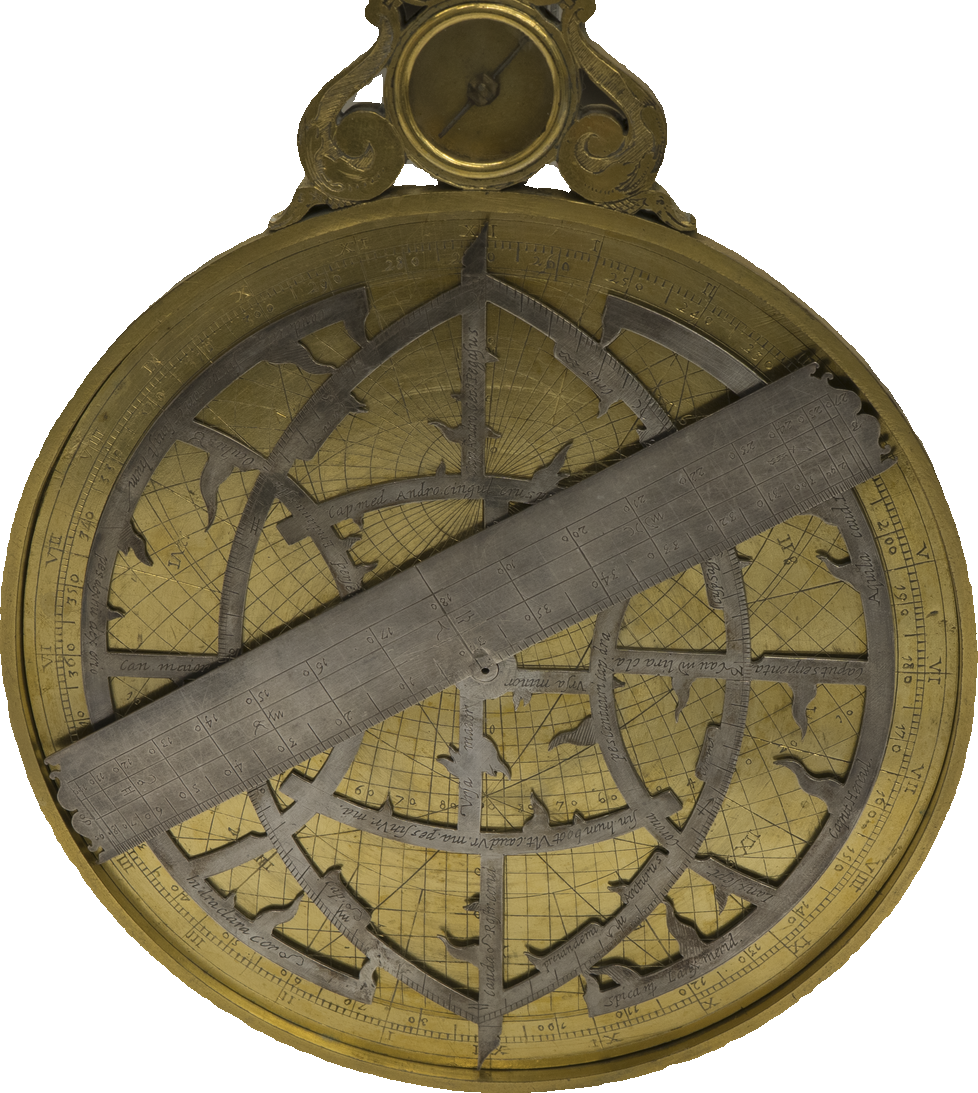}%
  }{978}{1093}{302}{678}{615}{936}
& \includegraphics[width=0.134\textwidth]{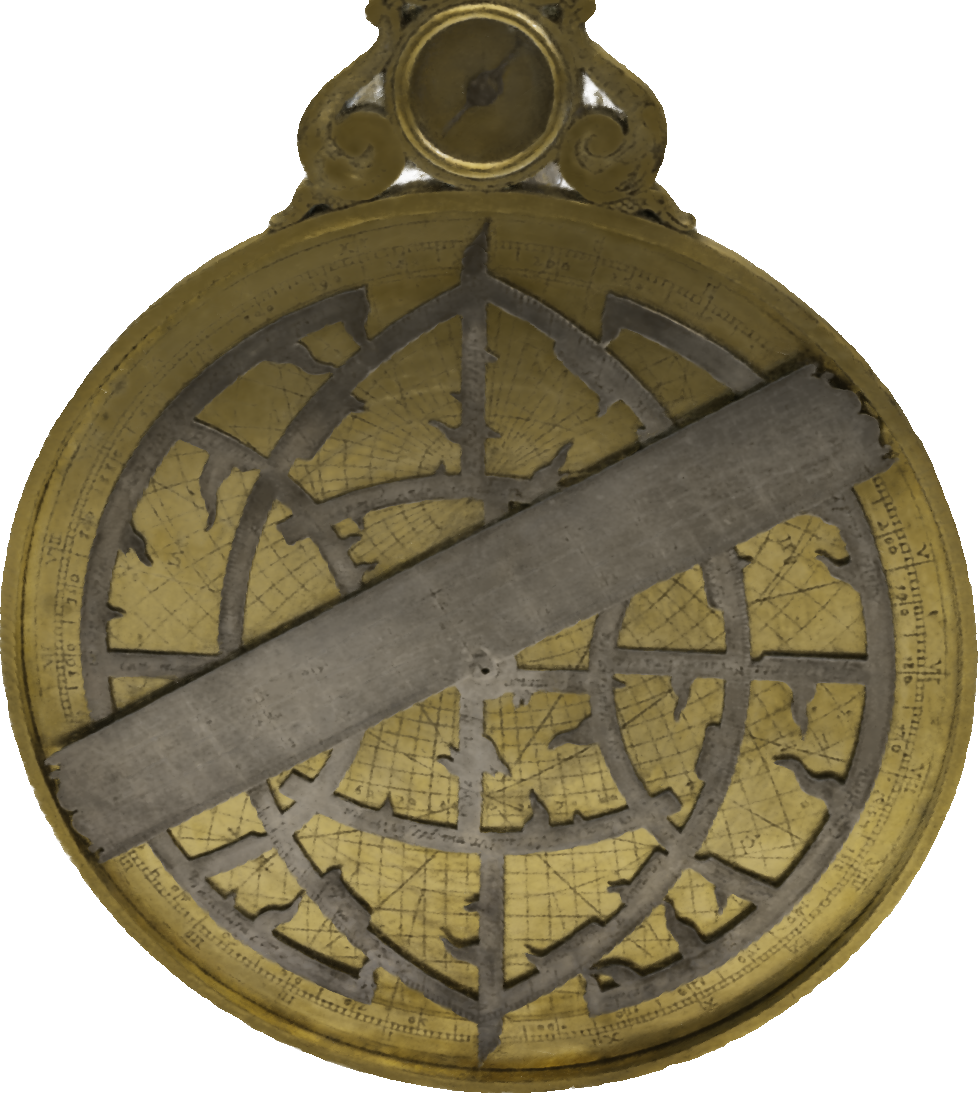}
& \includegraphics[width=0.134\textwidth]{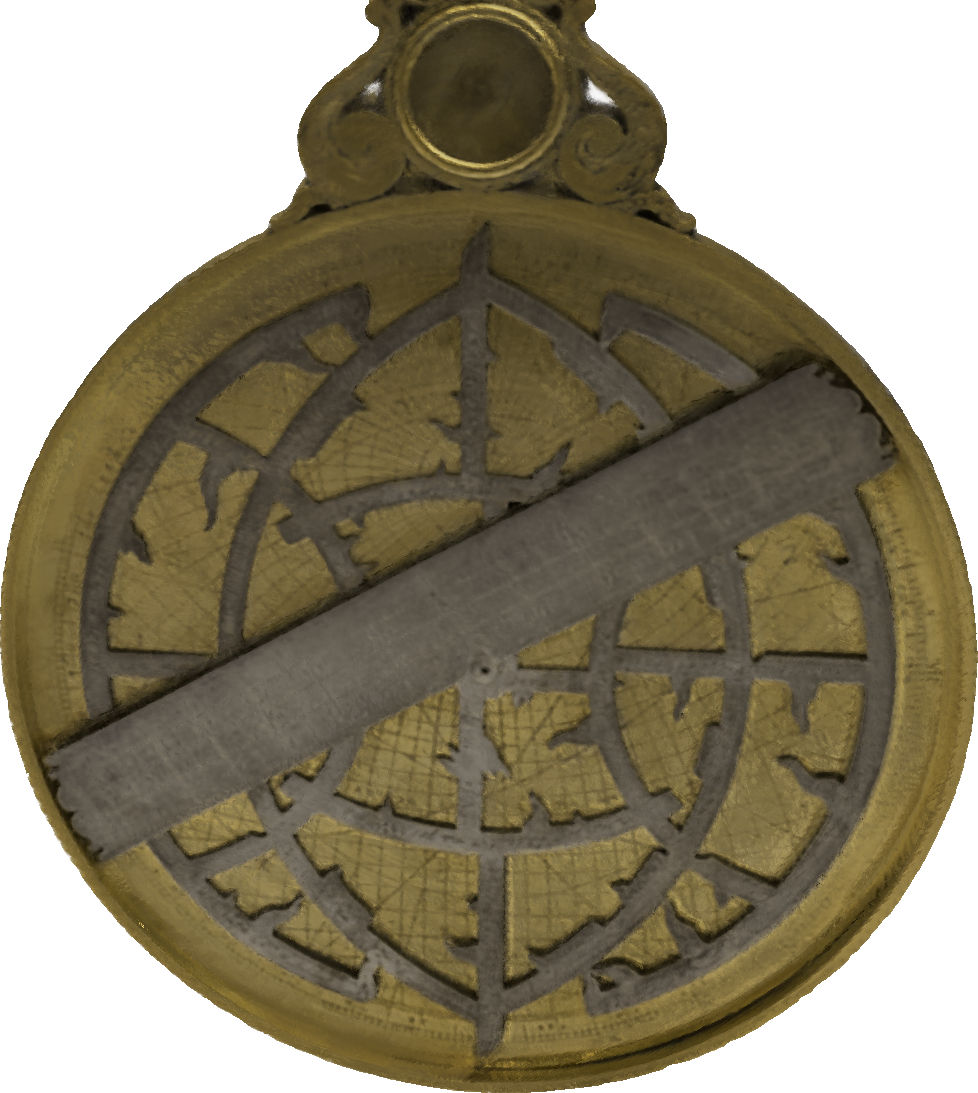}
& \includegraphics[width=0.134\textwidth]{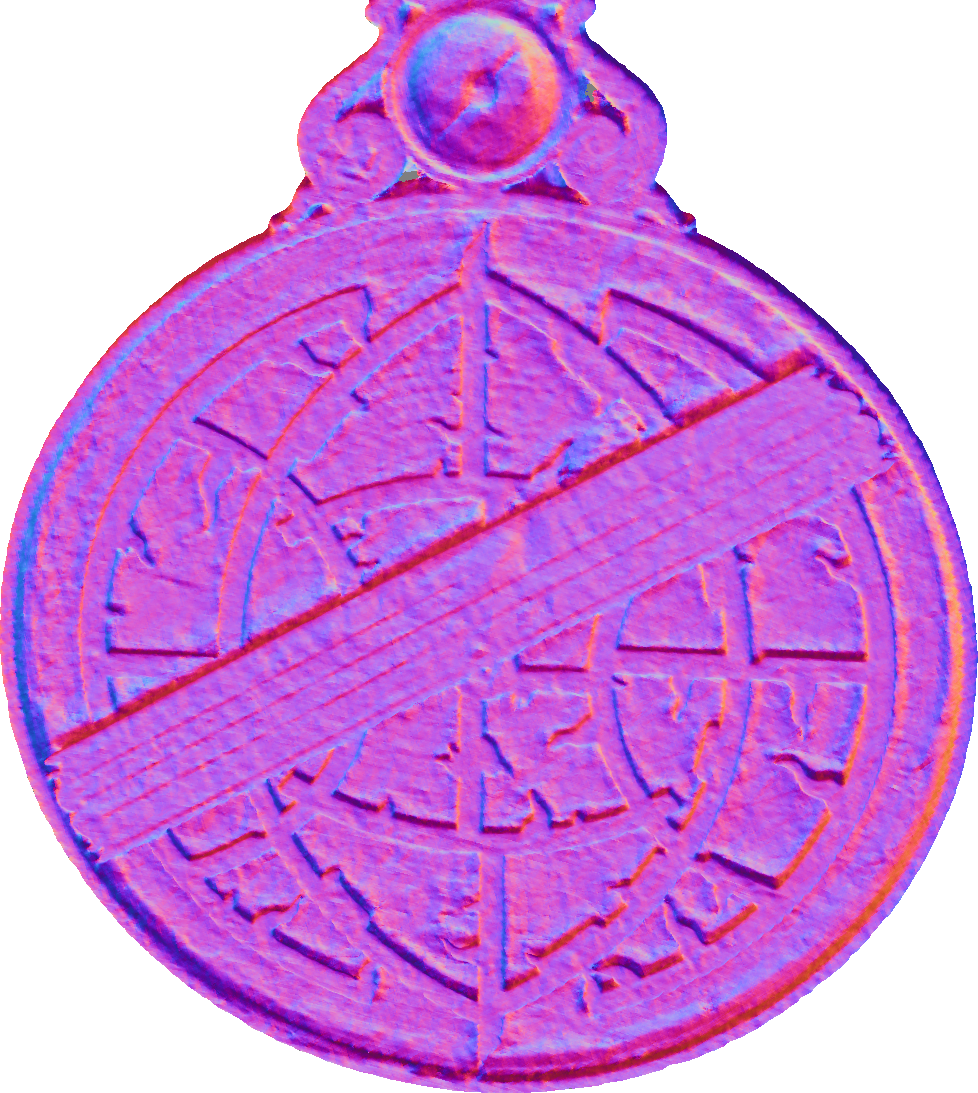}
& \includegraphics[width=0.134\textwidth]{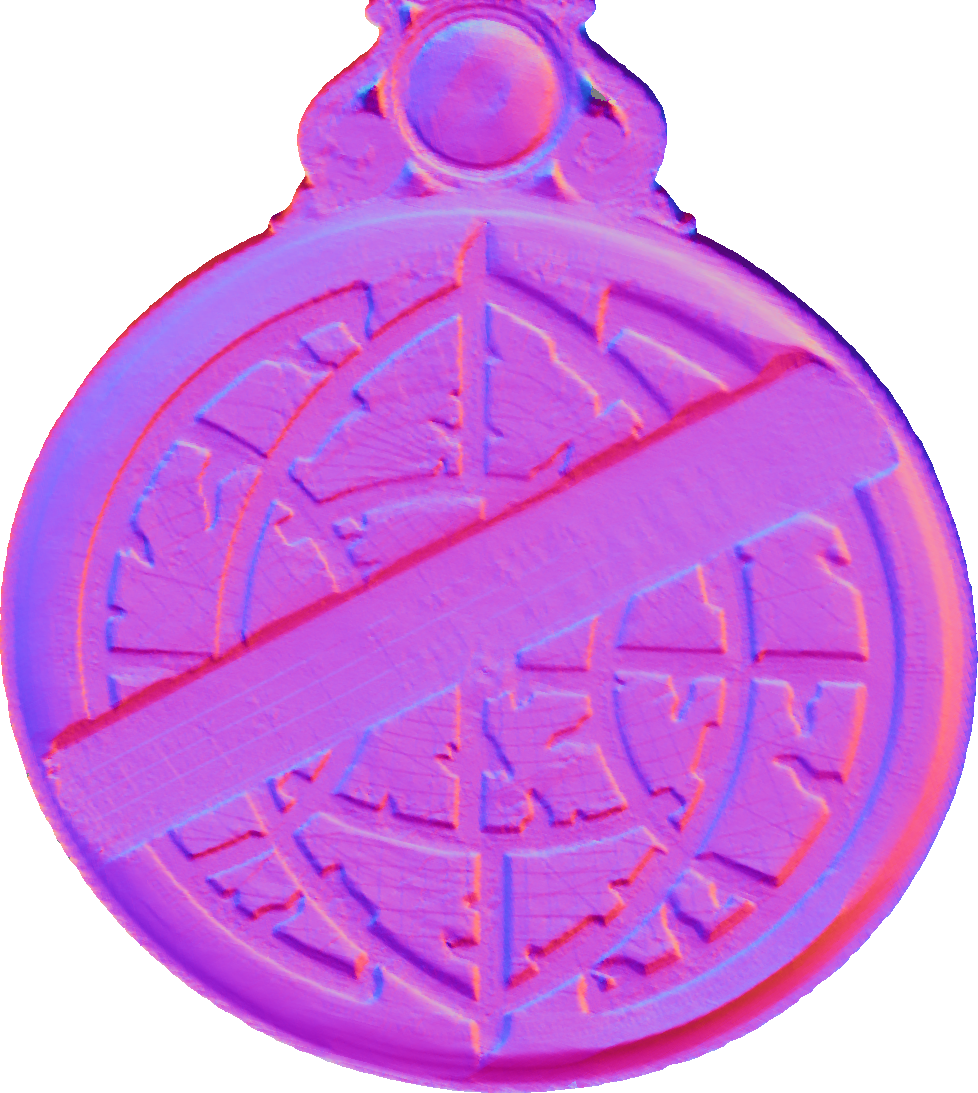}
& \includegraphics[width=0.134\textwidth]{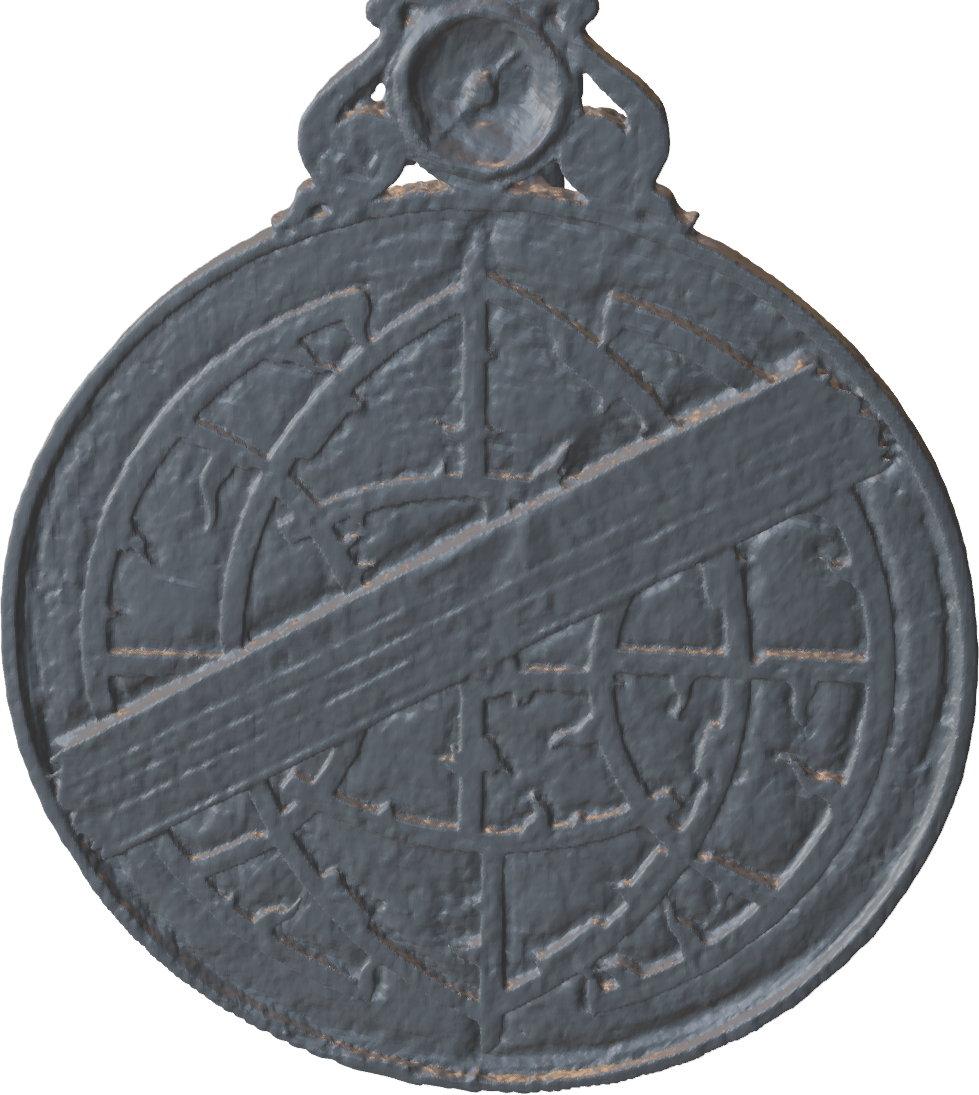}
& \includegraphics[width=0.134\textwidth]{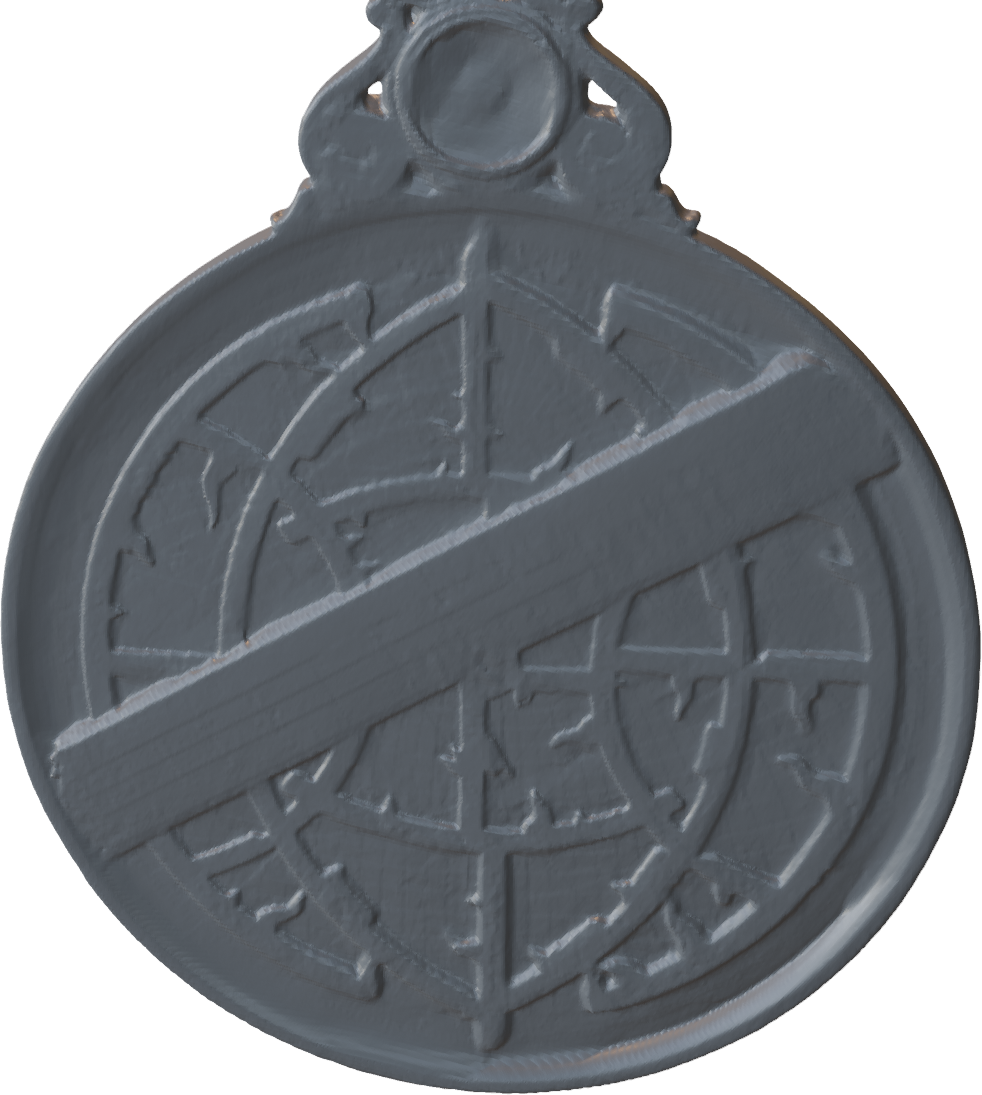} \\[-1pt]

& \includegraphics[width=0.134\textwidth,bb=0 0 978 1093,viewport=302bp 157bp 615bp 415bp,clip]{figures/qualitative/astrolabi/astrolabi_gt_rgb.png}
& \includegraphics[width=0.134\textwidth,bb=0 0 978 1093,viewport=302bp 157bp 615bp 415bp,clip]{figures/qualitative/astrolabi/astrolabi_ani_rgb.png}
& \includegraphics[width=0.134\textwidth,bb=0 0 978 1093,viewport=302bp 157bp 615bp 415bp,clip]{figures/qualitative/astrolabi/astrolabi_shinysdf_rgb.png}
& \includegraphics[width=0.134\textwidth,bb=0 0 978 1093,viewport=302bp 157bp 615bp 415bp,clip]{figures/qualitative/astrolabi/astrolabi_ani_normal.png}
& \includegraphics[width=0.134\textwidth,bb=0 0 978 1093,viewport=302bp 157bp 615bp 415bp,clip]{figures/qualitative/astrolabi/astrolabi_shinysdf_normal.png}
& \includegraphics[width=0.134\textwidth,bb=0 0 978 1093,viewport=302bp 157bp 615bp 415bp,clip]{figures/qualitative/astrolabi/astrolabi_ani_mesh.png}
& \includegraphics[width=0.134\textwidth,bb=0 0 978 1093,viewport=302bp 157bp 615bp 415bp,clip]{figures/qualitative/astrolabi/astrolabi_shinysdf_mesh.png}
\realobjectscomparisonsep

\multirow{2}{*}[2em]{\rotatebox[origin=c]{90}{\scriptsize \textit{Shoe} (DHUB)}}
& \imgwithbboxpixels{%
    \includegraphics[width=0.134\textwidth]{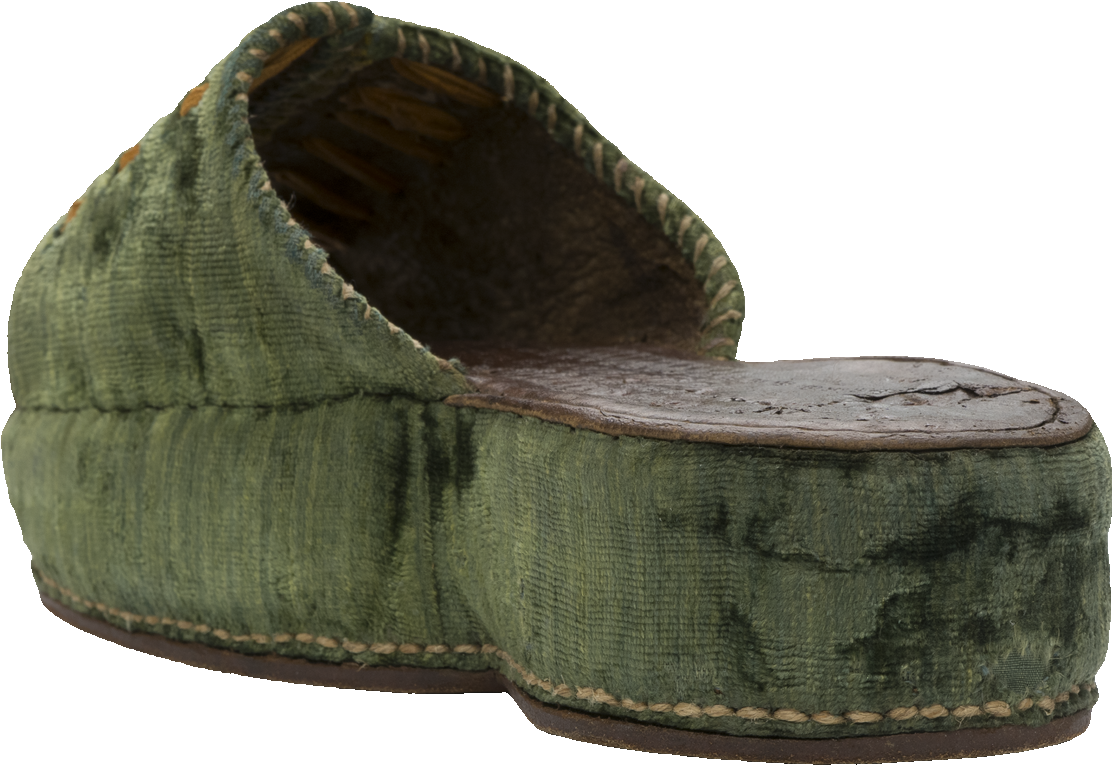}%
  }{1116}{767}{139}{170}{424}{379}
& \includegraphics[width=0.134\textwidth]{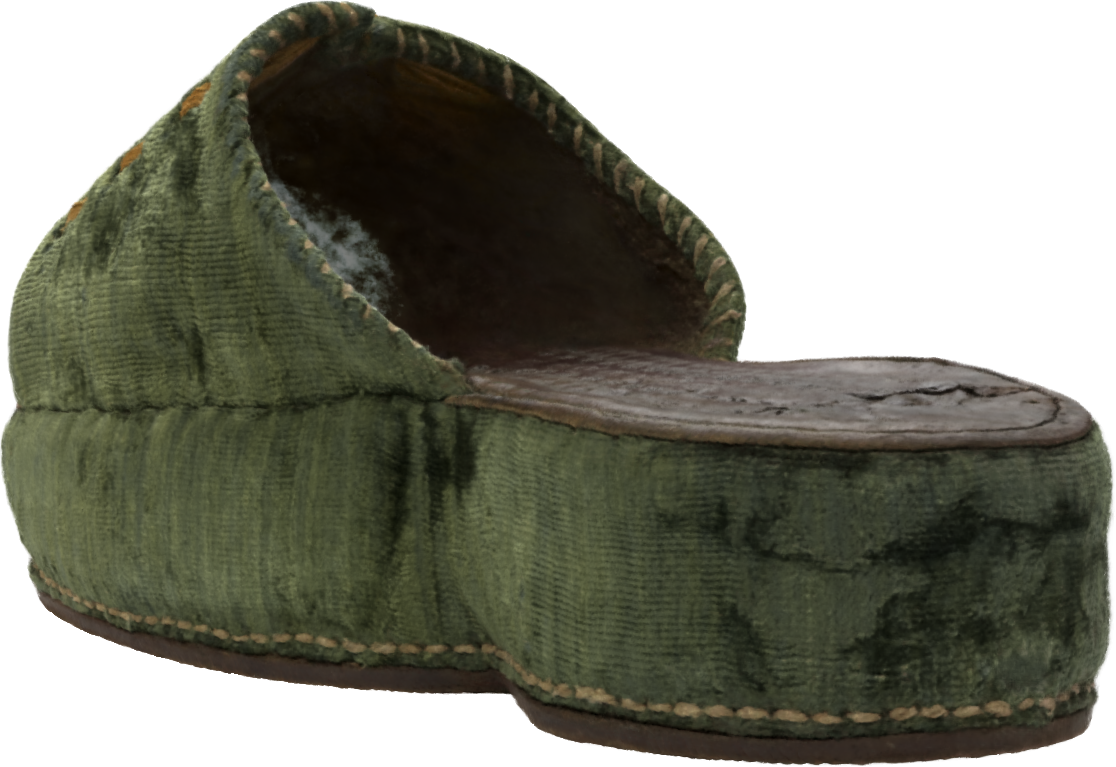}
& \includegraphics[width=0.134\textwidth]{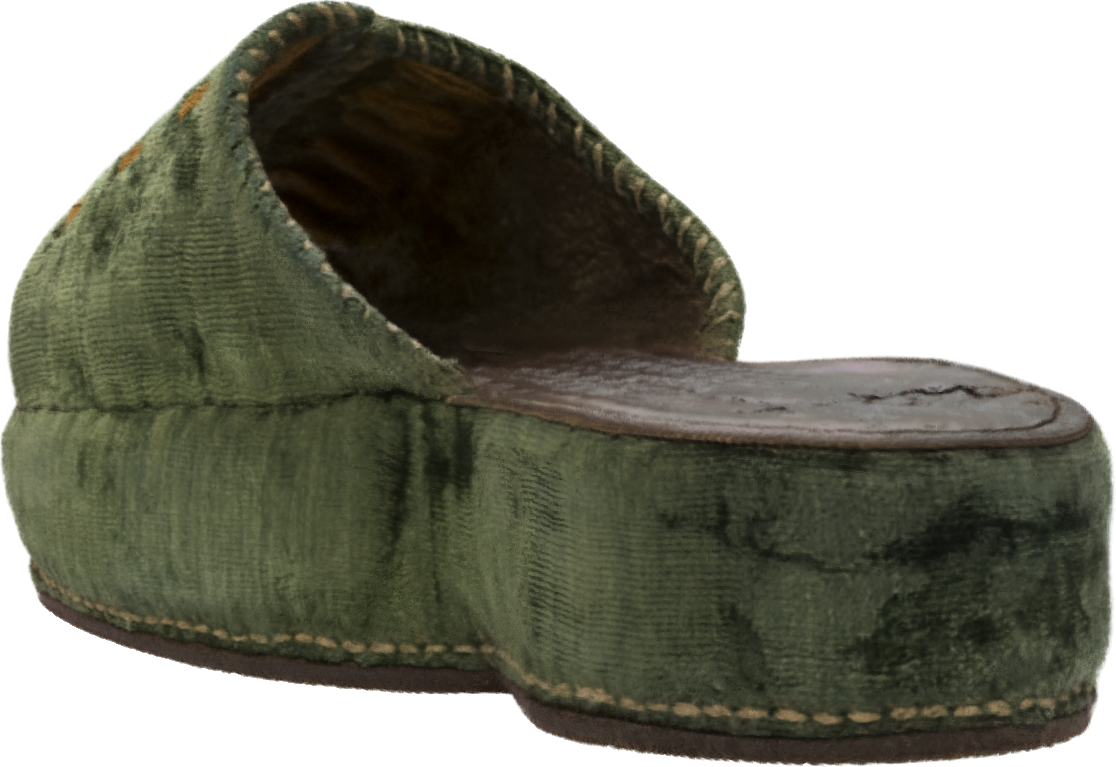}
& \includegraphics[width=0.134\textwidth]{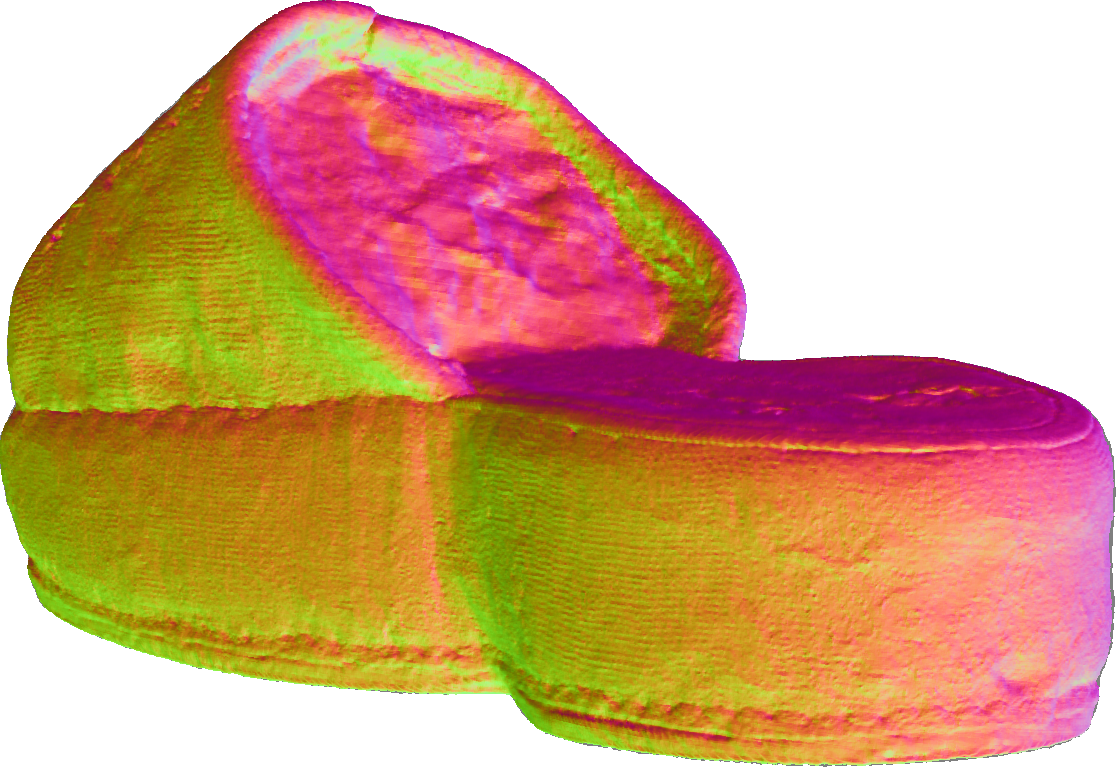}
& \includegraphics[width=0.134\textwidth]{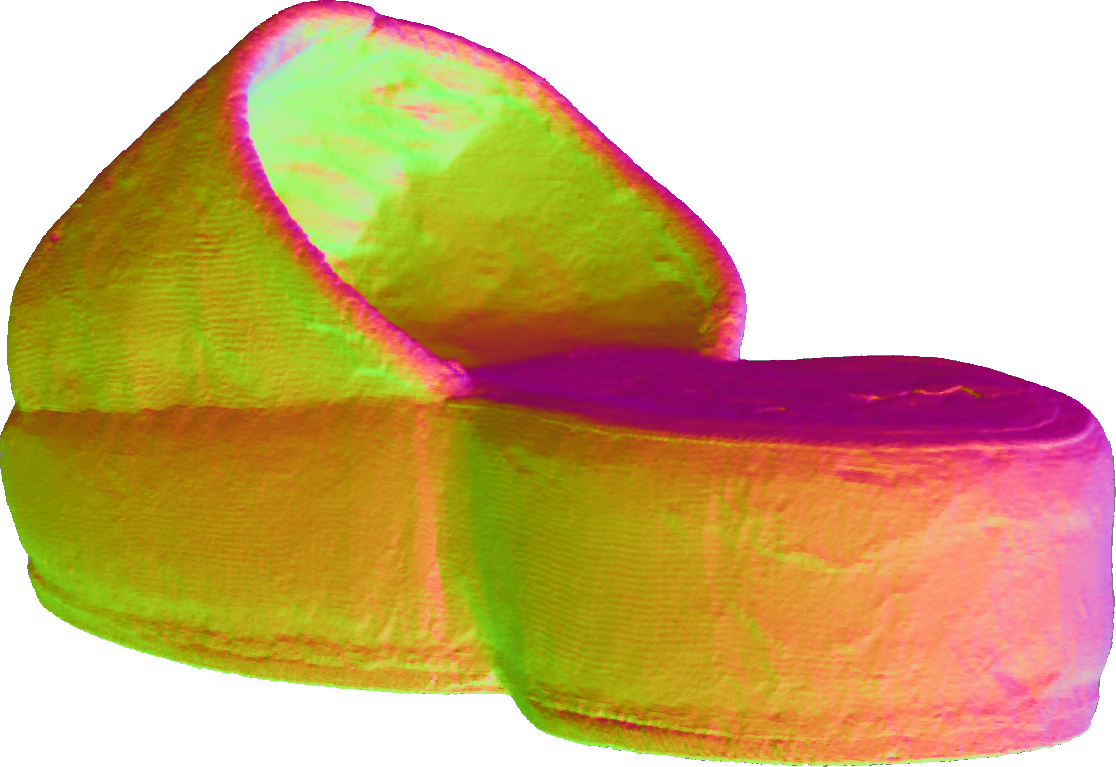}
& \includegraphics[width=0.134\textwidth]{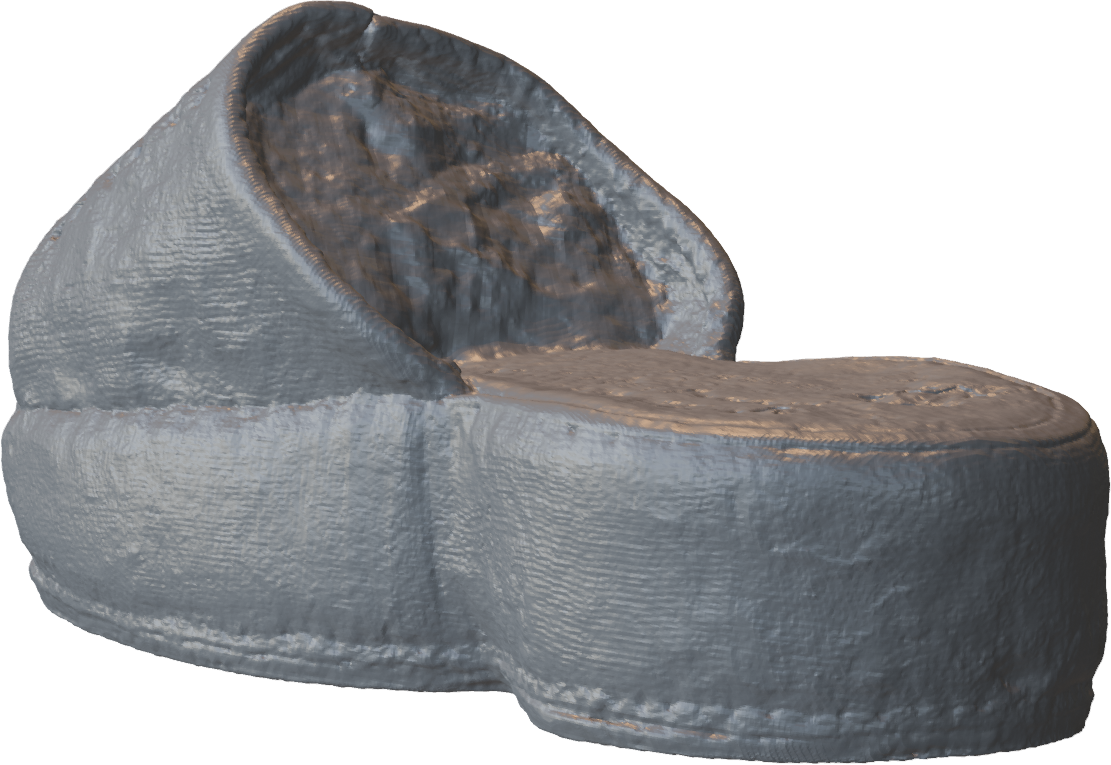}
& \includegraphics[width=0.134\textwidth]{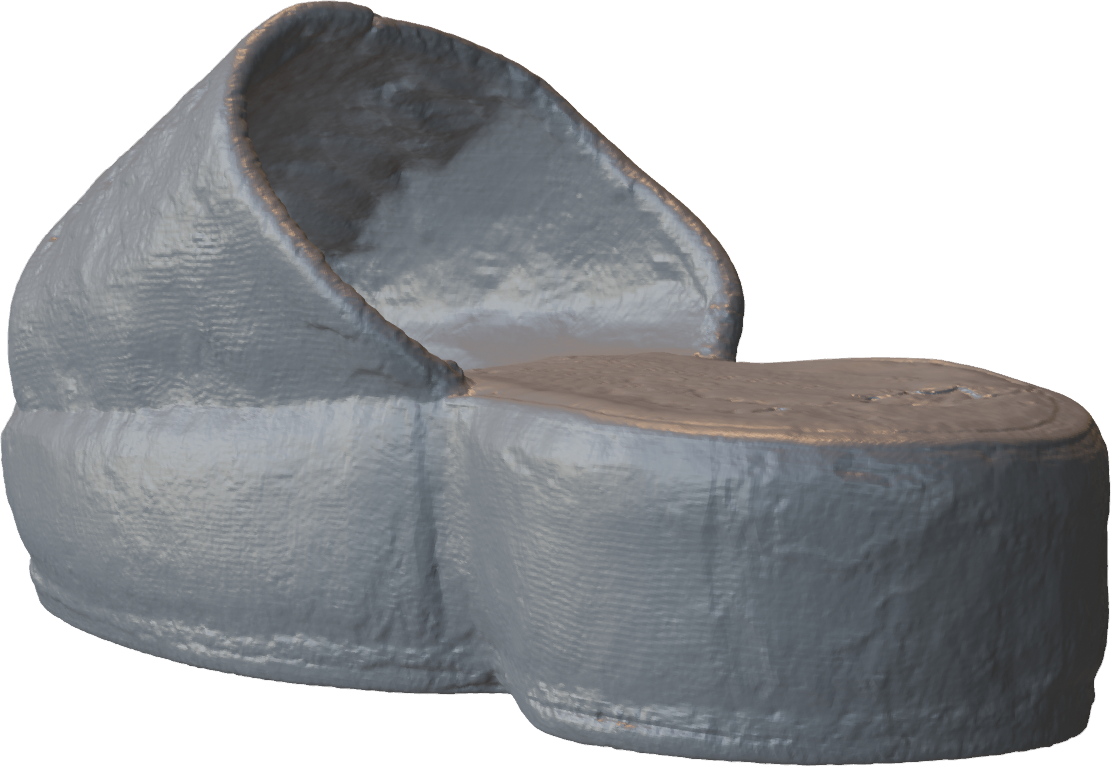} \\[-1pt]

& \includegraphics[width=0.134\textwidth,bb=0 0 1116 767,viewport=139bp 388bp 424bp 597bp,clip]{figures/qualitative/sabata/sabata_gt_rgb.png}
& \includegraphics[width=0.134\textwidth,bb=0 0 1116 767,viewport=139bp 388bp 424bp 597bp,clip]{figures/qualitative/sabata/sabata_ani_rgb.png}
& \includegraphics[width=0.134\textwidth,bb=0 0 1116 767,viewport=139bp 388bp 424bp 597bp,clip]{figures/qualitative/sabata/sabata_shinysdf_rgb.png}
& \includegraphics[width=0.134\textwidth,bb=0 0 1116 767,viewport=139bp 388bp 424bp 597bp,clip]{figures/qualitative/sabata/sabata_ani_normal.png}
& \includegraphics[width=0.134\textwidth,bb=0 0 1116 767,viewport=139bp 388bp 424bp 597bp,clip]{figures/qualitative/sabata/sabata_shinysdf_normal.png}
& \includegraphics[width=0.134\textwidth,bb=0 0 1116 767,viewport=139bp 388bp 424bp 597bp,clip]{figures/qualitative/sabata/sabata_ani_mesh.png}
& \includegraphics[width=0.134\textwidth,bb=0 0 1116 767,viewport=139bp 388bp 424bp 597bp,clip]{figures/qualitative/sabata/sabata_shinysdf_mesh.png}
\realobjectscomparisonsep

\multirow{2}{*}[3.5em]{\rotatebox[origin=c]{90}{\scriptsize \textit{Kettle} (AERO)}}
& \imgwithbboxpixels{%
    \includegraphics[width=0.134\textwidth]{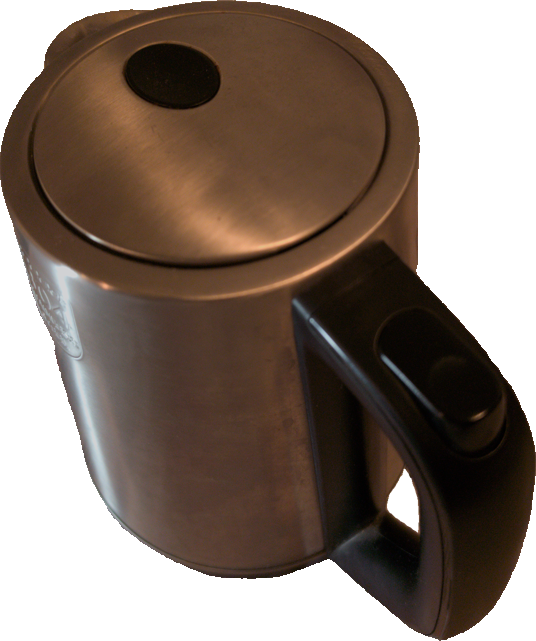}%
  }{536}{641}{110}{76}{290}{229}
& \includegraphics[width=0.134\textwidth]{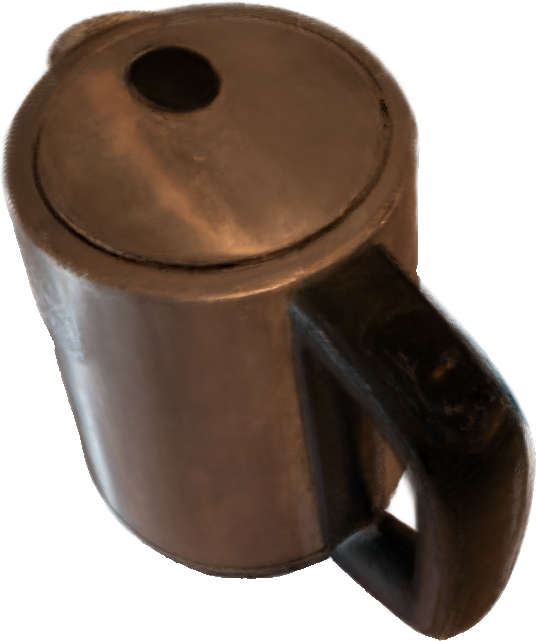}
& \includegraphics[width=0.134\textwidth]{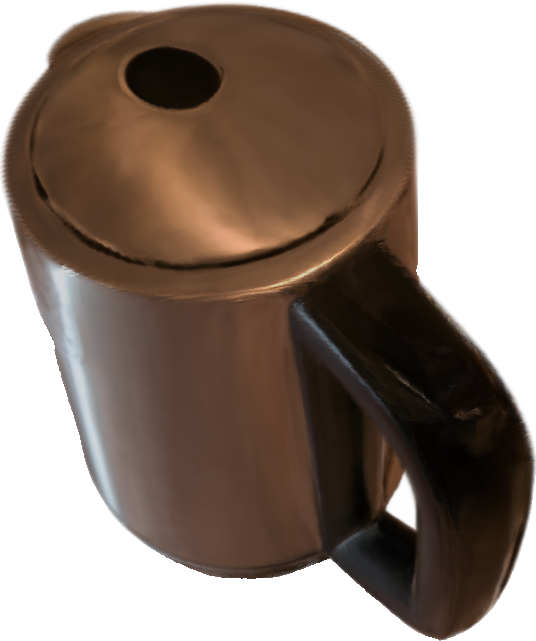}
& \includegraphics[width=0.134\textwidth]{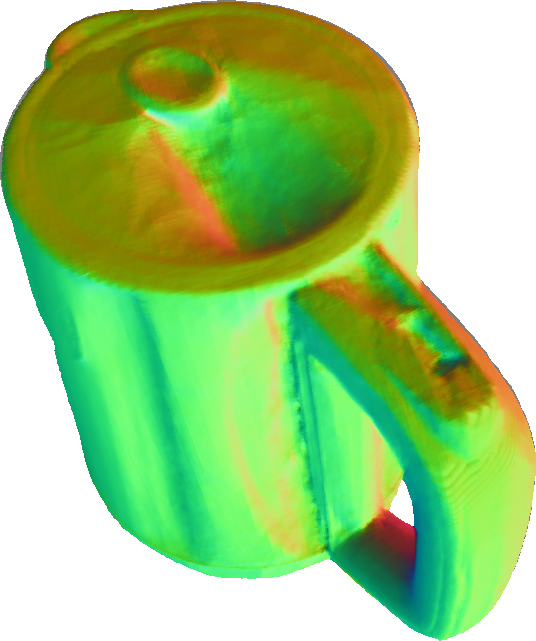}
& \includegraphics[width=0.134\textwidth]{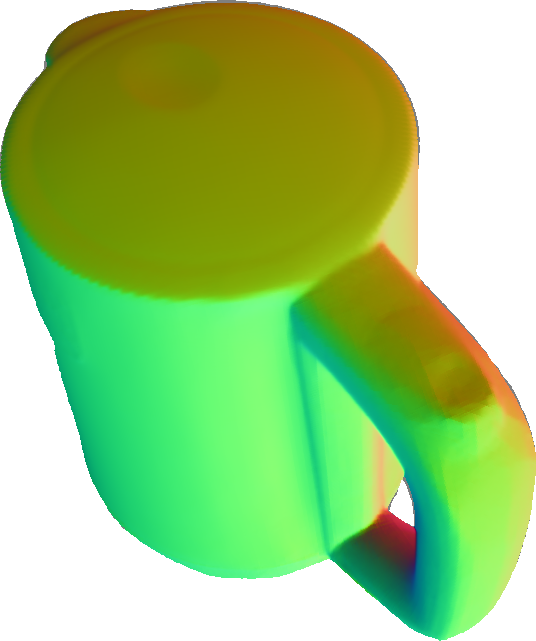}
& \includegraphics[width=0.134\textwidth]{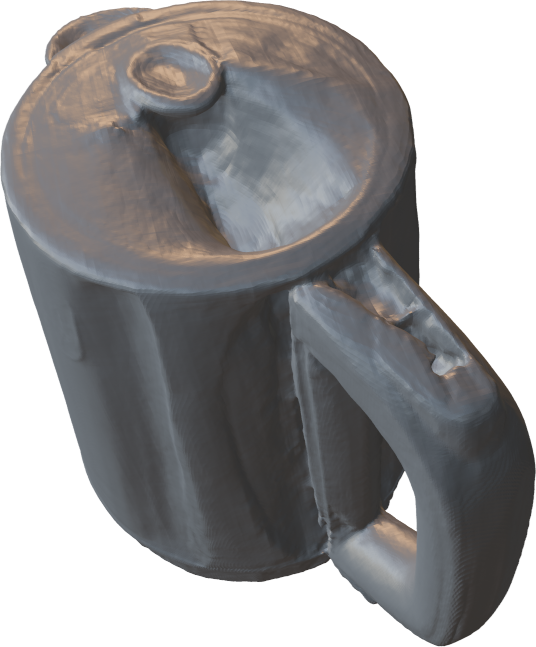}
& \includegraphics[width=0.134\textwidth]{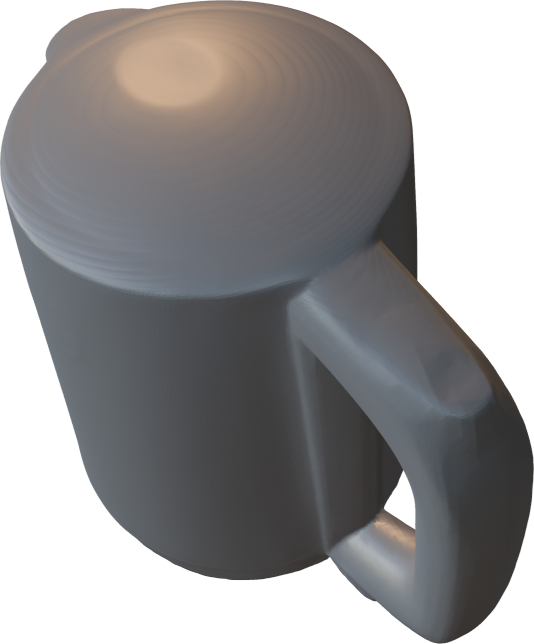} \\[-1pt]

& \includegraphics[width=0.134\textwidth,bb=0 0 536 641,viewport=110bp 412bp 290bp 565bp,clip]{figures/qualitative/calentador/calentador_gt_rgb.png}
& \includegraphics[width=0.134\textwidth,bb=0 0 536 641,viewport=110bp 412bp 290bp 565bp,clip]{figures/qualitative/calentador/calentador_ani_rgb.png}
& \includegraphics[width=0.134\textwidth,bb=0 0 536 641,viewport=110bp 412bp 290bp 565bp,clip]{figures/qualitative/calentador/calentador_shinysdf_rgb.png}
& \includegraphics[width=0.134\textwidth,bb=0 0 536 641,viewport=110bp 412bp 290bp 565bp,clip]{figures/qualitative/calentador/calentador_ani_normal.png}
& \includegraphics[width=0.134\textwidth,bb=0 0 536 641,viewport=110bp 412bp 290bp 565bp,clip]{figures/qualitative/calentador/calentador_shinysdf_normal.png}
& \includegraphics[width=0.134\textwidth,bb=0 0 536 641,viewport=110bp 412bp 290bp 565bp,clip]{figures/qualitative/calentador/calentador_ani_mesh.png}
& \includegraphics[width=0.134\textwidth,bb=0 0 536 641,viewport=110bp 412bp 290bp 565bp,clip]{figures/qualitative/calentador/calentador_shinysdf_mesh.png} \\[2pt]

\end{tabular}

\caption{Qualitative comparison on the \textit{astrolabe}, \textit{shoe}, and \textit{kettle} scenes. Left to right: reference RGB image, AniSDF and ShinySDF renderings, corresponding surface normals $\hat{\mathbf{n}}$, and reconstructed mesh. Zoomed crops highlight local appearance and geometric differences, with red boxes indicating the cropped regions. Ground-truth normals and meshes are not available for these real-object scenes.}

\label{fig:real_objects_comparison}
\end{figure*}

\noindent\textbf{Real-object evaluation.}
For the real-object datasets, we compare ShinySDF with AniSDF. Table~\ref{tab:real_quantitative_results} shows no clear overall advantage in RGB reconstruction, and these metrics do not assess surface stability or the plausibility of the recovered physical parameters. Figure~\ref{fig:real_objects_comparison} therefore complements them with normal and mesh comparisons. On the \textit{astrolabe}, the methods produce similar RGB renderings, but ShinySDF yields smoother normals that better follow the engraved details. On the \textit{shoe}, AniSDF reconstructs the inner opening inconsistently, introducing geometric artifacts that affect the nearby rendering, whereas ShinySDF provides a more coherent normal field. On the \textit{kettle}, AniSDF deforms the geometry and produces unrealistic reflections under strong anisotropic effects, while ShinySDF better preserves the global structure and reduces visible reflection artifacts. Thus, despite mixed RGB metrics, the qualitative results indicate more stable ShinySDF surfaces in challenging anisotropic scenes.

\captionsetup{skip=8pt}
\begin{figure}[t]
\centering
\scriptsize
\setlength{\tabcolsep}{0pt}
\renewcommand{\arraystretch}{1.0}

\setlength{\aboverulesep}{0pt}
\setlength{\belowrulesep}{0pt}
\setlength{\cmidrulewidth}{0.25pt}

\newcommand{\decompsep}{%
  \\%
  \noalign{\vskip 2pt}%
  \cmidrule(l{0.5em}r{0.5em}){3-3}%
  \noalign{\vskip 3pt}%
}

\newlength{\decompw}
\newlength{\decompcellh}
\newlength{\decomplabelw}

\setlength{\decompw}{0.29\columnwidth}
\setlength{\decompcellh}{0.18\columnwidth}
\setlength{\decomplabelw}{0.025\columnwidth}

\newcommand{\decompimage}[1]{%
  \parbox[c][\decompcellh][c]{\decompw}{%
    \centering
    \includegraphics[
      width=\decompw,
      height=\decompcellh,
      keepaspectratio
    ]{#1}%
  }%
}

\newcommand{\decomplabel}[2]{%
  \parbox[c][\decompcellh][c]{\decomplabelw}{%
    \centering
    \raisebox{#1}[0pt][0pt]{%
      \rotatebox[origin=c]{90}{\scriptsize #2}%
    }%
  }%
}

\newcommand{\decompobjectlabel}[2]{%
  \multirow{3}{*}{%
    \raisebox{#1}[0pt][0pt]{%
      \rotatebox[origin=c]{90}{\scriptsize #2}%
    }%
  }%
}

\begin{tabular}{
  @{}
  c
  @{\hspace{4pt}}
  c@{\hspace{1pt}}
  c@{\hspace{1pt}}
  c
  @{\hspace{1pt}}
  c
  @{}
}

&
\makebox[\decompw][c]{\scriptsize Diffuse}
&
\makebox[\decompw][c]{\scriptsize Specular}
&
\makebox[\decompw][c]{\scriptsize Full rendering}
&
\\[1pt]

\decomplabel{0pt}{ShinySDF}
&
\decompimage{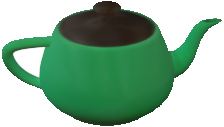}
&
\decompimage{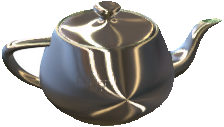}
&
\decompimage{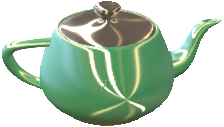}
&
\decompobjectlabel{-25pt}{\textit{Teapot} (ASD)}
\\
\noalign{\vskip 2pt}

\decomplabel{0pt}{AniSDF}
&
\decompimage{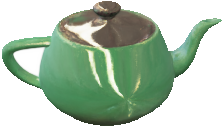}
&
\decompimage{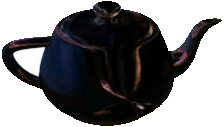}
&
\decompimage{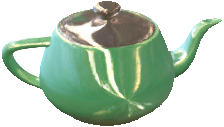}
&
\\
\noalign{\vskip 2pt}

\decomplabel{0pt}{Spec-GS}
&
\decompimage{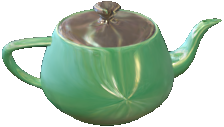}
&
\decompimage{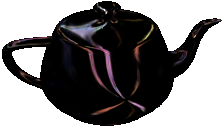}
&
\decompimage{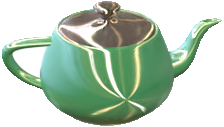}
&
\decompsep

\decomplabel{0pt}{ShinySDF}
&
\decompimage{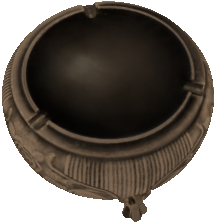}
&
\decompimage{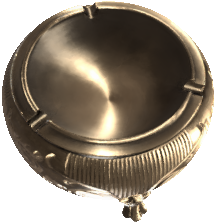}
&
\decompimage{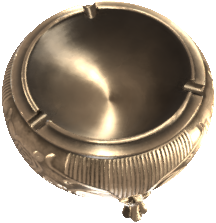}
&
\decompobjectlabel{-25pt}{\textit{Ashtray} (ASD)}
\\
\noalign{\vskip 4pt}

\decomplabel{0pt}{AniSDF}
&
\decompimage{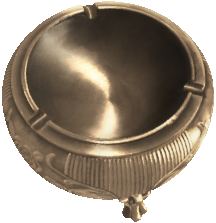}
&
\decompimage{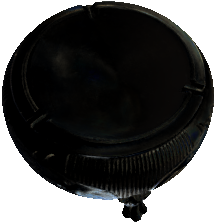}
&
\decompimage{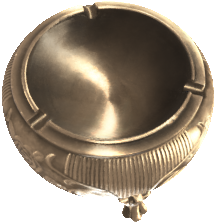}
&
\\
\noalign{\vskip 4pt}

\decomplabel{0pt}{Spec-GS}
&
\decompimage{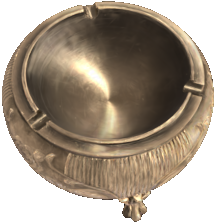}
&
\decompimage{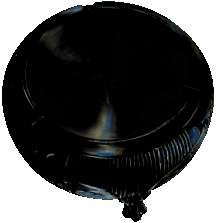}
&
\decompimage{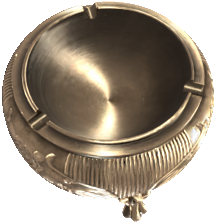}
&
\\

\end{tabular}

\caption{Comparison of view-dependent and view-independent color-component
decompositions for the \textit{teapot} and \textit{ashtray}. Color components
are defined differently across methods.}
\label{fig:appearance_decomposition}
\end{figure}
\begin{figure}[!t]
  \centering
  \captionsetup{skip=8pt}
  \scriptsize
  \setlength{\tabcolsep}{0.8pt}
  \renewcommand{\arraystretch}{0.92}

  \setlength{\aboverulesep}{0.12em}
  \setlength{\belowrulesep}{0.18em}
  \setlength{\cmidrulewidth}{0.25pt}

  \newcommand{\objectsep}{%
    \\[0.1em]%
    \cmidrule(l{0.26\columnwidth}r{0.26\columnwidth}){2-5}
    \\[-0.8em]%
  }

  \begin{tabular}{@{}c@{\hspace{0.05cm}}c@{\hspace{0.05cm}}c@{\hspace{0.05cm}}c@{\hspace{0.05cm}}c@{}}
  & \scriptsize RGB
  & \scriptsize $\hat{\mathbf{t}}$
  & \scriptsize $e$
  & \scriptsize $\kappa$ \\[-1pt]

  \raisebox{2\height}{\rotatebox[origin=c]{90}{\scriptsize GT}} &
  \includegraphics[width=0.205\columnwidth,keepaspectratio,clip]{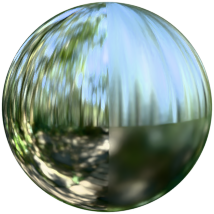} &
  \includegraphics[width=0.205\columnwidth,keepaspectratio,clip]{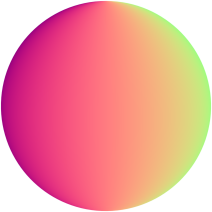} &
  \includegraphics[width=0.205\columnwidth,keepaspectratio,clip]{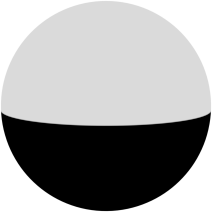} &
  \includegraphics[width=0.205\columnwidth,keepaspectratio,clip]{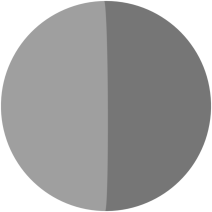} \\[-1pt]

  \raisebox{1\height}{\rotatebox[origin=c]{90}{\scriptsize ShinySDF}} &
  \includegraphics[width=0.205\columnwidth,keepaspectratio,clip]{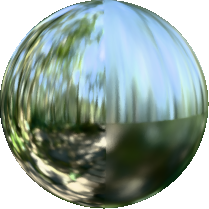} &
  \includegraphics[width=0.205\columnwidth,keepaspectratio,clip]{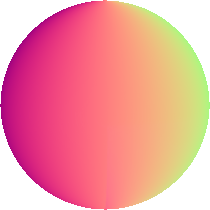} &
  \includegraphics[width=0.205\columnwidth,keepaspectratio,clip]{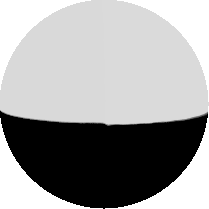} &
  \includegraphics[width=0.205\columnwidth,keepaspectratio,clip]{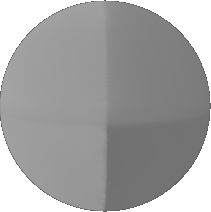}
  \objectsep

  \raisebox{2\height}{\rotatebox[origin=c]{90}{\scriptsize GT}} &
  \includegraphics[width=0.205\columnwidth,keepaspectratio,clip]{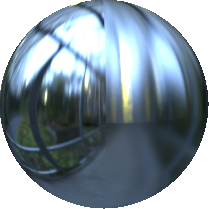} &
  \includegraphics[width=0.205\columnwidth,keepaspectratio,clip]{figures/qualitative/gt_tangent.png} &
  \includegraphics[width=0.205\columnwidth,keepaspectratio,clip]{figures/qualitative/gt_anisotropy.png} &
  \includegraphics[width=0.205\columnwidth,keepaspectratio,clip]{figures/qualitative/gt_concentration.png} \\[-1pt]

  \raisebox{1\height}{\rotatebox[origin=c]{90}{\scriptsize ShinySDF}} &
  \includegraphics[width=0.205\columnwidth,keepaspectratio,clip]{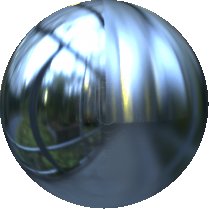} &
  \includegraphics[width=0.205\columnwidth,keepaspectratio,clip]{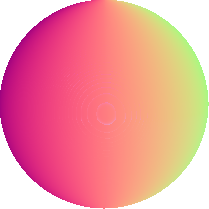} &
  \includegraphics[width=0.205\columnwidth,keepaspectratio,clip]{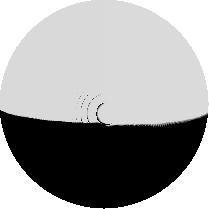} &
  \includegraphics[width=0.205\columnwidth,keepaspectratio,clip]{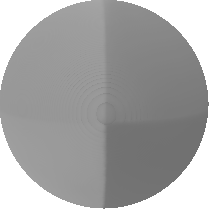}
  \objectsep

  \raisebox{2\height}{\rotatebox[origin=c]{90}{\scriptsize GT}} &
  \includegraphics[width=0.205\columnwidth,keepaspectratio,clip]{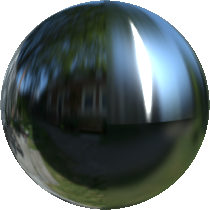} &
  \includegraphics[width=0.205\columnwidth,keepaspectratio,clip]{figures/qualitative/gt_tangent.png} &
  \includegraphics[width=0.205\columnwidth,keepaspectratio,clip]{figures/qualitative/gt_anisotropy.png} &
  \includegraphics[width=0.205\columnwidth,keepaspectratio,clip]{figures/qualitative/gt_concentration.png} \\[-1pt]

  \raisebox{1\height}{\rotatebox[origin=c]{90}{\scriptsize ShinySDF}} &
  \includegraphics[width=0.205\columnwidth,keepaspectratio,clip]{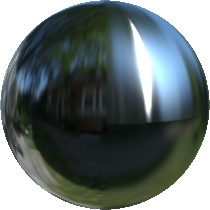} &
  \includegraphics[width=0.205\columnwidth,keepaspectratio,clip]{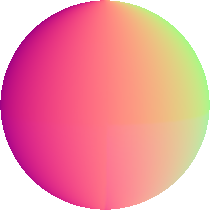} &
  \includegraphics[width=0.205\columnwidth,keepaspectratio,clip]{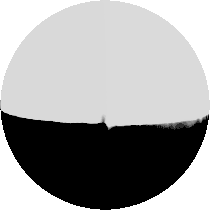} &
  \includegraphics[width=0.205\columnwidth,keepaspectratio,clip]{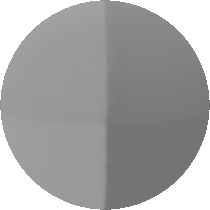}
  \objectsep

  \raisebox{2\height}{\rotatebox[origin=c]{90}{\scriptsize GT}} &
  \includegraphics[width=0.205\columnwidth,keepaspectratio,clip]{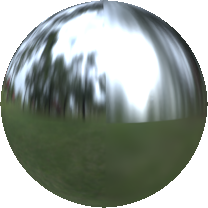} &
  \includegraphics[width=0.205\columnwidth,keepaspectratio,clip]{figures/qualitative/gt_tangent.png} &
  \includegraphics[width=0.205\columnwidth,keepaspectratio,clip]{figures/qualitative/gt_anisotropy.png} &
  \includegraphics[width=0.205\columnwidth,keepaspectratio,clip]{figures/qualitative/gt_concentration.png} \\[-1pt]

  \raisebox{1\height}{\rotatebox[origin=c]{90}{\scriptsize ShinySDF}} &
  \includegraphics[width=0.205\columnwidth,keepaspectratio,clip]{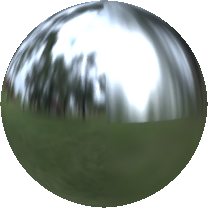} &
  \includegraphics[width=0.205\columnwidth,keepaspectratio,clip]{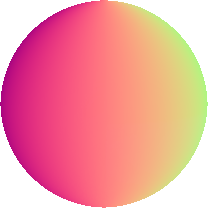} &
  \includegraphics[width=0.205\columnwidth,keepaspectratio,clip]{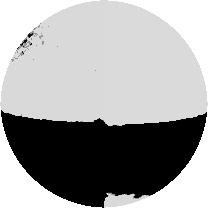} &
  \includegraphics[width=0.205\columnwidth,keepaspectratio,clip]{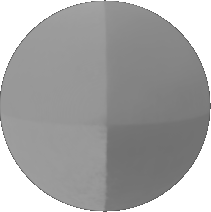}
  \objectsep

  \raisebox{2\height}{\rotatebox[origin=c]{90}{\scriptsize GT}} &
  \includegraphics[width=0.205\columnwidth,keepaspectratio,clip]{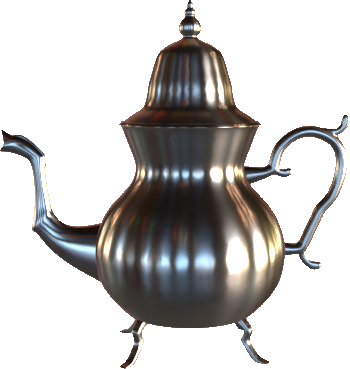} &
  \includegraphics[width=0.205\columnwidth,keepaspectratio,clip]{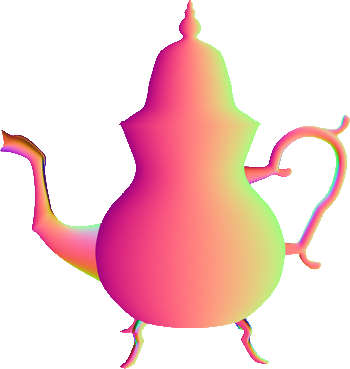} &
  \includegraphics[width=0.205\columnwidth,keepaspectratio,clip]{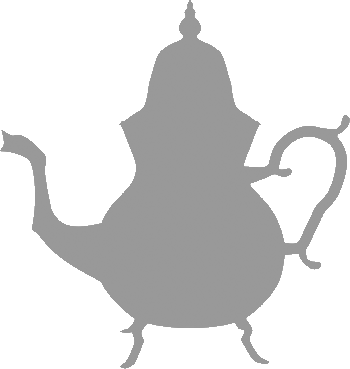} &
  \includegraphics[width=0.205\columnwidth,keepaspectratio,clip]{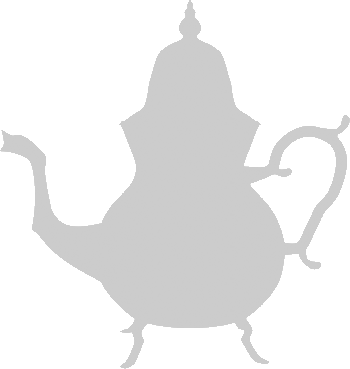} \\[-1pt]

  \raisebox{1\height}{\rotatebox[origin=c]{90}{\scriptsize ShinySDF}} &
  \includegraphics[width=0.205\columnwidth,keepaspectratio,clip]{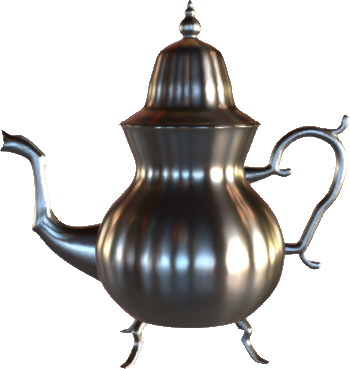} &
  \includegraphics[width=0.205\columnwidth,keepaspectratio,clip]{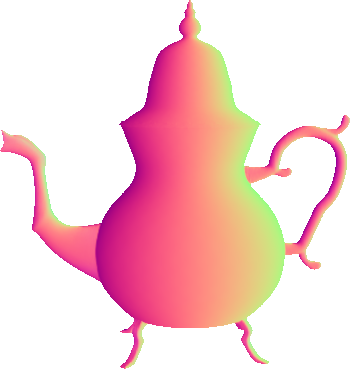} &
  \includegraphics[width=0.205\columnwidth,keepaspectratio,clip]{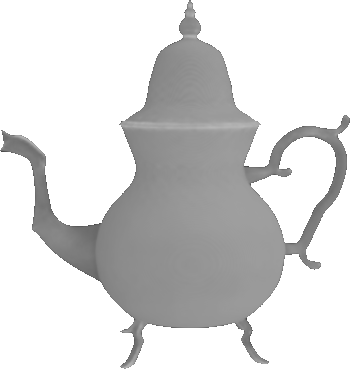} &
  \includegraphics[width=0.205\columnwidth,keepaspectratio,clip]{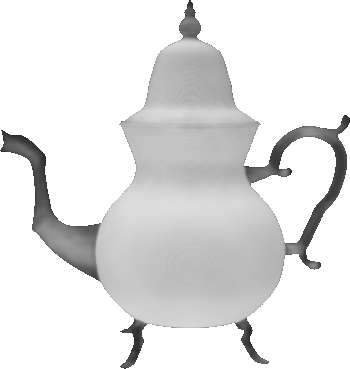}

  \end{tabular}

\caption{Predicted anisotropic material properties of ShinySDF on ASPH and \textit{barad teapot} (CHAO). Brighter grayscale values denote higher anisotropy strength $e$ and higher specular concentration $\kappa$.}
  \label{fig:sphere_physics}
\end{figure}

\captionsetup{skip=8pt}
\begin{figure}[t]
\centering
\scriptsize
\setlength{\tabcolsep}{0pt}
\renewcommand{\arraystretch}{1.0}

\newlength{\termozoomh}
\newlength{\termozoomgap}
\newlength{\termofullh}

\setlength{\termozoomh}{0.22\columnwidth}
\setlength{\termozoomgap}{2pt}
\setlength{\termofullh}{\dimexpr 2\termozoomh+\termozoomgap\relax}

\newcommand{\termofullwithboxes}[1]{%
\begin{tikzpicture}
  \node[anchor=south west,inner sep=0] (img) at (0,0)
    {\includegraphics[height=\termofullh]{#1}};
  \begin{scope}[x={(img.south east)},y={(img.north west)}]
    \pgfmathsetmacro{\xminA}{42/210}
    \pgfmathsetmacro{\xmaxA}{163/210}
    \pgfmathsetmacro{\yminA}{1 - 145/808}
    \pgfmathsetmacro{\ymaxA}{1 - 2/808}
    \draw[red,line width=0.8pt] (\xminA,\yminA) rectangle (\xmaxA,\ymaxA);

    \pgfmathsetmacro{\xminB}{69/210}
    \pgfmathsetmacro{\xmaxB}{190/210}
    \pgfmathsetmacro{\yminB}{1 - 805/808}
    \pgfmathsetmacro{\ymaxB}{1 - 662/808}
    \draw[red,line width=0.8pt] (\xminB,\yminB) rectangle (\xmaxB,\ymaxB);
  \end{scope}
\end{tikzpicture}%
}

\newcommand{\termopanelgt}[2]{%
\begin{tabular}[t]{@{}c@{}}
\scriptsize #2 \\[2pt]
\begin{tabular}[b]{@{}c@{\hspace{1pt}}c@{}}
\termofullwithboxes{#1} &
\begin{tabular}[b]{@{}c@{}}
\includegraphics[height=\termozoomh,viewport={46 667 159 802},clip]{#1} \\[\termozoomgap]
\includegraphics[height=\termozoomh,viewport={73 7 186 142},clip]{#1}
\end{tabular}
\end{tabular}
\end{tabular}%
}

\newcommand{\termopanel}[2]{%
\begin{tabular}[t]{@{}c@{}}
\scriptsize #2 \\[2pt]
\begin{tabular}[b]{@{}c@{\hspace{1pt}}c@{}}
\includegraphics[height=\termofullh]{#1} &
\begin{tabular}[b]{@{}c@{}}
\includegraphics[height=\termozoomh,viewport={46 667 159 802},clip]{#1} \\[\termozoomgap]
\includegraphics[height=\termozoomh,viewport={73 7 186 142},clip]{#1}
\end{tabular}
\end{tabular}
\end{tabular}%
}

\makebox[\columnwidth][c]{%
\begin{tabular}{@{}c@{\hspace{2pt}}c@{\hspace{2pt}}c@{}}

\termopanelgt{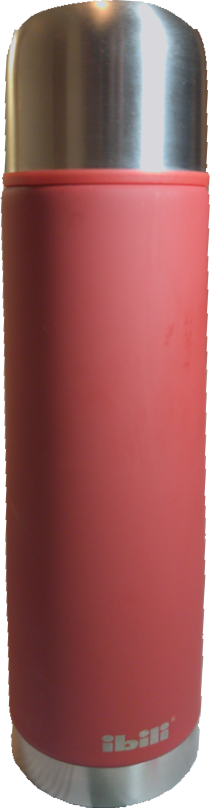}{GT RGB}
&
\termopanel{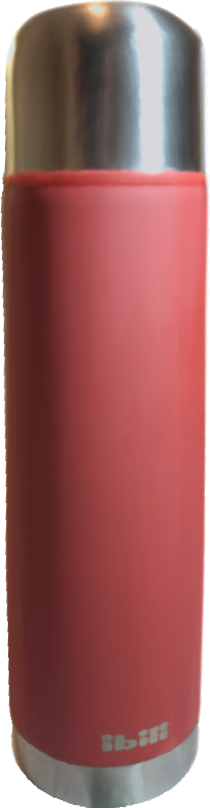}{RGB}
&
\termopanel{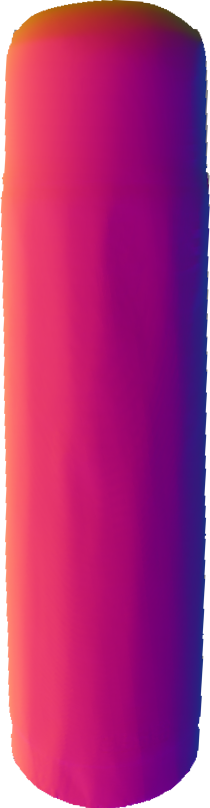}{$\hat{\mathbf{n}}$}
\\[4pt]

\termopanel{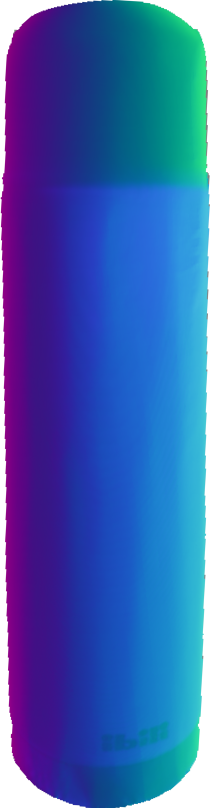}{$\hat{\mathbf{t}}$}
&
\termopanel{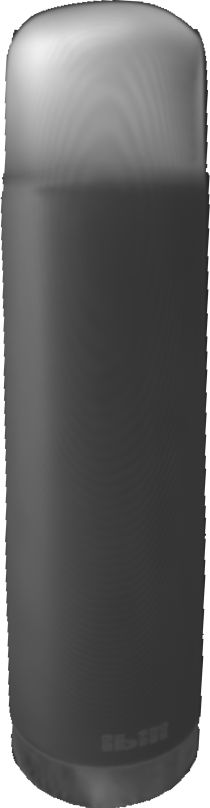}{$\kappa$}
&
\termopanel{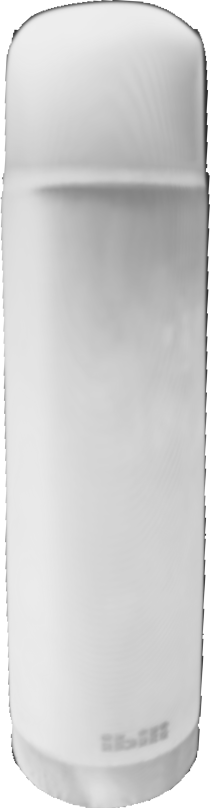}{$e$}

\end{tabular}%
}

\caption{Predicted anisotropic material properties
of ShinySDF on
\textit{thermos} from AERO. The figure shows RGB reconstruction, final SDF
normals $\hat{\mathbf{n}}$, tangent directions $\hat{\mathbf{t}}$, and
material-parameter maps. Higher intensity values correspond to larger anisotropy
strength $e$ and concentration $\kappa$.}
\label{fig:thermo_properties}
\end{figure}

\noindent\textbf{Material decomposition and editing.}
Figure~\ref{fig:appearance_decomposition} compares the effective diffuse and specular components of Spec-Gaussian, AniSDF, and ShinySDF. For ShinySDF, they are $\mathbf{c}_d$ and $\mathbf{s}\odot\mathbf{c}_s$. For AniSDF, they are $w_{\mathrm{blend}}\mathbf{c}_d$ and $(1-w_{\mathrm{blend}})\mathbf{c}_s$, where $w_{\mathrm{blend}}$ is learned. For Spec-Gaussian, they are the spherical-harmonic base and ASG-based specular contributions. These method-specific decompositions should not be interpreted as physically equivalent. In the shown examples, ShinySDF produces more coherent highlights and a cleaner separation of view-independent and view-dependent appearance, while the other methods show greater leakage into the diffuse component.

Figures~\ref{fig:sphere_physics} and~\ref{fig:thermo_properties} analyze the material representation learned by ShinySDF. The reference anisotropy and concentration values in the synthetic scenes are not directly comparable with the predictions because Blender and our ASG/vMF model use different reflectance parameterizations. We therefore assess their spatial structure qualitatively. Tangent orientation remains quantitatively comparable because it has the same directional interpretation.

On the ASPH spheres and the \textit{barad teapot} in Fig.~\ref{fig:sphere_physics}, the predicted anisotropy strength $e$, concentration $\kappa$, and tangent direction $\hat{\mathbf{t}}$ follow the main spatial trends of the reference maps. This indicates a structured reflectance decomposition beyond the final RGB reconstruction, with $\kappa$ controlling specular sharpness and $e$ the directional elongation of highlights. The largest discrepancies on the \textit{barad teapot} occur near the handle and spout, where narrow geometry and high-frequency reflections make shape and material separation more difficult.

The real \textit{thermos} in Fig.~\ref{fig:thermo_properties} also exhibits meaningful structure. Its tangent map is spatially coherent, and $\kappa$ is higher on strongly specular regions such as the cap, logo, and lower metallic part. The anisotropy map varies more smoothly and remains approximately constant over largely diffuse regions. Since $e$ controls the directional shape of the specular response, it is strongly constrained only where anisotropic highlights are visible and becomes underconstrained in regions with weak specular evidence. The learned maps therefore use $\kappa$ mainly for highlight sharpness and vary $e$ where directional reflectance is supported by the observations. Overall, they capture material-dependent structure rather than only view-dependent color variation.

\begin{figure}[t]
\centering
\scriptsize
\setlength{\tabcolsep}{1.5pt}
\renewcommand{\arraystretch}{1.05}

\begin{tabular*}{\columnwidth}{@{\extracolsep{\fill}}cccc@{}}
\scriptsize{Reference} &
\scriptsize{$e \!\uparrow$} &
\scriptsize{$e \!\uparrow$, $\kappa \!\downarrow$} &
\shortstack{\scriptsize{$e \!\uparrow$, $\kappa \!\downarrow$ $\phi + \frac{\pi}{2}$}} \\[2pt]

\imgwithbboxpixels{%
  \includegraphics[width=0.235\columnwidth]{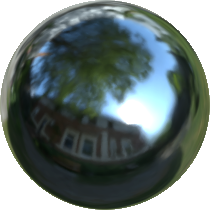}%
}{210}{210}{50}{30}{160}{160} &
\includegraphics[width=0.235\columnwidth]{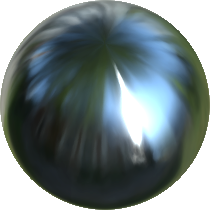} &
\includegraphics[width=0.235\columnwidth]{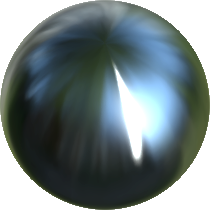} &
\includegraphics[width=0.235\columnwidth]{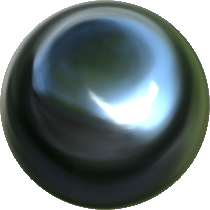} \\[3pt]

\includegraphics[width=0.235\columnwidth,trim={50pt 50pt 50pt 30pt},clip]{figures/anisotropic_properties/change_parameters/base.png} &
\includegraphics[width=0.235\columnwidth,trim={50pt 50pt 50pt 30pt},clip]{figures/anisotropic_properties/change_parameters/ecc_high.png} &
\includegraphics[width=0.235\columnwidth,trim={50pt 50pt 50pt 30pt},clip]{figures/anisotropic_properties/change_parameters/ecc_conc_high_2.png} &
\includegraphics[width=0.235\columnwidth,trim={50pt 50pt 50pt 30pt},clip]{figures/anisotropic_properties/change_parameters/ecc_conc_2_angle_high.png}
\end{tabular*}

\caption{Novel-view synthesis after editing the anisotropic reflectance parameters of a trained ShinySDF model. The modified parameters show how anisotropic strength $e$ affects highlight elongation, concentration $\kappa$ controls specular sharpness, and tangent angle $\phi$ changes the orientation of the anisotropic response.}

\label{fig:change_properties}
\end{figure}

\begin{figure}[h]
\centering
\scriptsize
\setlength{\tabcolsep}{1.5pt}
\renewcommand{\arraystretch}{1.05}

\begin{tabular*}{\columnwidth}{@{\extracolsep{\fill}}cccc@{}}
\shortstack{\scriptsize GT\\\scriptsize original}
&
\shortstack{\scriptsize GT \\\scriptsize edited}
&
\shortstack{\scriptsize ShinyNeRF \\\scriptsize edited}
&
\shortstack{\scriptsize ShinySDF \\\scriptsize edited}
\\[2pt]

\imgwithbboxpixels{%
  \includegraphics[width=0.235\columnwidth]{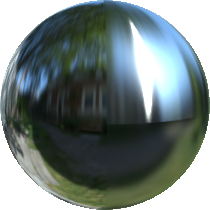}%
}{210}{210}{50}{30}{160}{160} &
\includegraphics[width=0.235\columnwidth]{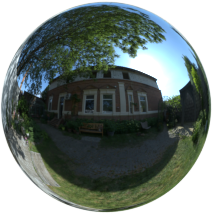} &
\includegraphics[width=0.235\columnwidth]{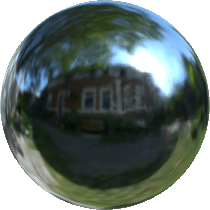} &
\includegraphics[width=0.235\columnwidth]{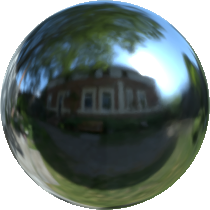} \\[3pt]

\includegraphics[width=0.235\columnwidth,trim={50pt 50pt 50pt 30pt},clip]{figures/anisotropic_properties/remove_parameters/gt.png} &
\includegraphics[width=0.235\columnwidth,trim={50pt 50pt 50pt 30pt},clip]{figures/anisotropic_properties/remove_parameters/gt_no_ani.png} &
\includegraphics[width=0.235\columnwidth,trim={50pt 50pt 50pt 30pt},clip]{figures/anisotropic_properties/remove_parameters/shinynerf.png} &
\includegraphics[width=0.235\columnwidth,trim={50pt 50pt 50pt 30pt},clip]{figures/anisotropic_properties/remove_parameters/shinysdf.png}
\end{tabular*}

\caption{Reflectance-parameter editing. The first column shows the original ground-truth training rendering. The remaining columns remove directional anisotropy and sharpen the isotropic specular response for the ground-truth reference, ShinyNeRF, and ShinySDF. For the learned models, we set $e=0$ and increase $\kappa$ to the largest value producing stable, artifact-free renderings.}
\label{fig:remove_properties}
\end{figure}

Figures~\ref{fig:change_properties} and~\ref{fig:remove_properties} demonstrate post-training editing in ShinyNeRF and ShinySDF. Increasing $e$ elongates the highlights, reducing $\kappa$ broadens the specular response, and changing $\phi$ rotates the anisotropic pattern. The edits produce coherent appearance changes while preserving geometry and confirm that the recovered parameters control the intended material properties.

\captionsetup{skip=8pt}

\captionsetup{skip=8pt}

To further evaluate the learned decomposition, we remove directional anisotropy by setting $e=0$ and sharpen the remaining isotropic response by increasing $\kappa$, as shown in Fig.~\ref{fig:remove_properties}. For each learned model, $\kappa$ is set to the largest value that yields a stable rendering without visible noise or artifacts. The ground-truth reference receives a corresponding edit in Blender using its native material parameterization. The sharper response reveals more of the reflected environment and tests whether view-dependent illumination is separated from the editable anisotropic parameters. ShinySDF produces a cleaner result than ShinyNeRF, with less noise and a more coherent reflected structure, consistent with its smoother and more locally coherent normals. This supports a more coherent interaction between surface geometry, editable anisotropic parameters, and view-dependent appearance.

\noindent\textbf{Ablation study.}
Table~\ref{tab:shiny_sdf_ablation} progressively adds $\mathcal{L}_{\mathrm{h}}$, which stabilizes the hash-grid-conditioned residual SDF, $\mathcal{L}_{\mathrm{b}}$, which constrains the directional appearance pathway, and $\mathcal{L}_{\mathrm{cf}}$, which aligns the coarse and refined SDFs. Although the RGB metrics are not monotonic, normal MAE decreases with each addition, indicating greater surface stability. The hash-grid smoothness term $\mathcal{L}_{\mathrm{h}}$ provides the largest RGB improvement and also reduces normal error. Figure~\ref{fig:ablation_visual} shows that it suppresses local RGB noise and the corresponding normal perturbations.

\begin{table}[t]
\centering
\fontsize{8pt}{7.1pt}\selectfont
\setlength{\tabcolsep}{1.8pt}
\renewcommand{\arraystretch}{1.08}
\begin{tabular}{ccc|ccc|cc}
\hline
\multicolumn{3}{c|}{\rule{0pt}{2.2ex}Reg.}
& \multicolumn{3}{c|}{RGB metrics}
& \multicolumn{2}{c}{Normal MAE ($^\circ$)} \\
$\mathcal{L}_{\mathrm{h}}$
& $\mathcal{L}_{\mathrm{b}}$
& $\mathcal{L}_{\mathrm{cf}}$
& PSNR $\uparrow$
& SSIM $\uparrow$
& LPIPS $\downarrow$
& \makebox[0.75cm][c]{$\hat{\mathbf{n}}$} $\downarrow$
& \makebox[0.75cm][c]{$\hat{\mathbf{n}}_{\mathrm{c}}$} $\downarrow$ \\
\hline
\rule{0pt}{2.8ex}--           & --           & --           & 29.28 & 0.911 & 0.168 & 5.93 & 7.94 \\
$\checkmark$ & --           & --           & \best{30.38} & \best{0.925} & \best{0.152} & 5.69 & \second{7.28} \\
$\checkmark$ & $\checkmark$ & --           & 30.06 & 0.921 & 0.155 & \second{5.58} & 7.72 \\
$\checkmark$ & $\checkmark$ & $\checkmark$ & \second{30.14} & \second{0.923} & \best{0.152} & \best{5.47} & \best{6.45} \\
\hline
\end{tabular}

\caption{Ablation of the ShinySDF regularizers on \textit{forest} (ASPH), \textit{helmet} (CHAO), and \textit{teapot} (ASD). The terms $\mathcal{L}_{\mathrm{h}}$, $\mathcal{L}_{\mathrm{b}}$, and $\mathcal{L}_{\mathrm{cf}}$ denote hash-feature smoothness, bottleneck regularization, and coarse-to-fine SDF consistency, defined in Eqs.~\eqref{eq:hash_smoothness_loss}, \eqref{eq:bottleneck_regu_loss}, and \eqref{eq:coarse_fine_loss}. We report angular MAE for the final and coarse normals, $\hat{\mathbf{n}}$ and $\hat{\mathbf{n}}_{\mathrm{c}}$.}
\label{tab:shiny_sdf_ablation}
\end{table}

Adding $\mathcal{L}_{\mathrm{b}}$ slightly decreases the RGB metrics but further reduces final normal MAE, consistent with its role of discouraging view-dependent shortcuts through the unconstrained bottleneck. The learned gates confirm strong suppression of this pathway, with $g_{\mathrm{b}}=5.23{\times}10^{-4}$ on \textit{helmet}, $4.76{\times}10^{-4}$ on \textit{teapot}, and $1.40{\times}10^{-4}$ on \textit{forest}. Since the gates are softmax-normalized, the directional MLP relies mainly on the explicit anisotropic encoding, and the more constrained appearance pathway is accompanied by a more stable surface. Figure~\ref{fig:ablation_visual} also shows improved normal detail around the \textit{teapot} lid and spout opening while preserving coherent RGB reconstruction.

\captionsetup{skip=8pt}
\begin{figure}[t]
\centering
\scriptsize
\setlength{\tabcolsep}{1.2pt}
\renewcommand{\arraystretch}{1.03}

\setlength{\aboverulesep}{0.06em}
\setlength{\belowrulesep}{0.02em}
\setlength{\cmidrulewidth}{0.25pt}

\newcommand{\ablationobjectsep}{%
  \\[-0.5em]%
  \cmidrule(l{0.30\columnwidth}r{0.30\columnwidth}){2-5}
  \\[-0.65em]%
}

\newcommand{\ablationtwobbox}[1]{%
  \begin{tikzpicture}
    \node[anchor=south west,inner sep=0] (img) at (0,0) {#1};
    \begin{scope}[x={(img.south east)},y={(img.north west)}]
      \pgfmathsetmacro{\xminA}{max((26-4)/158,0)}
      \pgfmathsetmacro{\xmaxA}{min((66+4)/158,1)}
      \pgfmathsetmacro{\yminA}{1 - min((97+4)/127,1)}
      \pgfmathsetmacro{\ymaxA}{1 - max((57-4)/127,0)}
      \draw[red,line width=0.8pt] (\xminA,\yminA) rectangle (\xmaxA,\ymaxA);

      \pgfmathsetmacro{\xminB}{max((97-4)/158,0)}
      \pgfmathsetmacro{\xmaxB}{min((155+4)/158,1)}
      \pgfmathsetmacro{\yminB}{1 - min((126+4)/127,1)}
      \pgfmathsetmacro{\ymaxB}{1 - max((68-4)/127,0)}
      \draw[red,line width=0.8pt] (\xminB,\yminB) rectangle (\xmaxB,\ymaxB);
    \end{scope}
  \end{tikzpicture}%
}

\begin{tabular}{@{}c@{\hspace{2pt}}cccc@{}}
& \hspace{-8pt}\scriptsize{GT}
& \hspace{-8pt}\scriptsize{None}
& \hspace{-8pt}\scriptsize{$\mathcal{L}_{\mathrm{h}}$}
& \hspace{-8pt}\scriptsize{$\mathcal{L}_{\mathrm{h}}+\mathcal{L}_{\mathrm{b}}$} \\[2pt]

\raisebox{-28pt}[0pt][0pt]{\rotatebox[origin=c]{90}{\scriptsize RGB}} &
\ablationtwobbox{%
  \includegraphics[width=0.215\columnwidth]{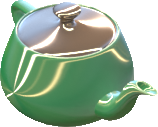}%
} &
\includegraphics[width=0.215\columnwidth]{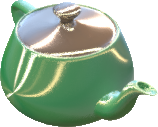} &
\includegraphics[width=0.215\columnwidth]{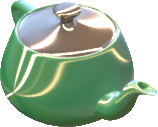} &
\includegraphics[width=0.215\columnwidth]{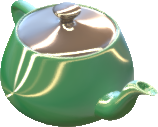} \\[-1pt]

&
\includegraphics[width=0.205\columnwidth,bb=0 0 158 127,viewport={26bp 30bp 66bp 70bp},clip]{figures/ablation/gt_rgb.png} &
\includegraphics[width=0.205\columnwidth,bb=0 0 158 127,viewport={26bp 30bp 66bp 70bp},clip]{figures/ablation/none_rgb.png} &
\includegraphics[width=0.205\columnwidth,bb=0 0 158 127,viewport={26bp 30bp 66bp 70bp},clip]{figures/ablation/hash_rgb.png} &
\includegraphics[width=0.205\columnwidth,bb=0 0 158 127,viewport={26bp 30bp 66bp 70bp},clip]{figures/ablation/bottleneck_rgb.png} \\[-1pt]

&
\includegraphics[width=0.205\columnwidth,bb=0 0 158 127,viewport={97bp 1bp 155bp 59bp},clip]{figures/ablation/gt_rgb.png} &
\includegraphics[width=0.205\columnwidth,bb=0 0 158 127,viewport={97bp 1bp 155bp 59bp},clip]{figures/ablation/none_rgb.png} &
\includegraphics[width=0.205\columnwidth,bb=0 0 158 127,viewport={97bp 1bp 155bp 59bp},clip]{figures/ablation/hash_rgb.png} &
\includegraphics[width=0.205\columnwidth,bb=0 0 158 127,viewport={97bp 1bp 155bp 59bp},clip]{figures/ablation/bottleneck_rgb.png}
\ablationobjectsep

\raisebox{-28pt}[0pt][0pt]{\rotatebox[origin=c]{90}{\scriptsize $\hat{\mathbf{n}}$}} &
\ablationtwobbox{%
  \includegraphics[width=0.215\columnwidth]{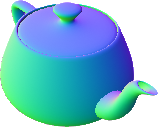}%
} &
\includegraphics[width=0.215\columnwidth]{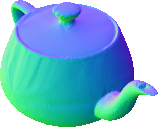} &
\includegraphics[width=0.215\columnwidth]{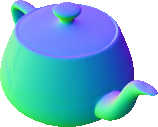} &
\includegraphics[width=0.215\columnwidth]{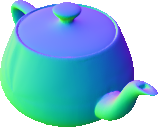} \\[-1pt]

&
\includegraphics[width=0.205\columnwidth,bb=0 0 158 127,viewport={26bp 30bp 66bp 70bp},clip]{figures/ablation/gt_normal.png} &
\includegraphics[width=0.205\columnwidth,bb=0 0 158 127,viewport={26bp 30bp 66bp 70bp},clip]{figures/ablation/none_normal.png} &
\includegraphics[width=0.205\columnwidth,bb=0 0 158 127,viewport={26bp 30bp 66bp 70bp},clip]{figures/ablation/hash_normal.png} &
\includegraphics[width=0.205\columnwidth,bb=0 0 158 127,viewport={26bp 30bp 66bp 70bp},clip]{figures/ablation/bottleneck_normal.png} \\[-1pt]

&
\includegraphics[width=0.205\columnwidth,bb=0 0 158 127,viewport={97bp 1bp 155bp 59bp},clip]{figures/ablation/gt_normal.png} &
\includegraphics[width=0.205\columnwidth,bb=0 0 158 127,viewport={97bp 1bp 155bp 59bp},clip]{figures/ablation/none_normal.png} &
\includegraphics[width=0.205\columnwidth,bb=0 0 158 127,viewport={97bp 1bp 155bp 59bp},clip]{figures/ablation/hash_normal.png} &
\includegraphics[width=0.205\columnwidth,bb=0 0 158 127,viewport={97bp 1bp 155bp 59bp},clip]{figures/ablation/bottleneck_normal.png} \\[2pt]

\end{tabular}

\caption{Qualitative ablation of the hash-grid smoothness and bottleneck regularization terms. Comparison of RGB renderings and final SDF normals $\hat{\mathbf{n}}$ without the proposed regularizers, with $\mathcal{L}_{\mathrm{h}}$, and with $\mathcal{L}_{\mathrm{h}}+\mathcal{L}_{\mathrm{b}}$.}
\label{fig:ablation_visual}
\end{figure}

\captionsetup{skip=8pt}
\begin{figure}[t]
\centering
\scriptsize
\setlength{\tabcolsep}{0.8pt}
\renewcommand{\arraystretch}{1.02}

\newlength{\ablationw}
\setlength{\ablationw}{0.305\columnwidth}

\begin{tabular}{@{}c@{\hspace{1pt}}ccc@{}}
&
\makebox[\ablationw][c]{\scriptsize GT}
&
\makebox[\ablationw][c]{\scriptsize $\mathcal{L}_{\mathrm{h}}+\mathcal{L}_{\mathrm{b}}$}
&
\makebox[\ablationw][c]{\scriptsize $\mathcal{L}_{\mathrm{h}}+\mathcal{L}_{\mathrm{b}}+\mathcal{L}_{\mathrm{cf}}$}
\\[2pt]

\raisebox{-10pt}[0pt][0pt]{\rotatebox[origin=c]{90}{\scriptsize $\hat{\mathbf{n}}_{\mathrm{c}}$}} &
\imgwithbboxpixels{%
  \includegraphics[width=\ablationw]{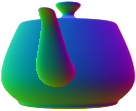}%
}{136}{111}{20}{2}{73}{46} &
\includegraphics[width=\ablationw]{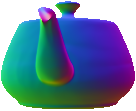} &
\includegraphics[width=\ablationw]{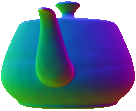}
\\[-1pt]

&
\includegraphics[width=\ablationw,bb=0 0 136 111,viewport={20bp 65bp 73bp 109bp},clip]{figures/ablation/second_figure/gt_normal.png} &
\includegraphics[width=\ablationw,bb=0 0 136 111,viewport={20bp 65bp 73bp 109bp},clip]{figures/ablation/second_figure/b_coarse_normals.png} &
\includegraphics[width=\ablationw,bb=0 0 136 111,viewport={20bp 65bp 73bp 109bp},clip]{figures/ablation/second_figure/full_coarse_normals.png}
\\[1pt]

\end{tabular}

\caption{Qualitative effect of the coarse-to-fine consistency loss on coarse SDF normals $\hat{\mathbf{n}}_{\mathrm{c}}$. Adding $\mathcal{L}_{\mathrm{cf}}$ improves the alignment of the coarse field with the ground-truth surface normals.}
\label{fig:ablation_visual_2}
\end{figure}

\captionsetup{skip=8pt}
\begin{figure}[t]
\centering
\scriptsize
\setlength{\tabcolsep}{1.2pt}
\renewcommand{\arraystretch}{1.03}

\setlength{\aboverulesep}{0.06em}
\setlength{\belowrulesep}{0.02em}
\setlength{\cmidrulewidth}{0.25pt}

\newcommand{\coarsefineobjectsep}{%
  \\[0.03em]%
  \cmidrule(l{0.30\columnwidth}r{0.30\columnwidth}){2-5}
  \\[-0.65em]%
}

\newcommand{\objectlabelmanual}[2]{%
  \raisebox{#1}[0pt][0pt]{%
    \rotatebox[origin=c]{90}{\scriptsize #2}%
  }%
}

\begin{tabular*}{\columnwidth}{@{\extracolsep{\fill}}ccccc@{}}
& \scriptsize{\shortstack{Reference\\RGB}}
& \scriptsize{\shortstack{AniSDF\\$\hat{\mathbf{n}}$}}
& \scriptsize{\shortstack{ShinySDF\\$\hat{\mathbf{n}}_{\mathrm{c}}$}}
& \scriptsize{\shortstack{ShinySDF\\$\hat{\mathbf{n}}$}} \\[2pt]

\objectlabelmanual{15pt}{\textit{Doll} (AERO)} &
\imgwithbboxpixels{%
  \includegraphics[width=0.215\columnwidth]{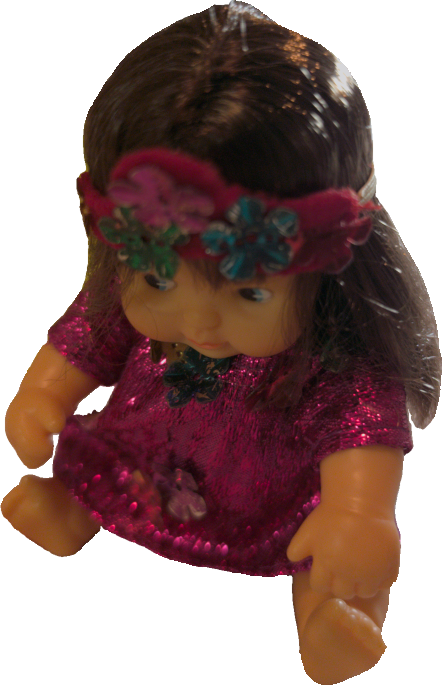}%
}{442}{685}{266}{421}{400}{550} &
\includegraphics[width=0.215\columnwidth]{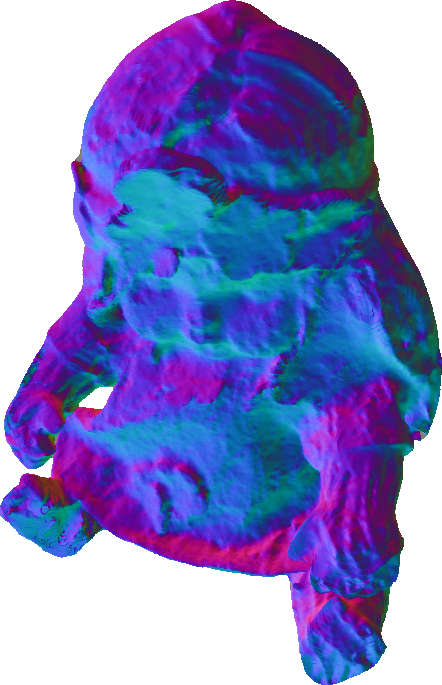} &
\includegraphics[width=0.215\columnwidth]{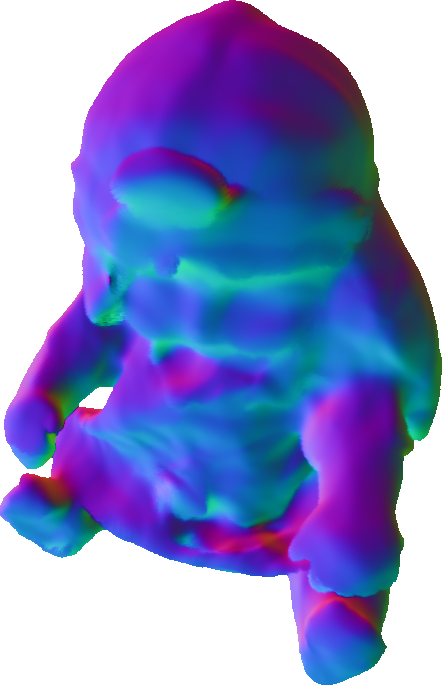} &
\includegraphics[width=0.215\columnwidth]{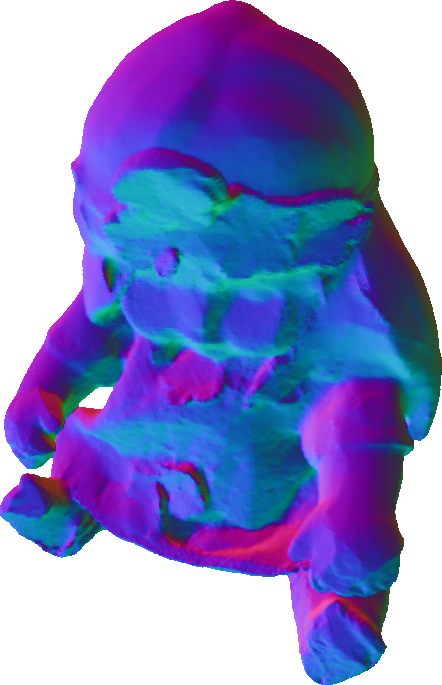} \\[-1pt]

&
\includegraphics[width=0.215\columnwidth,trim={266bp 135bp 42bp 421bp},clip]{figures/coarse_n_fine_normals/barriguitas/barriguitas_gt.png} &
\includegraphics[width=0.215\columnwidth,trim={266bp 135bp 42bp 421bp},clip]{figures/coarse_n_fine_normals/barriguitas/barriguitas_anisdf.png} &
\includegraphics[width=0.215\columnwidth,trim={266bp 135bp 42bp 421bp},clip]{figures/coarse_n_fine_normals/barriguitas/barriguitas_coarse.png} &
\includegraphics[width=0.215\columnwidth,trim={266bp 135bp 42bp 421bp},clip]{figures/coarse_n_fine_normals/barriguitas/barriguitas_fine.png}
\coarsefineobjectsep

\objectlabelmanual{0pt}{\textit{Helmet} (CHAO)} &
\imgwithbboxpixels{%
  \includegraphics[width=0.215\columnwidth]{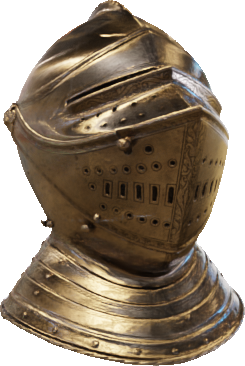}%
}{245}{366}{20}{224}{95}{306} &
\includegraphics[width=0.215\columnwidth]{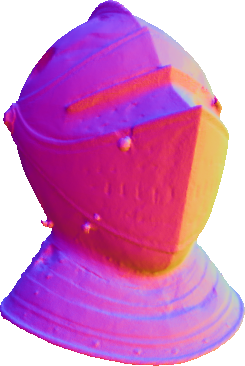} &
\includegraphics[width=0.215\columnwidth]{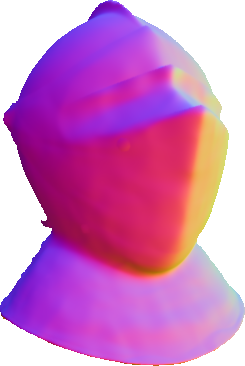} &
\includegraphics[width=0.215\columnwidth]{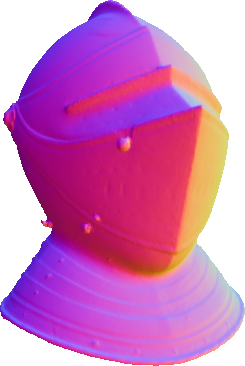} \\[-1pt]

&
\includegraphics[width=0.215\columnwidth,trim={20bp 60bp 150bp 224bp},clip]{figures/coarse_n_fine_normals/helmet/helmet_gt.png} &
\includegraphics[width=0.215\columnwidth,trim={20bp 60bp 150bp 224bp},clip]{figures/coarse_n_fine_normals/helmet/helmet_anisdf.png} &
\includegraphics[width=0.215\columnwidth,trim={20bp 60bp 150bp 224bp},clip]{figures/coarse_n_fine_normals/helmet/helmet_coarse.png} &
\includegraphics[width=0.215\columnwidth,trim={20bp 60bp 150bp 224bp},clip]{figures/coarse_n_fine_normals/helmet/helmet_fine.png}
\coarsefineobjectsep

\objectlabelmanual{-25pt}{\textit{Ashtray} (ASD)} &
\imgwithbboxpixels{%
  \includegraphics[width=0.215\columnwidth]{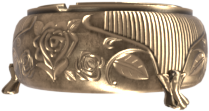}%
}{209}{111}{31}{19}{79}{82} &
\includegraphics[width=0.215\columnwidth]{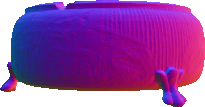} &
\includegraphics[width=0.215\columnwidth]{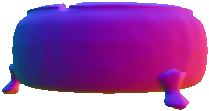} &
\includegraphics[width=0.215\columnwidth]{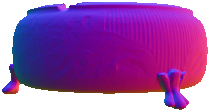} \\[-1pt]

&
\includegraphics[width=0.215\columnwidth,trim={31bp 29bp 130bp 19bp},clip]{figures/coarse_n_fine_normals/ashtray/ashtray_gt.png} &
\includegraphics[width=0.215\columnwidth,trim={31bp 29bp 130bp 19bp},clip]{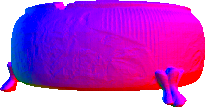} &
\includegraphics[width=0.215\columnwidth,trim={31bp 29bp 130bp 19bp},clip]{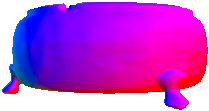} &
\includegraphics[width=0.215\columnwidth,trim={31bp 29bp 130bp 19bp},clip]{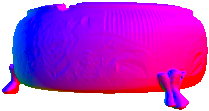} \\[2pt]

\end{tabular*}

\caption{Comparison of surface normals produced by AniSDF and ShinySDF. ShinySDF estimates both a coarse SDF normal field $\hat{\mathbf{n}}_{\mathrm{c}}$ and a final refined normal field $\hat{\mathbf{n}}$. Saturation is increased in the \textit{ashtray} zoomed crops for clearer visualization.}
\label{fig:coarse_fine_normals}
\end{figure}

The coarse-to-fine consistency loss $\mathcal{L}_{\mathrm{cf}}$ mainly improves the coarse SDF branch. It yields the best coarse normal accuracy and the lowest final normal error in Table~\ref{tab:shiny_sdf_ablation}, while maintaining similar RGB performance. Figure~\ref{fig:ablation_visual_2} shows that the coarse normals become better aligned with the reference surface after adding $\mathcal{L}_{\mathrm{cf}}$.

Figure~\ref{fig:coarse_fine_normals} further illustrates the coarse-to-fine design on synthetic and real examples. The coarse normals $\hat{\mathbf{n}}_{\mathrm{c}}$ provide a smooth geometric anchor, while the final normals $\hat{\mathbf{n}}$ recover local detail through the residual SDF branch. Compared with AniSDF, the final ShinySDF normals show fewer local deformations and more coherent surface structure.

\subsection{Limitations}
\label{sec:limitations}

\captionsetup{skip=8pt}
\begin{figure}[ht]
\centering
\scriptsize
\setlength{\tabcolsep}{2pt}
\renewcommand{\arraystretch}{1.05}

\begin{tabular*}{\columnwidth}{@{\extracolsep{\fill}}ccc@{}}
\scriptsize{GT RGB} & \scriptsize{ShinySDF RGB} & \scriptsize{ShinySDF $\hat{\mathbf{n}}$} \\[2pt]

\imgwithbboxpixels{%
  \includegraphics[width=0.31\columnwidth]{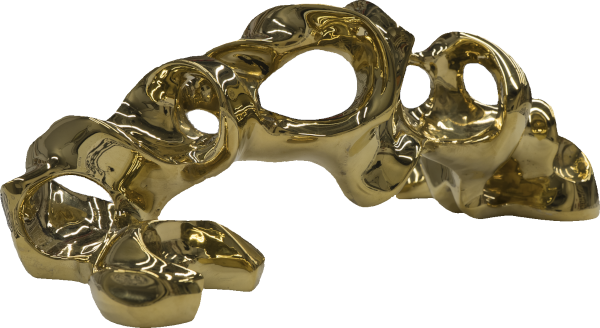}%
}{600}{328}{390}{48}{521}{206} &
\includegraphics[width=0.31\columnwidth]{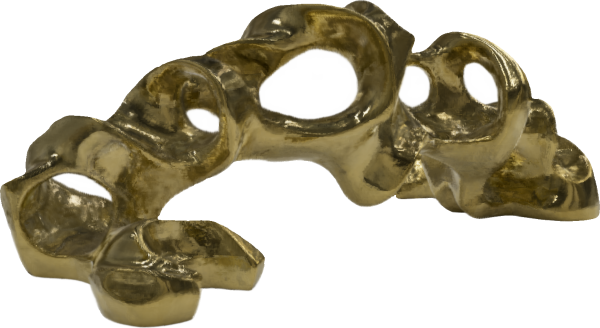} &
\includegraphics[width=0.31\columnwidth]{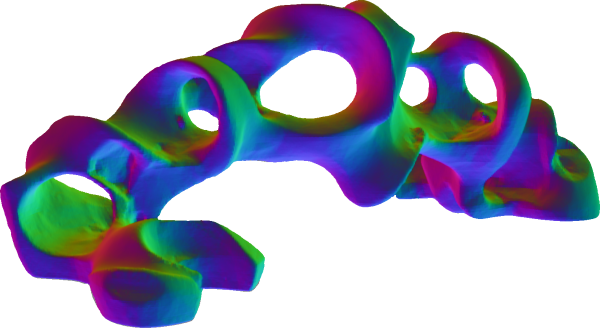} \\[3pt]

\includegraphics[width=0.31\columnwidth,viewport={390 122 521 280},clip]{figures/inter-reflection/gt_rgb.png} &
\includegraphics[width=0.31\columnwidth,viewport={390 122 521 280},clip]{figures/inter-reflection/shinysdf_rgb.png} &
\includegraphics[width=0.31\columnwidth,viewport={390 122 521 280},clip]{figures/inter-reflection/shinysdf_normal.png}
\end{tabular*}

\caption{Failure case due to inter-reflections on the \textit{door handle} scene (DHUB). Left to right: ground-truth RGB image, ShinySDF RGB rendering, and corresponding final SDF normal map $\hat{\mathbf{n}}$.}
\label{fig:rgb_normal_compare}
\end{figure}

ShinySDF inherits limitations from analytic reflectance modeling, SDF-based neural rendering, and real-object capture.

\noindent\textbf{Reflectance ambiguity.}
Estimating anisotropic material parameters from images is inherently ambiguous. Different combinations of anisotropy strength $e$, concentration $\kappa$, tangent orientation $\phi$, geometry, and illumination can produce similar view-dependent effects. Consequently, the predicted material maps may deviate from the ground truth while still explaining the observed appearance. Fig.~\ref{fig:sphere_physics} shows that ShinySDF recovers the spatial structure of the anisotropic parameters but may deviate from the reference, especially when highlights are weak, smooth, or sparsely observed.

\noindent\textbf{Finite anisotropic lobe approximation.}
The anisotropic directional encoding approximates an ASG lobe with a fixed finite mixture of vMF lobes, limiting the expressiveness of the reflectance representation. Very sharp, highly elongated, or high-frequency anisotropic highlights may therefore be oversmoothed or only partially represented, affecting the fidelity of the recovered material parameters.

\noindent\textbf{Inter-reflections and indirect illumination.}
ShinySDF does not explicitly model multiple-bounce light transport, inter-reflections, or other indirect illumination. In Fig.~\ref{fig:rgb_normal_compare}, the normal map remains coherent, but the RGB rendering fails in regions affected by inter-reflections because the appearance model does not account for light reflected between nearby object parts.

\noindent\textbf{Foreground and background separation.}
ShinySDF requires object masks and does not separate foreground, background, or external occluders. For DHUB and AERO, masks obtained with SAM2~\cite{ravi2025sam2} may be inconsistent across views near thin structures, reflective boundaries, and low-contrast contours, affecting geometry and
appearance near contours and specular regions. Joint foreground-background modeling could improve robustness to imperfect masks and less controlled capture settings.

\noindent\textbf{Optimization and loss-weight sensitivity.}
ShinySDF uses the multi-term objective in Eq.~\eqref{eq:loss_complete}, combining RGB reconstruction, SDF regularization, and the proposed regularizers. As in other multi-term methods~\cite{verbin2022refnerf,li2023neuralangelo,gao2025anisdf}, these weights affect training stability and the balance between image quality, surface smoothness, and material decomposition.

\noindent\textbf{Real-capture and calibration limitations.}
DHUB and AERO are captured under practical rather than fully controlled laboratory conditions. As the photographer moves around the object, views may contain photographer reflections, temporary light-source occlusions, or small illumination changes. COLMAP automatically estimates camera poses and intrinsics, which may introduce residual errors in reflective, weakly textured, or partially occluded regions. These factors may affect real-scene results but also reflect the practical challenges of reconstructing anisotropic objects
from real image collections.
\section{Conclusion}
\label{sec:conclusion}

This work introduced an interpretable anisotropic reflectance representation for density- and surface-based neural rendering of objects with specular and anisotropic appearance. It models spatially varying anisotropy strength, specular concentration, and tangent orientation through an ASG-based formulation whose parameters can be edited after training to control highlight elongation, sharpness, and orientation. Its surface-based instantiation, ShinySDF, couples view-dependent reflectance to geometry through local tangent--bitangent--normal frames derived from the final SDF and combines a coarse-to-fine SDF representation with dedicated regularizers for geometry, hash-grid features, and the appearance bottleneck.

Across synthetic and real-world datasets, ShinySDF provides the most consistent balance between geometry reconstruction and novel-view synthesis, achieving the lowest normal MAE on all synthetic benchmarks while maintaining competitive image quality. On real-world museum artifacts and everyday objects, it produces cleaner normal fields and more coherent geometry than AniSDF, particularly for strongly reflective and direction-dependent materials. These results support explicit surface geometry as a strong foundation for anisotropic neural rendering, where accurate normals and stable local reflection frames are essential for faithful, interpretable, and editable view-dependent appearance.

Remaining limitations include ambiguities among geometry, illumination, and material parameters, as well as the finite vMF-mixture approximation of anisotropic lobes. The method also lacks explicit modeling of multiple-bounce reflections and foreground--background separation, and remains sensitive to calibration errors in real captures. Addressing these challenges is a promising direction toward more faithful digital reconstruction of reflective and anisotropic objects, particularly in cultural heritage scenarios.
\section*{Statements and Declarations}

\noindent\textbf{Funding.}
Albert Barreiro is supported by Eurecat's ``Vicente López'' PhD grant
programme. This work was partially supported by project
PID2021-122136OB-C22, funded by MCIN/AEI/10.13039/501100011033.

\noindent\textbf{Competing interests.}
The authors have no relevant interests to disclose.

\noindent\textbf{Data availability.}
The ASD, ASPH, and CHAO datasets used in this study are available through
the ShinyNeRF project website at \url{https://multimedia-eurecat.github.io/ShinyNeRF/}.
The DHUB and AERO datasets introduced in this study will be made publicly
available upon acceptance of the manuscript at
\url{https://multimedia-eurecat.github.io/ShinySDF/}.

\medskip

\noindent\textbf{Code availability.}
The source code for ShinySDF will be made publicly available through the ShinySDF project website at \url{https://multimedia-eurecat.github.io/ShinySDF/} upon acceptance of the manuscript.

\backmatter

\section*{Acknowledgements}

The authors thank the Museu del Disseny de Barcelona for granting access to its
collection and allowing the image capture of the cultural and design heritage
objects used in the DHUB dataset.

\begin{appendices}

\renewcommand{\thefigure}{A\arabic{figure}}
\setcounter{figure}{0}

\section{IDE for vMF mixtures}
\label{sec:app_vmf_ide}

Following Ref-NeRF~\cite{verbin2022refnerf}, the integrated directional encoding of a directional distribution $p$ is defined as the expected value of a set of spherical harmonic functions:
\begin{equation}
\mathrm{IDE}(p)
=
\left\{
\mathbb{E}_{\mathbf{v}\sim p}
\left[
Y_{\ell}^{q}(\mathbf{v})
\right]
:
(\ell,q)\in\mathcal{M}_{\mathrm{IDE}}
\right\},
\label{eq:app_ide_definition}
\end{equation}
where $Y_{\ell}^{q}$ denotes the spherical harmonic of degree $\ell$ and order $q$. The index set $\mathcal{M}_{\mathrm{IDE}}$ includes degrees $\ell\in\{1,2,4,\ldots,2^{K-1}\}$ and orders $q=0,\ldots,\ell$, where $K$ is the number of frequency levels. We use $K=5$, corresponding to degrees $\ell\in\{1,2,4,8,16\}$. The real and imaginary parts of the resulting coefficients are concatenated, producing a $72$-dimensional encoding.

For a vMF distribution with mean direction $\mathbf{z}$ and concentration $\kappa$, the expectation of each spherical harmonic has the closed-form expression
\begin{equation}
\mathbb{E}_{\mathbf{v}\sim
\mathrm{vMF}(\mathbf{z},\kappa)}
\left[
Y_{\ell}^{q}(\mathbf{v})
\right]
=
A_{\ell}(\kappa)
Y_{\ell}^{q}(\mathbf{z}),
\label{eq:app_vmf_expectation}
\end{equation}
where the attenuation function is approximated as
\begin{equation}
A_{\ell}(\kappa)
\approx
\exp
\left(
-\frac{\ell(\ell+1)}{2\kappa}
\right).
\label{eq:app_vmf_attenuation}
\end{equation}

Substituting the vMF mixture in Eq.~\eqref{eq:vmf-mix} into the IDE definition in Eq.~\eqref{eq:app_ide_definition} and applying the linearity of expectation yields the weighted combination of vMF encodings in Eq.~\eqref{eq:ide-mix}.

\section{Implementation details}
\label{sec:details}

This appendix reports the implementation configuration used across all experiments.

\subsection{Network architecture}
\label{sec:app_architecture}

ShinySDF combines a lightweight coarse geometry branch with higher-capacity
spatial and directional networks. The coarse SDF MLP receives an $8$-band
positional encoding and has two ReLU layers of width $64$. It is initialized as
a sphere of radius \(0.5\) centered at the origin, while the residual SDF output
is initialized to zero. Therefore, the initial field satisfies
\(S_f(\mathbf{p})=S_c(\mathbf{p})\), and its zero level set is the coarse sphere.
The spatial and directional MLPs follow the ShinyNeRF architecture, each using
eight ReLU hidden layers of width $256$.

The spatial MLP is conditioned on the coarse feature vector
$\mathbf{F}(\mathbf{p})$, the coarse SDF $S_c(\mathbf{p})$, and the hash-grid
encoding of the input point. The bottleneck feature $\mathbf{b}$ has dimension
$32$, and the degree-$5$ anisotropic IDE has dimension $72$. The auxiliary
ASG2vMF MLP has three hidden layers of width $128$ with LeakyReLU activations.
It is pretrained offline and frozen during ShinySDF optimization.

\subsection{Progressive hash-grid encoding}
\label{sec:app_hash_grid}

The residual SDF branch uses a Progressive Band Hash Grid encoding inspired by
Neuralangelo~\cite{li2023neuralangelo}. It has $16$ levels with $2$ features per
level, a hash-table size of $2^{19}$, base resolution $32$, and per-level scale
$1.3195$. The input coordinates are concatenated with the hash-grid features
before entering the spatial MLP.

To stabilize early optimization, only the first $10$ levels are active initially.
After $5000$ iterations, the remaining higher-resolution levels are enabled at a
rate of one every $1000$ iterations. For the hash-feature smoothness loss in
Eq.~\eqref{eq:hash_smoothness_loss}, $\mathbf{p}'_i$ is obtained by randomly
displacing $\mathbf{p}_i$ by $0.01$ within its local tangent plane. The loss
weight increases
linearly from $0$ to $100$ during the first $10000$ training steps:
\begin{equation}
\lambda_{\mathrm{h}}(k)
=
100
\cdot
\operatorname{clip}
\left(
\frac{k}{10000},
0,
1
\right),
\end{equation}
where $k$ is the training iteration and $\operatorname{clip}(x,0,1)$ clamps its first argument $x$ to the interval $[0,1]$. The weight remains constant after this warm-up.

\subsection{ASG2vMF pretraining}
\label{sec:app_asg2vmf_pretraining}

The auxiliary ASG2vMF network is pretrained offline to approximate normalized
ASG lobes with symmetric vMF mixtures. For numerical stability, its input is
the log-bandwidth vector
$[\log\lambda,\log\mu,\log(\mu/\lambda)]$. The log-ratio measures anisotropy,
with $\log(\mu/\lambda)=0$ corresponding to the isotropic case
$\mu=\lambda$. Each log-bandwidth component is positionally encoded using $10$ frequency
bands to capture high-frequency variation.

The pretraining objective is the ASG matching loss in
Eq.~\eqref{eq:pretrain-loss}, with $\gamma_{\mathrm{JS}}=0.3$. Both
$p_{\mathrm{ASG}}$ and $\hat{p}_{\mathrm{ASG}}$ are evaluated on a fixed grid
over the main-lobe hemisphere and normalized using the solid angle of each grid
cell, so both integrate to one and can be compared directly. Bandwidths are
sampled from
$\lambda,\mu\in[10^{-2},600]$ with $\lambda\geq\mu$.

\subsection{SDF-to-opacity conversion}
\label{sec:app_sdf_to_opacity}

Following HF-NeuS~\cite{wang2022hfneus}, ShinySDF converts the final SDF $S_f$ into opacity weights using a local SDF-to-opacity formulation. For a ray sample $\mathbf{p}_i=\mathbf{r}(t_i)$, the SDF value is first mapped through
\begin{equation}
\label{eq:app_sdf_sigmoid}
\Phi_i
=
\sigma
\left(
\frac{S_f(\mathbf{p}_i)}{\ell_S}
\right),
\end{equation}
where $\sigma$ is the logistic sigmoid and $\ell_S>0$ is a learned transition scale controlling the sharpness around the zero level set.

For each ray interval, the local opacity contribution is
\begin{equation}
\label{eq:app_hfneus_eta}
\eta_i
=
\frac{1}{\ell_S}
\left(
1-\Phi_i
\right)
\left(
-\tilde{\chi}_i
\right)
\Delta t_i,
\end{equation}
where $\Delta t_i=t_{i+1}-t_i$, $\widetilde{\chi}_i\leq0$ is the scheduled version of the ray-normal cosine $\chi_i=\hat{\mathbf{d}}^\top\hat{\mathbf{n}}(\mathbf{p}_i)$, and $\hat{\mathbf{n}}(\mathbf{p}_i)$ is computed from the gradient of $S_f$. The sample opacity is $\alpha_i=1-\exp(-\eta_i)$.

The resulting weights $w_i=T_i\alpha_i$ are used in
Eq.~\eqref{eq:volume-rendering}. All weights for color rendering and training
losses are computed from $S_f$, with no separate coarse weights from $S_c$.

\subsection{Ray sampling and pruning}
\label{sec:app_ray_sampling}

Samples are generated by fixed-step ray marching with occupancy-grid pruning.
Each ray contains up to $1024$ candidate points before pruning. The occupancy grid is updated from $S_f$ and skips empty 3D intervals, treating cells with estimated occupancy below $0.001$ as empty. Rays with no valid samples after pruning are discarded. No learned proposal network is used, since pruning is driven directly by the SDF-based occupancy estimate.

Dynamic ray sampling adjusts the batch from 256 to at most 8192 input rays to maintain an approximately stable number of samples after pruning. For masked scenes, background pixels are composited with a random color to avoid conditioning on a fixed background.

\subsection{Computational resources and runtime}
\label{sec:app_runtime}

All experiments were trained on one NVIDIA Tesla V100 GPU with 32~GB of
memory. Peak usage is dataset-dependent, reaching approximately 31~GB for DHUB
and 27~GB for AERO under the default configuration. Optimization takes
$17\pm2$ hours per object on average.

\section{Loss definitions}
\label{sec:app_loss_definitions}

This appendix defines the ShinySDF terms in Sec.~\ref{sec:training_objective} and compares them with the ShinyNeRF objective. Normalization constants are omitted for compactness, and each term is averaged over the corresponding rays, samples, or valid sample pairs.

\subsection{ShinySDF loss terms}
\label{sec:app_shinysdf_losses}

\paragraph{Photometric reconstruction}
The rendered color is supervised using both $\ell_1$ and $\ell_2$ photometric losses:
\begin{align}
\mathcal{L}_{\ell_1}
&=
\left\|
C(\mathbf{o},\hat{\mathbf d})
-
C_{\mathrm{gt}}(\mathbf{o},\hat{\mathbf d})
\right\|_1 ,
\label{eq:app_l1_loss}
\\
\mathcal{L}_{\ell_2}
&=
\left\|
C(\mathbf{o},\hat{\mathbf d})
-
C_{\mathrm{gt}}(\mathbf{o},\hat{\mathbf d})
\right\|_2^2 .
\label{eq:app_l2_loss}
\end{align}

\paragraph{Foreground mask}
For datasets with foreground masks, the accumulated opacity
$\hat{O}=\sum_i w_i$ is supervised with binary cross-entropy, following the
mask-supervised configuration of NeuS~\cite{wang2021neus}:
\begin{equation}
\mathcal{L}_{\mathrm{msk}}
=
-
\left[
M\log \hat{O}
+
(1-M)\log(1-\hat{O})
\right],
\label{eq:app_msk_loss}
\end{equation}
where $M$ denotes the ground-truth mask.

\paragraph{Adaptive eikonal regularization}
Following neural implicit-surface methods that impose the eikonal
constraint~\cite{gropp2020implicit,wang2021neus,li2023neuralangelo}, we apply an
adaptive eikonal penalty to both the coarse and final SDFs. To reduce the
influence of poorly reconstructed rays, the penalty is weighted by the
channel-averaged RGB error of each training ray
$r=(\mathbf{o},\hat{\mathbf d})$:
\begin{equation}
e_r
=
\frac{1}{3}
\left\|
C(\mathbf{o},\hat{\mathbf d})
-
C_{\mathrm{gt}}(\mathbf{o},\hat{\mathbf d})
\right\|_2^2 .
\end{equation}
The corresponding stop-gradient confidence weight is
\begin{equation}
a_r
=
\operatorname{sg}
\left(
\frac{\lambda_{\mathrm{ad}}}
{e_r+\lambda_{\mathrm{ad}}}
\right),
\end{equation}
where $\operatorname{sg}(\cdot)$ denotes stop-gradient and
$\lambda_{\mathrm{ad}}>0$ controls how rapidly the confidence decreases with
increasing photometric error. Each sample inherits the confidence of its parent
ray, $a_i=a_{r(i)}$. For an SDF $S$, the adaptive eikonal term is
\begin{equation}
\mathcal{E}(S)
=
\sum_i
a_i
\left(
\left\|
\nabla_{\mathbf{p}} S(\mathbf{p}_i)
\right\|_2
-
1
\right)^2 ,
\end{equation}
and the final eikonal loss is
\begin{equation}
\mathcal{L}_{\mathrm{eik}}
=
\frac{1}{2}
\left(
\mathcal{E}(S_c)
+
\mathcal{E}(S_f)
\right).
\label{eq:app_eik_loss}
\end{equation}

\paragraph{SDF sparsity}
Following SparseNeuS~\cite{long2022sparseneus}, we suppress spurious free
surfaces by applying the following sparsity loss to the coarse SDF:
\begin{equation}
\mathcal{L}_{\mathrm{sp}}
=
\sum_i
\exp
\left(
-
\left|
S_c(\mathbf{p}_i)
\right|
\right).
\label{eq:app_sp_loss}
\end{equation}

\paragraph{Coarse SDF curvature}
Following Neuralangelo~\cite{li2023neuralangelo}, we penalize the Laplacian of
the coarse SDF:
\begin{equation}
\mathcal{L}_{\mathrm{curv}}
=
\sum_i
\left|
\nabla_{\mathbf{p}}^2 S_c(\mathbf{p}_i)
\right| .
\label{eq:app_curv_loss}
\end{equation}

\paragraph{Accumulated opacity}
Following VMesh~\cite{guo2023vmesh}, a binary-entropy penalty encourages each
ray to become either transparent or opaque:
\begin{equation}
\mathcal{L}_{\mathrm{opq}}
=
-
\left[
\hat{O}\log \hat{O}
+
(1-\hat{O})\log(1-\hat{O})
\right].
\label{eq:app_opq_loss}
\end{equation}

\paragraph{Per-sample entropy}
Motivated by the ray-entropy regularization of InfoNeRF~\cite{kim2022infonerf},
we apply binary-entropy penalties to the per-sample opacities $\alpha_i$ and
rendering weights $w_i$:
\begin{equation}
\mathcal{L}_{\mathrm{ent}}
=
\sum_i
\left[
h_{\mathrm{bin}}(w_i)
+
h_{\mathrm{bin}}(\alpha_i)
\right],
\label{eq:app_ent_loss}
\end{equation}
where $h_{\mathrm{bin}}(u)=-u\log u-(1-u)\log(1-u)$.

\paragraph{Distortion regularization}
Following mip-NeRF~360~\cite{barron2022mipnerf360}, the distortion loss
regularizes the rendering-weight distribution along each ray:
\begin{equation}
\begin{aligned}
\mathcal{L}_{\mathrm{dist}}
=&\;
\sum_{i,j}
w_i w_j
\left|
\frac{t_i+t_{i+1}}{2}
-
\frac{t_j+t_{j+1}}{2}
\right| \\
&+
\frac{1}{3}
\sum_i
w_i^2(t_{i+1}-t_i).
\end{aligned}
\label{eq:app_dist_loss}
\end{equation}

\paragraph{Normal orientation}
Following Ref-NeRF~\cite{verbin2022refnerf}, visible surface samples are
regularized to face the camera, with $w_i$ focusing the penalty on samples that
contribute to the rendered pixel:
\begin{equation}
\mathcal{L}_{\mathrm{ori}}
=
\sum_i
w_i
\max
\left(
0,
\hat{\mathbf{n}}_i\cdot\hat{\mathbf{d}}
\right)^2 .
\label{eq:app_ori_loss}
\end{equation}

\subsection{ShinyNeRF loss terms}
\label{sec:app_shinynerf_objective}

The ShinyNeRF training objective is
\begin{equation}
\begin{aligned}
\mathcal{L}_{\mathrm{ShinyNeRF}}
={}&
\mathcal{L}_{\ell_2}
+
\lambda_{\mathrm{pred}}\mathcal{L}_{\mathrm{pred}}
+
\lambda_{\mathrm{grad}}\mathcal{L}_{\mathrm{grad}}
\\
&\quad+
\lambda_{\mathrm{ori}}\mathcal{L}_{\mathrm{ori}}
+
\lambda_{\mathrm{dist}}\mathcal{L}_{\mathrm{dist}}
\\
&\quad+
\lambda_{\mathrm{prop}}\mathcal{L}_{\mathrm{prop}},
\end{aligned}
\label{eq:app_shinynerf_objective}
\end{equation}
where $\mathcal{L}_{\ell_2}$ is the standard NeRF photometric
loss~\cite{mildenhall2020nerf} defined in Eq.~\eqref{eq:app_l2_loss};
ShinySDF additionally uses the $\ell_1$ term in
Eq.~\eqref{eq:app_l1_loss}. Both methods use the Ref-NeRF normal-orientation
loss~\cite{verbin2022refnerf} and the mip-NeRF~360 distortion
loss~\cite{barron2022mipnerf360}, defined as
$\mathcal{L}_{\mathrm{ori}}$ and $\mathcal{L}_{\mathrm{dist}}$ in
Eqs.~\eqref{eq:app_ori_loss} and \eqref{eq:app_dist_loss}, respectively.
The orientation loss is applied to the auxiliary predicted normal in
ShinyNeRF and to the SDF-gradient normal in ShinySDF, defined in
Eq.~\eqref{eq:final_sdf_normal}. The ShinyNeRF-specific terms
$\mathcal{L}_{\mathrm{pred}}$ and $\mathcal{L}_{\mathrm{grad}}$ are defined in
Eq.~\eqref{eq:app_shinynerf_asymmetric_normal}, and
$\mathcal{L}_{\mathrm{prop}}$ in Eq.~\eqref{eq:app_shinynerf_proposal}.
Their coefficients are reported in
Appendix~\ref{sec:app_shinynerf_optimization}.

\paragraph{Asymmetric normal consistency}
Following NeRF-Casting~\cite{verbin2024nerfcasting}, ShinyNeRF uses a
geometric normal from the negative density gradient and an auxiliary normal
predicted by the spatial MLP.
Let $\hat{\mathbf{n}}^\tau_i$ and $\hat{\mathbf{n}}_i$ denote the density-gradient and predicted normals:
\begin{equation}
\hat{\mathbf{n}}^{\tau}_i
=
-
\frac{
\nabla_{\mathbf{p}}\tau(\mathbf{p}_i)
}{
\left\|
\nabla_{\mathbf{p}}\tau(\mathbf{p}_i)
\right\|_2
}.
\label{eq:app_shinynerf_density_normal}
\end{equation}
The weighted angular discrepancy between two sets of unit normals $\hat{\mathbf{a}}$ and $\hat{\mathbf{b}}$ is
\begin{equation}
\mathcal{L}_{\mathrm{cos}}
\left(
\mathbf{w},
\hat{\mathbf{a}},
\hat{\mathbf{b}}
\right)
=
\sum_i
w_i
\left(
1-
\hat{\mathbf{a}}_i^{\top}\hat{\mathbf{b}}_i
\right).
\label{eq:app_shinynerf_normal_discrepancy}
\end{equation}
ShinyNeRF applies this discrepancy asymmetrically:
\begin{equation}
\begin{aligned}
\mathcal{L}_{\mathrm{pred}}
&=
\mathcal{L}_{\mathrm{cos}}
\left(
\operatorname{sg}(\mathbf{w}),
\operatorname{sg}(\hat{\mathbf{n}}^{\tau}),
\hat{\mathbf{n}}
\right),
\\
\mathcal{L}_{\mathrm{grad}}
&=
\mathcal{L}_{\mathrm{cos}}
\left(
\mathbf{w},
\hat{\mathbf{n}}^{\tau},
\operatorname{sg}(\hat{\mathbf{n}})
\right).
\end{aligned}
\label{eq:app_shinynerf_asymmetric_normal}
\end{equation}
Here, $\operatorname{sg}(\cdot)$ denotes stop-gradient.
$\mathcal{L}_{\mathrm{pred}}$ updates the predicted-normal branch toward the
fixed density-gradient normal, whereas $\mathcal{L}_{\mathrm{grad}}$ updates the
density field and rendering weights toward the fixed predicted normal.
The unequal coefficients $\lambda_{\mathrm{pred}}$ and $\lambda_{\mathrm{grad}}$
add a second asymmetry between the two directions. ShinySDF omits both terms
because it has no separate normal-prediction branch and instead uses the single
normal obtained from the gradient of $S_f$.

\paragraph{Proposal loss}
Following Zip-NeRF~\cite{barron2023zipnerf}, ShinyNeRF uses an auxiliary proposal network to estimate a coarse sampling distribution along each ray. Let $(\mathbf{t},\mathbf{w})$ denote the final samples and rendering weights, and $(\hat{\mathbf{t}},\hat{\mathbf{w}})$ the corresponding proposal quantities, then the proposal loss term is:
\begin{equation}
\mathcal{L}_{\mathrm{prop}}
=
\sum_i
\frac{1}{\hat{w}_i}
\left[
\max
\left(
0,
\operatorname{sg}
\left(
w_i^{\hat{\mathbf{t}}}
\right)
-
\hat{w}_i
\right)
\right]^2 .
\label{eq:app_shinynerf_proposal}
\end{equation}
Here, $w_i^{\hat{\mathbf{t}}}$ denotes the smoothed final-level rendering weight
over the corresponding proposal interval. The loss encourages the proposal
distribution to cover intervals receiving non-negligible final rendering
weight. ShinySDF omits it because samples are generated by fixed-step ray
marching and occupancy-grid pruning driven by $S_f$, without an auxiliary
proposal network. ShinySDF instead uses the SDF, opacity, and
architecture-specific regularizers defined above.

\section{Optimization details}
\label{sec:app_optimization}

This section reports the optimization settings used for ShinySDF and ShinyNeRF.

\subsection{ShinySDF}
\label{sec:app_shinysdf_optimization}

The loss weights in Appendix~\ref{sec:app_loss_definitions} and
Sec.~\ref{sec:training_objective} are fixed across datasets unless stated
otherwise:
\begin{equation}
\begin{gathered}
\lambda_{\ell_1}=1,\quad
\lambda_{\ell_2}=1,\quad
\lambda_{\mathrm{msk}}=0.1,\quad \\
\lambda_{\mathrm{eik}}=0.1,\quad
\lambda_{\mathrm{b}}=1,\quad
\lambda_{\mathrm{opq}}=10^{-2},\quad \\
\lambda_{\mathrm{sp}}=10^{-2},\quad
\lambda_{\mathrm{dist}}=0.1,\quad
\lambda_{\mathrm{ent}}=10^{-4}.
\end{gathered}
\end{equation}
We use $\lambda_{\mathrm{ad}}=10^{-6}$. During the first $5000$ steps,
$\lambda_{\mathrm{curv}}$ increases linearly from $0$ to $10^{-3}$. During the
first $20000$ steps, $\lambda_{\mathrm{ori}}$ decreases linearly from $0.01$ to
$0.001$. Both weights remain fixed thereafter.

The coarse-to-fine weight $\lambda_{\mathrm{cf}}$, the Smooth $\ell_1$ transition parameter $\beta$, and the learning rate are adjusted per dataset. We use $\epsilon_{\mathrm{cf}}=0.05$ and $\beta=0.1$ for all experiments, except for DHUB, where $\beta=0.5$.

Optimization uses AdamW with moment coefficients $0.9$ and $0.99$, and
$\epsilon=10^{-15}$. The geometry group contains the SDF field, geometric
features, and fine hash encoding. The texture group contains the radiance,
material, and residual-SDF appearance networks. The variance group contains the
single NeuS opacity-sharpness parameter. Their respective learning rates are
$5\times10^{-4}$, $10^{-3}$, and $5\times10^{-4}$. For DHUB, only the geometry
learning rate is reduced, to $5\times10^{-5}$.

Each learning rate is linearly warmed up from $1\%$ of its target value during
the first $500$ steps and then exponentially decayed to $10\%$ during the main
optimization phase. Training continues for an additional $40000$ steps after
the scheduled decay.

\subsection{ShinyNeRF}
\label{sec:app_shinynerf_optimization}

The ShinyNeRF loss weights are
\begin{equation}
\begin{gathered}
\lambda_{\mathrm{pred}}=3\times10^{-3},\quad
\lambda_{\mathrm{grad}}=3\times10^{-4},\\
\lambda_{\mathrm{ori}}=10^{-2},\quad
\lambda_{\mathrm{dist}}=3\times10^{-3},\\
\lambda_{\mathrm{prop}}=3\times10^{-4}.
\end{gathered}
\end{equation}

ShinyNeRF uses Adam with first- and second-moment coefficients of $0.9$ and
$0.999$, respectively, a batch size of $6000$ rays, and an initial learning rate
of $5\times10^{-4}$. After a $2500$-step sine
warm-up, the learning rate decays exponentially to $5\times10^{-6}$, and
gradients are clipped to a maximum norm of $10^{-3}$. These settings match the
original ShinyNeRF publication~\cite{Barreiro2025ShinyNeRF}.

\end{appendices}

\bibliography{sn-article.bbl}

\end{document}